\documentclass[11pt]{article}

\usepackage[final]{acl}
\usepackage{hyperref}
\usepackage{amsmath}
\usepackage{times}
\usepackage{latexsym}
\usepackage{booktabs}
\usepackage{tabularx}
\usepackage{amssymb}
\usepackage[table]{xcolor}
\newcommand{\new}[1]{#1}
\usepackage{multirow}
\usepackage[T1]{fontenc}
\usepackage[utf8]{inputenc}

\usepackage{microtype}

\usepackage{inconsolata}

\usepackage{graphicx}

\title{Where the Answer Takes Shape: Shape-Change Peaks Mark Computational Boundaries in LLMs}

\author{Zheng Chen$^{1}$, Jiayu An$^{1}$, Futian Jiang$^{2}$, Nitin Jain$^{3}$, Bo Li$^{1}$ \\[0.5em]
$^{1}$The Hong Kong University of Science and Technology \\
$^{2}$The Hong Kong Polytechnic University
$^{3}$J.P. Morgan Chase \\[0.3em]
\texttt{zchenin@connect.ust.hk}, 
\texttt{janae@cse.ust.hk}, 
\texttt{alexander.jiang@connect.polyu.hk}, \\
\texttt{Nitin.x4.jain@jpmchase.com}, 
\texttt{bli@cse.ust.hk}
}
\begin{document}
\maketitle
\begin{abstract}
  Steering, patching and probing act on a chosen layer, yet the layer at which a model's answer becomes controllable is usually found by
  sweeping.
  Within a task, we group the residual stream by the correct answer and measure how the shape of the answer-class centroids changes between
  adjacent layers.
Across \new{six instruction-tuned models (7--14B parameters)} and ten arithmetic and retrieval tasks with closed answer sets, these shapes change little at most layers and sharply at a few, which we call \textbf{shape-change peaks}.
  These peaks coincide with \textit{representational events} such as the writing of the answer, and locate \textit{three causal boundaries}: the handoff of control from the input token to the answer positions, the onset of steering, and the layer at which steering-vector transfer rises most.
  Over all boundaries we measure, \new{81\%} fall within one layer of a peak, against \new{48\%} on average for four baselines.
  Using the peaks as a prior for an optimal binary search tree, a causal layer is found in \new{3.8} tested layers on average, against \new{27.9} for a full sweep.
  Data and experiment code are available at: \url{https://github.com/Bellafc/shape_peak/}
\end{abstract}

\section{Introduction}
\label{sec:intro}
% Introduction (draft, 2026-10-09)
% Numbers follow paper_plan/CLAIMS.md (event classification v2, first-peak definition, 39 model--task pairs).
% Requires: natbib, graphicx; figures/ is a symlink to paper_plan/figures.
% Figures follow the ACL template: figure* (two-column span) with width=\linewidth, caption after the image, default caption size.

Activation steering adds a direction to the residual stream at some chosen layers~\citep{turner2023activation,li2023inference,zou2023representation,rimsky2024steering}.
Probes and lenses read representations one layer at a time~\citep{alain2016understanding,belinkov2022probing,nostalgebraist2020logitlens,belrose2023tuned}.
In practice, researchers find these layers by sweeping~\citep{turner2023activation,rimsky2024steering,tan2024analysing,chen2025persona}, which requires an intervention at every layer. An alternative is to predict them from how well the hidden state already reads out as the answer~\citep{billa2026predicting}, but this can miss answers that are not yet readable as output tokens.

\begin{figure}[t]
  \centering
  \includegraphics[width=\linewidth]{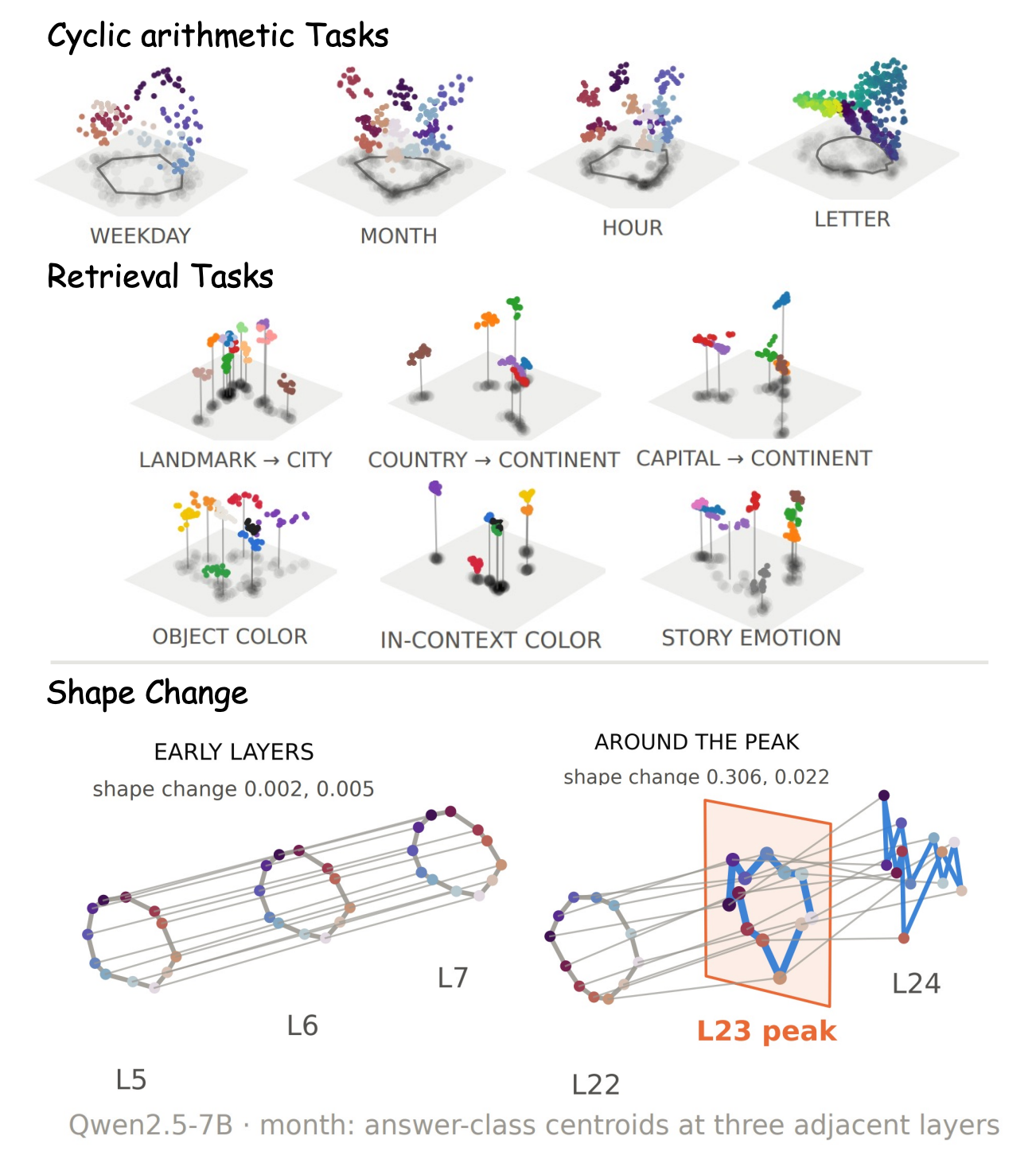}
    \caption{\textbf{Ten tasks and the shape-change signal.}
  Top: answer-position activations of Qwen2.5-7B at the last layer, colored by the correct answer.
  Bottom: month centroids at three adjacent layers. They barely change early on but reorganize at the shape-change
  peak (layer 23, $\Delta = 0.306$).}
  \label{fig:abs}
\end{figure}

\begin{figure*}[t]
  \centering
  \vspace{-0.4cm}
  \includegraphics[width=\linewidth]{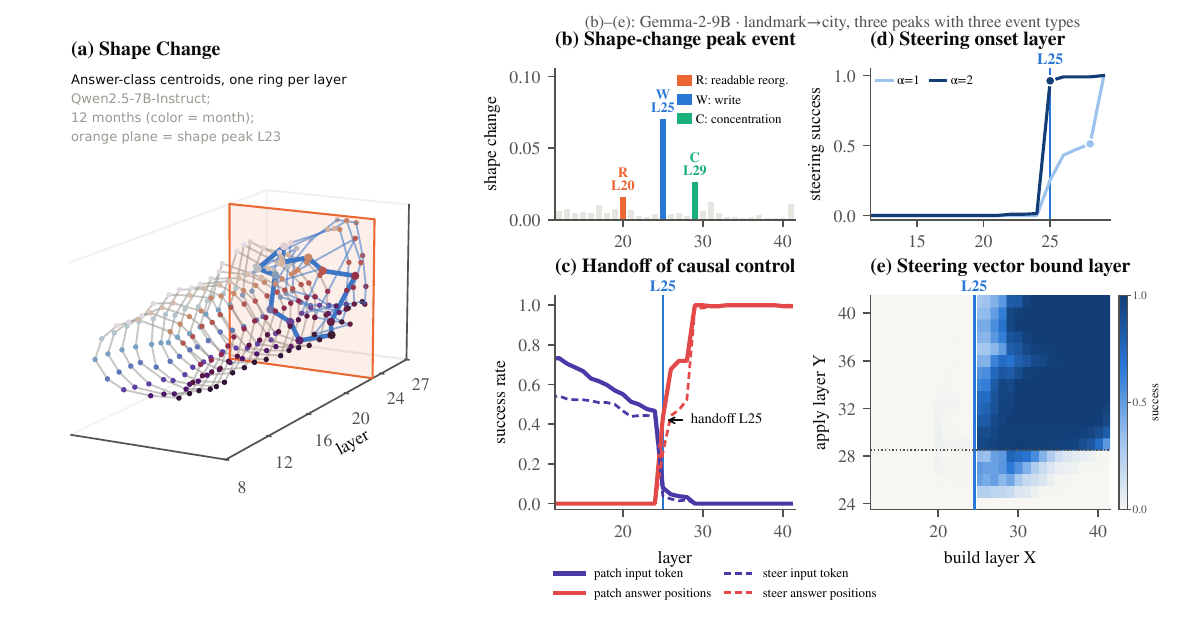}
    \caption{\textbf{Shape-change peaks mark causal boundaries.}
  (a) Qwen2.5-7B, month arithmetic.
  (b--e) Gemma-2-9B, landmark$\to$city.
  (b) Adjacent-layer shape change; the three highest peaks are a readable reorganization (R), a write (W) and a concentration (C).
  (c) Patching (solid) and steering (dashed): control passes from the input token to the answer positions at the peak.
  (d) Steering onset (dots) moves to earlier peaks as strength $\alpha$ grows.
  (e) Vectors built before the write peak fail at every layer (X: build layer, Y: apply layer).
  Vertical line: the peak (L25).}
  \label{fig:overview}
\end{figure*}

Representational geometry is a natural place to address this gap.
Concepts in language models are represented as directions, polytopes and low-dimensional manifolds~\citep{park2024linear,park2025geometry,engels2025not}.
Such geometry is usually studied at a single layer~\citep{hu2026number,hu2026shared,wurgaft2026manifold}, or by comparing whole representations across layers~\citep{kornblith2019similarity,razzhigaev2024secretly,bhattacharya2026residual}.
Take the question \textit{``What day is three days after Monday?''}.
In early layers the hidden state mostly reflects the question; in later layers it reflects the answer, Thursday.
If we group many such questions by their correct answer and average the hidden states within each group, we get one point per answer, seven points for the days of the week.
The layout of these points should look different before and after the model has worked out the answer, and it should change most where that happens.
We therefore ask: \emph{within a single task, how does the arrangement of the answer classes change from layer to layer, and do the biggest changes mark where the computation changes?}

For each model and task, we group the residual stream at the answer position by the correct answer, and take the \emph{shape} formed by the answer-class centroids.
Between adjacent layers we measure the Procrustes distance between these shapes, which is invariant to translation, rotation, reflection and scale~\citep{williams2021generalized}.
This measure of \emph{shape change} needs only answer labels: no probe, no unembedding, and no knowledge of how the task is computed.
We apply it to \new{six instruction-tuned models (7--14B parameters)} and ten tasks.
These shapes change little at most layers and sharply at a few, which we call \emph{shape-change peaks} (Figure~\ref{fig:overview}a,b).

  Figure~\ref{fig:overview} illustrates how these peaks mark the computational boundaries of a task, and Table~\ref{tab:main} summarizes the
  evidence across all model--task pairs.
  Our contributions are:
  \begin{itemize}
    \item \textbf{A label-only signal and what it detects} (Section~\ref{sec:events}).
    Adjacent-layer Procrustes shape change of answer-class centroids needs no probe, unembedding or intervention.
    Its peaks coincide with representational events: most often the layer where the correct answer is written, and in retrieval a reorganization in which
  the answer is decodable but not yet causal, invisible to the logit lens.
    \item \textbf{Peaks locate three causal boundaries} (Sections~\ref{sec:handoff}--\ref{sec:transfer}).
    The handoff of causal control from the input token to the answer positions, the onset of steering, and the layer at which steering-vector
  transfer rises most are all close to peaks: over all 388 boundaries we measure (these three and the rises of the probe, patching and steering), \new{81\%} fall within one layer of a peak, against \new{48\%} on average for four baselines (Table~\ref{tab:main}).
    \item \textbf{An explanation} (Section~\ref{sec:theory}).
    A blurred-input model shows why centroid directions fail before a peak in cyclic arithmetic, and its predictions hold qualitatively on the activations.
    \item \textbf{Practical guidance} (Section~\ref{sec:search}).
    The three highest peaks serve as a prior for an optimal binary search tree, which finds the handoff, the onset or the transfer layer in \new{3.8} tested layers on average, against \new{27.9} for a full sweep and \new{4.9} for binary search.
  \end{itemize}

\definecolor{hdr}{HTML}{F0EFEA}     % table header
\definecolor{key}{HTML}{E3EEFB}     % main result column
\definecolor{hi}{HTML}{CDEBD6}      % >= 90%
\definecolor{mid}{HTML}{E8F5EC}     % 70-89%
\definecolor{lo}{HTML}{FBE1DC}      % < 70%
\definecolor{lensrow}{HTML}{F3F3F1} % logit lens row
\definecolor{nullc}{HTML}{8A8880}   % gray text
\newcolumntype{Y}{>{\centering\arraybackslash}X}
\begin{table*}[t]
  \centering
  \footnotesize
  \setlength{\tabcolsep}{3pt}
  \renewcommand{\arraystretch}{1.05}
  \begin{tabularx}{\textwidth}{llYYYYYYYY}
    \hline
    \rowcolor{hdr} & \textbf{Target layer (one per pair)} & $n$ & \textbf{Top-1} & \textbf{Top-3} & \textbf{Top-5} & \begin{tabular}[c]{@{}c@{}}\textbf{Other}\\\textbf{family}\end{tabular} & \begin{tabular}[c]{@{}c@{}}\textbf{Other}\\\textbf{model}\end{tabular} & \begin{tabular}[c]{@{}c@{}}\textbf{Logit}\\\textbf{lens}\end{tabular} & \begin{tabular}[c]{@{}c@{}}\textbf{Interv.}\\\textbf{layers}\end{tabular} \\
    \hline
    \multirow{3}{*}{\S\ref{sec:events}} & Largest rise of the probe & 41 & .44 (.54) & \cellcolor{key}\textbf{.66} (.85) & .71 (.95) & .14 (.45) & .15 (.43) & .17 (.34) & .00 (.12) \\
     & Largest rise of patching & 59 & .39 (.53) & \cellcolor{key}\textbf{.54} (.81) & .61 (.93) & .20 (.62) & .14 (.44) & .31 (.49) & .39 (.68) \\
     & Largest rise of steering & 59 & .34 (.56) & \cellcolor{key}\textbf{.49} (.83) & .54 (.90) & .15 (.59) & .15 (.45) & .25 (.54) & .22 (.58) \\
    \hline
    \S\ref{sec:handoff} & Handoff & 53 & .36 (.53) & \cellcolor{key}\textbf{.55} (.83) & .57 (.91) & .21 (.58) & .12 (.43) & .26 (.53) & .17 (.55) \\
    \hline
    \multirow{2}{*}{\S\ref{sec:onset}} & Steering onset, $\alpha = 1$ & 59 & .31 (.53) & \cellcolor{key}\textbf{.39} (.81) & .42 (.90) & .18 (.58) & .14 (.44) & .25 (.51) & .15 (.58) \\
     & Steering onset, $\alpha = 8$ & 59 & .17 (.34) & \cellcolor{key}\textbf{.36} (.71) & .37 (.76) & .15 (.41) & .21 (.50) & .02 (.12) & .12 (.34) \\
    \hline
    \S\ref{sec:transfer} & Largest rise of transfer & 58 & .38 (.45) & \cellcolor{key}\textbf{.67} (.83) & .67 (.88) & .18 (.59) & .13 (.43) & .38 (.55) & .17 (.38) \\
    \hline
    \rowcolor{hdr} & \textbf{All boundaries} & 388 & .34 (.49) & \cellcolor{key}\textbf{.52} (.81) & .55 (.89) & .17 (.55) & .15 (.45) & .24 (.44) & .18 (.47) \\
    & \textcolor{nullc}{Gain over chance} & & \textcolor{nullc}{.30 (.38)} & \cellcolor{key}\textbf{.41 (.50)} & \textcolor{nullc}{.38 (.42)} & & & & \\
    \hline
  \end{tabularx}
  \caption{\textbf{Shape-change peaks are close to every boundary we measure, and closer to them than any control.} Cells: fraction of pairs whose target layer is on one of the pair's top-$k$ peaks (within one layer in brackets). \emph{Logit lens} is the single first layer with $A_{\mathrm{lin}} > 0.1$. The three other controls are: (i) the top-3 peaks of a task from the other family on the same model (cyclic arithmetic, four tasks; retrieval, six tasks); (ii) the top-3 peaks of the same task on another model, mapped by relative depth; and (iii) three \emph{intervention layers}, the most frequent layers for that boundary type, found by interventions on the other family's tasks on the same model. Averaged over the four baselines, all boundaries are hit exactly in .19 and within one layer in .48 of the pairs (own top-3: .52 and .81). Chance is the share of searched layers covered by $k$ peaks (.04, .11, .17; with $\pm1$: .11, .31, .47), the same in every row, for random layers or circularly shifted peaks ($p < 0.001$ over all boundaries). \emph{Gain} is the hit rate minus chance. Every control is below the own peaks.}
  \label{tab:main}
\end{table*}

\section{Setup}
\label{sec:setup}
% Setup (draft, 2026-10-09). Details are deferred to Appendix A (data), B (shape metric and peaks), C (interventions and events).
% Requires: amsmath, natbib.

\paragraph{Models and tasks.}
We study \new{six} instruction-tuned models: Qwen2.5-7B-Instruct~\citep{qwen2025qwen25}, Llama-3.1-8B-Instruct~\citep{grattafiori2024llama3}, Mistral-7B-Instruct-v0.3~\citep{jiang2023mistral}, \new{}Gemma-2-9B-it~\citep{gemmateam2024gemma2}\new{, and two larger models, Qwen2.5-14B-Instruct~\citep{qwen2025qwen25} and Phi-4 (14B)~\citep{abdin2024phi4}}.
Each prompt uses the model's chat template and a system instruction to answer with a single name; we decode greedily.
The ten tasks fall into two families.
\emph{Cyclic arithmetic} asks for a start item plus an offset $k \in \{1,\dots,6\}$, over weekdays, months, clock hours and letters (``What day is three days after Monday?'').
\emph{Retrieval} maps a cue to an answer: landmark $\to$ city, country $\to$ continent, capital $\to$ continent (a two-hop question through the country), object $\to$ color, in-context color (``Grace likes purple. \dots{} Anna likes red. \dots{} What color does Anna like?''), and story $\to$ emotion.
Every task has three question templates and covers all combinations of start item and offset, or all cues of each class, for 126--468 prompts per task.
The model's answer is the answer class with the highest first-token probability.
We analyze the \new{59} model--task pairs on which the model answers above chance; we exclude Mistral on hours (accuracy 0.06).
Appendix~\ref{app:data} lists the cues, templates, accuracies and sample sizes.

\paragraph{Answer geometry and shape change.}
Let $h_\ell(x) \in \mathbb{R}^d$ be the residual stream after layer $\ell$ at the last token of prompt $x$.
For each answer class $c$ of a task, we take the centroid $\mu^c_\ell$ of $h_\ell(x)$ over the prompts whose correct answer is $c$.
Stacking the $K$ centroids gives a configuration $C_\ell \in \mathbb{R}^{K \times d}$.
We remove its mean and scale it to unit Frobenius norm, giving $\tilde C_\ell$.
The \emph{shape change} between adjacent layers is the Procrustes disparity
\begin{align}
  \Delta_\ell
  &= \min_{R \in O(d),\, s>0}
     \big\| s\,\tilde C_{\ell-1} R - \tilde C_\ell \big\|_F^2
     \label{eq:shape} \\
  &= 1 - \big\| \tilde C_{\ell-1}^{\top} \tilde C_\ell \big\|_*^2.
     \nonumber
\end{align}
where $\|\cdot\|_*$ is the nuclear norm~\citep{williams2021generalized}.
Translation, rotation, reflection and scale are removed by construction.
Prior work finds that, at a fixed layer, a concept's geometry differs across tasks in these components~\citep{hu2026number}.
$\Delta_\ell$ ignores them and measures only changes in shape.
Computing it requires only answer labels, and at least three answer classes: two centroids always have the same shape, so $\Delta_\ell = 0$.

We take the three highest peaks of $\Delta_\ell$ in the late layers (from 25\% of depth on) and call the largest the \emph{highest peak} (Appendix~\ref{app:peaks}). Interventions, the three boundaries we read off them (the handoff layer, the steering onset and transfer), and the event at each peak are defined in Appendix~\ref{app:interventions}.

\section{What Happens at a Shape-Change Peak}
\label{sec:events}
% Section 4: what happens at a shape-change peak (draft, 2026-10-09).
% Numbers: paper_plan/events_v2/summary_v2.md, downstream_v2.md; handoff_all/table.csv for last-position lags.

\begin{figure*}[t]
  \centering
  \includegraphics[width=\linewidth]{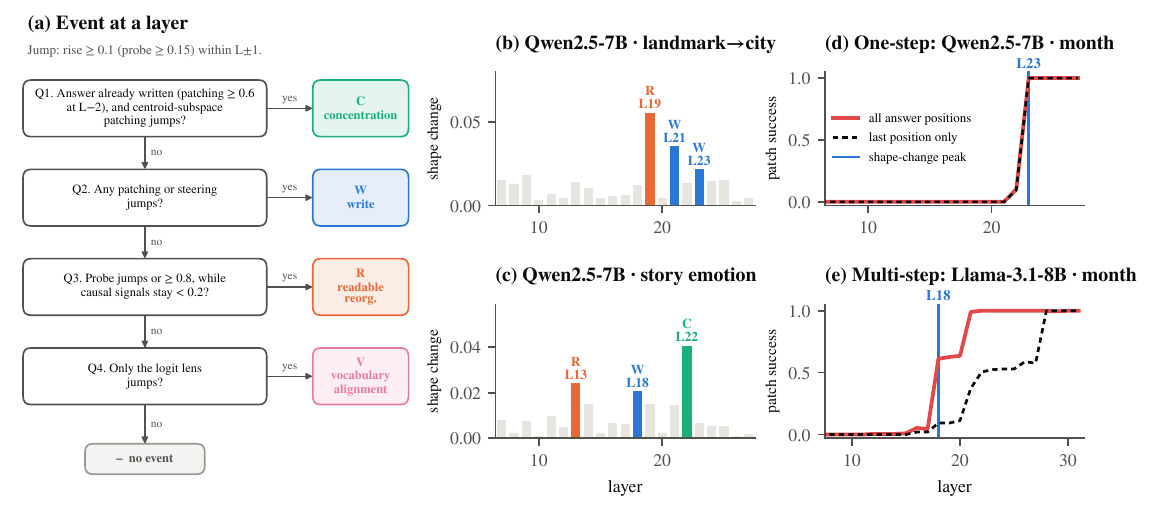}
  \caption{\textbf{What happens at a peak.}
  (a) Each late layer is named by the first question answered yes; thresholds as shown.
  (b, c) Qwen2.5-7B: adjacent-layer shape change, with the three highest peaks labeled by event type and layer.
  (d, e) One-step and multi-step writing: patching all answer positions (red) and only the last position (black, dashed). In Qwen the two take
  effect together at the highest peak; in Llama the last position lags by several layers.}
  \label{fig:events}
\end{figure*}

  To interpret a peak, we track two kinds of signals at the answer positions. \emph{Causal} signals include patching and
  steering, at all answer positions or at the last position only, and on the full space or on the answer-class centroid space only.
  \emph{Observational} signals include a linear identity probe for the answer, and the logit
  lens~\citep{nostalgebraist2020logitlens}. We interpret a peak by which signals jump at it, asking in a fixed order
  (Figure~\ref{fig:events}a). It is a \textbf{concentration} (C) if subspace patching starts to change an answer that full patching already
  controlled; a \textbf{write} (W) if any other causal signal jumps; a \textbf{readable reorganization} (R) if the probe decodes the answer while
  the causal signals stay near zero; a \textbf{vocabulary alignment} (V) if only the logit lens rises; and \textbf{no event} (--) otherwise.  The same rules apply to every late layer, so peaks can be
  compared with the layers in between.   Appendix~\ref{app:interventions} gives all thresholds. The direction of every comparison in Table~\ref{tab:events} holds under all 144 settings of the general
  thresholds and all 135 settings of the rule-specific ones (Appendix~\ref{app:peaks}).

 \subsection{Representational events at peaks}
  \label{sec:events-types}

  Peaks and the layers between them show different events (Table~\ref{tab:events}).
  The highest peak is a write in \new{61\%} of all model--task pairs, \new{nearly three times} the rate at other late layers (\new{22\%}), and carries no event in only 8\%, against
  \new{46\%}.
  The largest rise of the probe, of patching and of steering falls within one layer of a peak in \new{85\%, 81\% and 83\%} of pairs, against \new{32\%} for
  randomly shifted peaks. The match holds in every model (Table~\ref{tab:permodel}, Appendix~\ref{app:peaks}).
  In Gemma on landmark$\to$city, the three highest peaks carry three different events: a readable reorganization, a write and a concentration
  (Figure~\ref{fig:overview}b).

  \begin{table}[t]
    \centering
    \small
    \setlength{\tabcolsep}{2pt}   % 可再调小一点
    \begin{tabular}{lcccccc}
      \hline
       & \textbf{W} & \textbf{R} & \textbf{C} & \textbf{V} & \textbf{--} & \textbf{n} \\
      \hline
      Highest peak     & \new{.61} & \new{.20} & \new{.08} & \new{.02} & .08 & \new{59} \\
      2nd/3rd peaks  & \new{.35} & \new{.22} & .09 & \new{.07} & \new{.27} & \new{118} \\
      Other layers   & \new{.22} & .15 & .05 & .10 & \new{.46} & \new{1324} \\
      \hline
    \end{tabular}
    \caption{Events at shape-change peaks and at the other late layers, over \new{59} model--task pairs. W: write; R: readable reorganization; C:
  concentration; V: vocabulary alignment only; --: no event.}
    \label{tab:events}
  \end{table}

  \subsection{Some peaks mark the answer before it becomes causal}
  \label{sec:events-readable}

  A linear probe~\citep{alain2016understanding} can decode the correct answer from a hidden state even when the model does not use
  it~\citep{belinkov2022probing}, whereas patching and steering register it only once it has a causal effect on the output, and the logit lens
  only once it is aligned with the output vocabulary~\citep{belrose2023tuned}.
  Readable-reorganization peaks fall in this gap: \new{38 of the 177} top-3 peaks, in \new{28 of the 36} retrieval pairs, show a decodable correct answer
  (median probe accuracy 0.91)\new{; at 33 of them} patching and steering change at most 5\% of prompts and the logit lens assigns a probability
  below 0.001 (e.g., Qwen on landmark$\to$city, layer 19; Figure~\ref{fig:events}b).
  A causal effect follows a median of four layers later, and the logit lens six layers later.
  A probe alone shows only that the correct answer is decodable, often over many layers; the shape signal marks the layer at which the
  configuration of answer classes reorganizes, without training a probe or running an intervention.
  Section~\ref{sec:onset} shows that these peaks bound how early steering can work.

  \subsection{One-step and multi-step writing}
\label{sec:events-steps}

Peaks also separate two ways of writing the answer across token positions.
These terms describe where the answer is written, not how many reasoning steps a task requires.
In one-step writing, the answer reaches all answer positions at once.
Qwen follows this pattern: patching all answer positions and patching only the last position take effect at the same layer in 9 of 10 tasks for Qwen2.5-7B and 8 of 10 for Qwen2.5-14B (Figure~\ref{fig:events}d).
A single peak then marks the write, the handoff, and the onset of steering together.

In multi-step writing, the answer first appears at earlier answer positions, including the chat-template tokens, and reaches the last position later (Figure~\ref{fig:events}e).
We observe this in Llama, Mistral, Gemma, and half of the Phi-4 tasks.
The median lag of the last position is 2.5 layers in Llama (up to 4), 1 in Mistral (up to 8), 0.5 in Phi-4 (up to 4), and 7 in Gemma (up to 12).
In these models, steering vectors also need more layers after the highest peak to transfer well (Section~\ref{sec:transfer}).

  \subsection{Controls}
  \label{sec:controls}

  Table~\ref{tab:main} compares each pair's own peaks with three controls: (i) the top-3 peaks of a task from the \textbf{other task family} (cyclic arithmetic or retrieval) on the same model; (ii) the top-3 peaks of the same task on \textbf{another model}, mapped by relative depth; and (iii) \textbf{three intervention layers}, defined as the most frequent layers for that boundary type, as found by interventions on the other family's tasks on the same model (Appendix~\ref{app:peaks}).
  Across the 388 boundaries, a pair's own top-3 peaks hit \new{.52} exactly. The three controls reach only \new{.17}, \new{.15} and \new{.18}, respectively, and circularly shifted peaks reach \new{.11} ($p < 0.001$). The peaks therefore carry task-specific information that neither the model nor the task family explains.
  The highest peak alone hits \new{.34}, more than eight times the chance rate of .04. When a match within one layer is allowed, the top-3 peaks hit \new{.81} against a chance rate of \new{.31}, a gain of \new{.50} (Table~\ref{tab:main}).

  The result also holds on held-out data. We take peaks from one half of the prompts and boundaries from the other half (six models, 24 pairs). In this setting, \new{.86} of the boundaries lie within one layer of a top-3 peak, compared with \new{.87} when both come from the same half and \new{.31} for shifted peaks (Appendix~\ref{app:peaks}).
  On two harder tasks, multi-step arithmetic and multiple-choice kinship (three models, 111 boundaries), the top-3 peaks hit \new{.52} exactly, compared with \new{.12} for shifted peaks (Appendix~\ref{app:data}).

\section{Peaks Mark the Handoff of Causal Control}
\label{sec:handoff}
% Section 5: handoff of causal control (draft, 2026-10-09).
% Numbers: handoff_tentative_paper/tables/master_table (v2), peak_type/peak_perm.md, events_v2/downstream_v2.md,
% handoff_tentative_paper/patching/decomposition/NOTES.md.

\begin{figure*}[t]
  \centering
  \includegraphics[width=\linewidth]{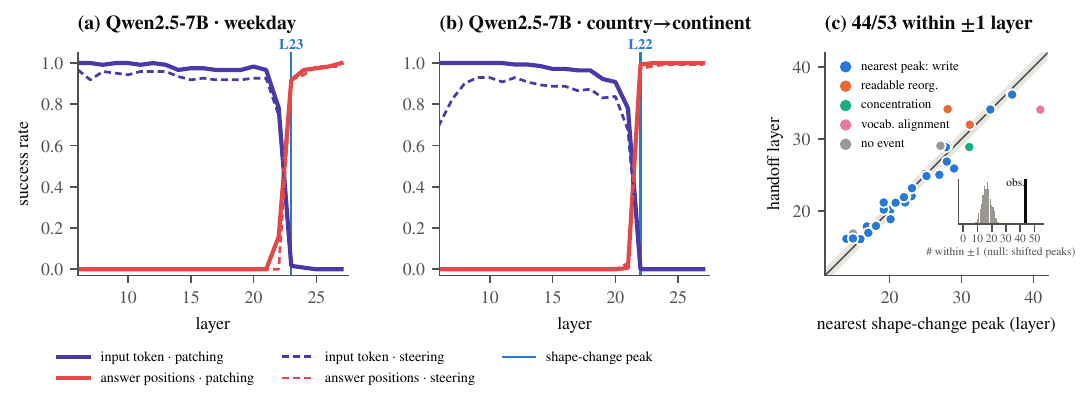}
  \caption{\textbf{Causal control is handed off at a shape-change peak.}
  (a, b) Qwen2.5-7B: patching (solid) and steering (dashed) of the input token (violet) and the answer positions (red). Control moves from the
  input token to the answer positions at the highest peak (vertical line).
  (c) Handoff layer against the nearest of the three highest peaks for \new{53} model--task pairs, colored by event type; the gray band marks $\pm 1$
  layer. Inset: the same count when peaks are circularly shifted.}
  \label{fig:handoff}
\end{figure*}

  Before the answer positions gain causal control over the output, that control sits at the input token (the start item, or
  the cue).
  We locate the layer at which this control passes from the input token to the answer positions. 
  The \emph{handoff layer} is the layer at which patching the input token stops working.
  We exclude the six emotion-story pairs, whose correct answer depends on the whole story rather than on a single input token, which leaves \new{53}
  of the \new{59} model--task pairs.

  \subsection{The handoff occurs within one layer}
  \label{sec:handoff-abrupt}

  Control over the correct answer moves from the input token to the answer positions within one layer in \new{46 of 53} pairs: patching the input token falls
  from near ceiling to near zero as patching the answer positions rises (Figure~\ref{fig:handoff}a,b).
  Steering places the handoff within one layer of patching in \new{43 of the 51} pairs where it defines one, and random directions of equal norm change the output in at most
  11\% of prompts.
  In \new{models} with multi-step writing, steering the answer positions can lag patching by a few layers (Appendix~\ref{app:handoff});
  Section~\ref{sec:theory} explains why the centroid direction that steering uses becomes informative only after the peak.

  \subsection{The handoff coincides with a shape-change peak}
  \label{sec:handoff-peak}

  The handoff layer lies within one layer of one of the three highest peaks in \new{44 of 53} pairs, and exactly on one in \new{29}, against \new{16.6 and 5.9}
  when the peaks are circularly shifted ($p < 0.001$; Figure~\ref{fig:handoff}c and Table~\ref{tab:main}).
  The alignment holds in all \new{six} models and both task families, and requires only the answer labels; in the remaining \new{nine} pairs the handoff
  lies two or three layers from a peak\new{, except in Qwen2.5-14B on object color and in-context color, where the input loses control gradually (Appendix~\ref{app:handoff})}.
  The event at the highest peak indicates on which side the handoff falls: a write is the handoff itself (within one layer in \new{28 of 35} pairs), a
  readable reorganization precedes it (\new{8 of 8}, by a median of \new{3.5} layers), and a concentration follows it (\new{4 of 4}).
  On Llama-3.1-8B cyclic arithmetic, the highest peak and the handoff match the layers identified by \citet{feucht2026arithmetic} and
  \citet{arora2026causal} (Appendix~\ref{app:handoff}).

\section{Steering Onset Coincides with Peaks}
\label{sec:onset}
  Section~\ref{sec:handoff} showed that causal control over the correct answer reaches the answer positions at a shape-change peak.
  We now ask from which layer steering these positions works, and whether a stronger push moves that layer earlier.
  Let $v_Y$ be the difference between the target and original answer-class centroids at layer $Y$, computed on the other two templates.
  Steering adds $\alpha v_Y$ at every answer position, with $\alpha \in \{1, 2, 4, 8\}$; $\alpha = 1$ moves a state from its class centroid to
  the target centroid.
  The onset $o(\alpha)$ is the first layer at which at least half of the prompts switch to the target answer.
  We write $\lambda_1$ for the highest peak, $\lambda_{\min}$ for the earliest of the three highest, and $\lambda_h$ for the handoff layer.
To make this a strict test of $\lambda_{\min}$ as a lower bound, at each layer $Y$
we separately try directions taken from three layers ($Y$ itself, the last layer,
and the best-transferring layer) and report the earliest onset. Random directions
of equal norm switch at most 11\% of prompts (Appendix~\ref{app:sweep}).

  \begin{figure*}[t]
    \centering
    \includegraphics[width=\linewidth]{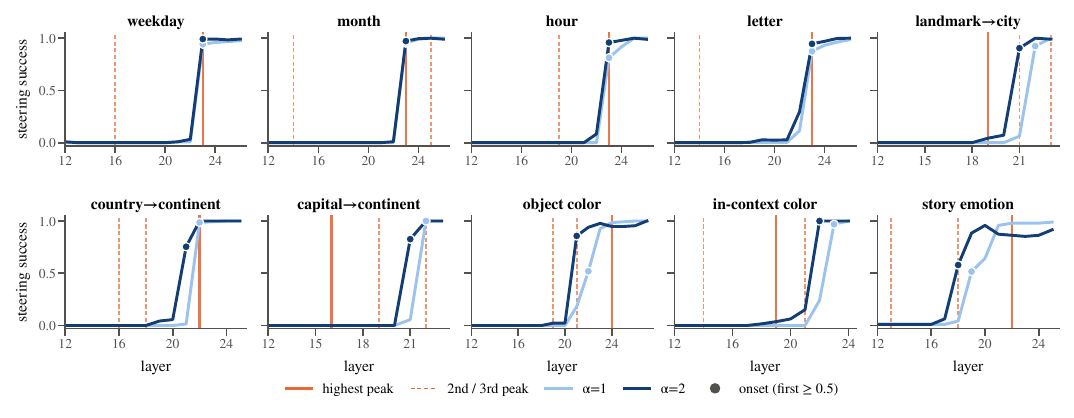}
    \caption{\textbf{Steering onset coincides with shape-change peaks} (Qwen2.5-7B, all ten tasks). Steering success at the answer positions for
  $\alpha = 1$ and $2$; dots mark the onset (first layer with success $\geq 0.5$). Orange lines mark the three highest peaks (solid: highest). At
  $\alpha = 2$, all ten onsets lie within one layer of a peak.}
    \label{fig:onset}
  \end{figure*}

  \subsection{Stronger steering moves the onset to earlier peaks}
  \label{sec:onset-staircase}

  At $\alpha = 1$, the onset lies no more than one layer before $\lambda_1$ in \new{56 of 59} pairs, and no more than one layer before $\lambda_{\min}$
  in all \new{59}.
  Stronger steering moves the onset earlier, along the peaks: at every $\alpha$, \new{71--81\%} of onsets lie within one layer of one of the three
  highest peaks, against \new{32\%} for circularly shifted peaks ($p < 0.001$; Table~\ref{tab:main}).
  In Qwen, arithmetic onsets fall on the highest peak, while retrieval onsets fall on a write peak after the readable reorganization (Figure~\ref{fig:onset}).
  $\lambda_{\min}$ is a near lower bound: even at $\alpha = 8$, at most \new{6 of 59} onsets fall more than one layer before it, and \new{only two precede a
  readable-reorganization peak}, where the class structure already exists, so strong steering along $v_Y$ can exploit it.
  The onset also coincides with the handoff, although the two are measured with different interventions: at $\alpha = 2$, it lies within one
  layer of $\lambda_h$ in \new{41 of 53} pairs, and \new{more than one layer before it only in three pairs of the 14B models (two layers each)}.
  Steering the answer positions starts to work where causal control leaves the input token.

  \subsection{Comparison with logit-lens accessibility}
  \label{sec:onset-lap}

  \citet{billa2026predicting} predict where difference-of-means steering succeeds from the logit-lens accuracy $A_{\mathrm{lin}}$; we compute it
  as they define it and use the first layer with $A_{\mathrm{lin}} > 0.1$ as a predictor (Table~\ref{tab:lap}).
  As point predictors, the two signals are comparable: mean absolute errors are \new{2.5 and 2.1} layers for the onset at $\alpha = 1$, and \new{2.0 and 2.2}
  for the handoff; neither difference is significant.
  As lower bounds they differ.
  The onset precedes $\lambda_1$ by more than one layer in \new{3 of 59} pairs, but precedes the first layer with $A_{\mathrm{lin}} > 0.1$ in \new{17} (exact
  McNemar test, $p = \new{0.001}$); at $\alpha = 8$, $\lambda_{\min}$ is violated \new{6} times and $A_{\mathrm{lin}}$ \new{52} times.
  In \new{23 of 59} pairs, steering already works where $A_{\mathrm{lin}} \leq 0.1$: the class structure is in place but not yet aligned with the
  output vocabulary, which the shape signal registers and the logit lens does not.
  The layer of maximal $A_{\mathrm{lin}}$ targets the strongest effect rather than the onset and points to the last layers
  (Appendix~\ref{app:lap}).

    \begin{table}[t]
    \centering
    \small
    \setlength{\tabcolsep}{4pt}
    \begin{tabular}{lccc}
      \hline
      Predictor & $\alpha{=}1$ & $\alpha{=}8$ & Handoff \\
      \hline
      $\lambda_1$                  & 2.5 / 3 & \textbf{3.0} / 34 & \textbf{2.0} / 9 \\
      $\lambda_{\min}$             & 6.5 / \textbf{0} & 3.1 / \textbf{6} & 5.3 / \textbf{2} \\
      $A_{\mathrm{lin}}{>}0.1$     & \textbf{2.1} / 17 & 4.8 / 52 & 2.2 / 21 \\
      $\arg\max A_{\mathrm{lin}}$  & 9.2 / 57 & 13.4 / 59 & 10.3 / 53 \\
      \hline
    \end{tabular}
    \caption{Shape-change peaks versus logit-lens accessibility~\citep{billa2026predicting}. Each cell is the mean absolute error in layers / the
  number of pairs whose boundary lies more than one layer before the predictor; bold marks the best value of each metric. Onsets: 59 pairs;
  handoff: 53 pairs.}
    \label{tab:lap}
  \end{table}

\section{Peaks Bound Where Steering Vectors Can Be Built}
\label{sec:transfer}
  A centroid-difference vector is often built at one layer and reused at others, and the similarity between such vectors decays with layer
  distance~\citep{rimsky2024steering}.
  We ask from which layer a vector $v_X$ built at layer $X$ carries over.
  For every pair of layers $(X, Y)$, we rescale $v_X$ to the norm of $v_Y$ and add it at the answer positions of layer $Y$.
  Let $s(X \to Y)$ be the success of $v_X$ applied at layer $Y$, and let $\mathcal{Y} = \{Y : s(Y \to Y) \geq 0.9\}$ be the layers where steering
  with the layer's own vector works.
  The transfer of $X$ is
  \[
    T(X) = \frac{1}{|\mathcal{Y}|} \sum_{Y \in \mathcal{Y}} s(X \to Y).
  \]
  We use \new{58} model--task pairs; Gemma on emotions never reaches 0.9 (Appendix~\ref{app:transfer}).

  \begin{figure*}[t]
    \centering
    \includegraphics[width=\linewidth]{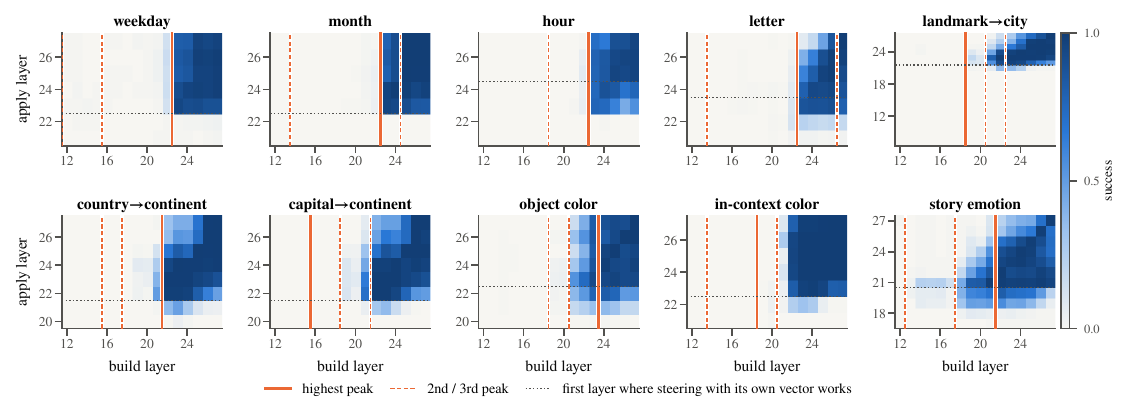}
    \caption{\textbf{Steering vectors transfer only when built at or after a shape-change peak} (Qwen2.5-7B, all ten tasks). Success of a vector
  built at one layer and applied at another. Orange lines mark the three highest peaks (solid: highest); below the dotted line, steering fails
  even with the layer's own vector. In all ten tasks, transfer rises most within one layer of a peak.}
    \label{fig:transfer}
  \end{figure*}

  \subsection{Vectors built before the peak do not transfer}
  \label{sec:transfer-boundary}

  The highest peak separates vectors that transfer from vectors that do not (Figure~\ref{fig:transfer}).
  Vectors built in the five layers before $\lambda_1$ reach a mean transfer of \new{0.08} (median 0.01); vectors built at or after it reach \new{0.75}, in
  all \new{six} models and both task families.
  The boundary is not where the correct answer appears. The answer becomes linearly decodable 7.6 layers before transfer rises, and its class structure becomes reliable 6.4 layers before. Even pre-peak layers with reliable class structure (split-half agreement $\geq 0.9$) transfer at only 0.20, compared with 0.82 after the peak.

  \subsection{Transfer rises at peaks}
  \label{sec:transfer-jumps}

  Transfer rises in steps at peaks rather than smoothly with $X$.
  Its largest one-layer increase falls exactly on one of the three highest peaks in \new{39 of 58} pairs, and within one layer of one in \new{48 (83\%},
  against \new{32\%} for circularly shifted peaks, $p < 0.001$; Table~\ref{tab:main}).
  These steps fall on write peaks (\new{32} pairs) or concentration peaks (\new{6}), \new{and only once on a readable reorganization}, whose class structure is not yet the
  one the model uses downstream.
  After $\lambda_1$, transfer keeps rising, from \new{0.39} at the peak to 0.8 a mean of \new{5.3} layers later; this takes 2.4 layers in \new{Qwen2.5-7B and 3.8 in Qwen2.5-14B},
  which mostly use one-step writing, against \new{4.9--8.1} in the other models (Section~\ref{sec:events-steps}).

  \subsection{Transfer decays with cumulative shape change}
  \label{sec:transfer-cumulative}

  Recall that $\Delta_\ell = \sin^2\theta_\ell$, where the angular Procrustes distance $\theta_\ell$ is a metric~\citep{williams2021generalized}, so the
  shape difference between layers $X$ and $Y$ is bounded by $\sum_\ell \theta_\ell$, which grows with the accumulated shape change $\sum_\ell \Delta_\ell$.
  This bound only motivates the analysis; the evidence is empirical. At a fixed layer distance, transfer decreases with $\sum_\ell \Delta_\ell$ in \new{54 of 58} pairs (median Spearman $\rho = \new{-0.50}$;
  Appendix~\ref{app:transfer}): cumulative shape change explains transfer beyond what layer distance alone does.

  \subsection{Choosing where to build a vector}
  \label{sec:transfer-practice}

  A steering vector should be built after the highest peak; the last layer is the most robust choice (mean transfer \new{0.91}).
  The peak is a conservative boundary: vectors built before it rarely transfer (mean \new{0.08}, median \new{0.01}).
  The first layer with $A_{\mathrm{lin}} > 0.1$ lies closer to the transfer boundary (mean error \new{1.6} against 3.2 layers), but vectors built in the five layers before it still transfer at \new{0.19}.

\section{Why Centroid Directions Fail Before the Peak}
\label{sec:theory}

  Steering and transfer both fail when the centroid-difference direction is built before the highest peak (Sections~\ref{sec:onset}
  and~\ref{sec:transfer}).
  We explain why with a simple model of cyclic arithmetic.

  \paragraph{The model.}
  Take $N$ items, a start item $s$ and an offset $k$ drawn uniformly from a set $\mathcal{K}$, and the correct answer $D = s + k \bmod N$.
  Before the answer is computed, suppose the state at the answer position is additive in the inputs, $h = \mu + a(s) + b(k) + \varepsilon$.
  Prompts that share the answer $D$ have different start items $s = D - k$, so the centroid of class $D$ averages their start-item features:
  \begin{equation}
    c(D) = \frac{1}{|\mathcal{K}|} \sum_{k \in \mathcal{K}} a(D - k) = (a \ast p_{\mathcal{K}})(D),
    \label{eq:blur}
  \end{equation}
  the circular convolution of the start-item geometry with the offset distribution.
  Grouping by answer before the answer exists thus yields a \emph{blurred image of the input}, and a centroid difference moves the representation
  of the inputs rather than of the answer.
  Once the answer is computed, a component $u(D)$ organized by the answer itself enters $h$, and $c(D) = (a \ast p_{\mathcal{K}})(D) + u(D)$;
  when $u$ dominates, centroid differences point along the answer, and steering and transfer work.
  The switch changes the shape of the answer configuration, so the model predicts a shape-change peak where $u(D)$ takes over
  (derivation in Appendix~\ref{app:theory}).

  \paragraph{Evidence.}
  An additive fit alone cannot test the model: an answer-only state $h = u(D)$ also varies with $s$, so the fit would count part of $u$ as blur
  (Appendix~\ref{app:theory-est}).
  We therefore fit $h = \mu + a(s) + b(k) + u(D) + \varepsilon$ (plus a template term) at every layer of the \new{23} cyclic-arithmetic pairs of
  our six models.
  Because each answer is reached from several start items with different offsets, $a$ and $u$ are identifiable, and each centroid is exactly
  $B(D) + U(D)$, with $B = a \ast p_{\mathcal{K}}$ and $U = u$.
  In the five layers before the highest peak, $B$ carries a median of \new{98\%} of $\|B\|^2 + \|U\|^2$ (after removing sampling noise), and
  $u(D)$ explains only \new{0.4\%} of the variance beyond the inputs; after the peak, $U$ carries \new{83\%} and explains \new{21\%}.
  The layer where $U$ takes over lies within one layer of a peak in \new{21 of 23} pairs, letters included, and two layers away in the other two
  (Appendix Figure~\ref{fig:theory-conv}).

  Weekdays give a check that does not use the fitted $u$.
  With start-item centroids $\bar a(s) = \mathbb{E}[h \mid s] - \mu$ and all six nonzero offsets, Equation~\eqref{eq:blur} gives
  $c = -\bar a / 6$ for an input-only state, whereas an answer-only state gives $c = -6 \bar a$.
  Both have cosine 1 with $-\bar a$, so the size ratio $\|c\| / \|\bar a\|$ decides: after correcting for sampling noise, it is \new{0.23} before
  the highest peak (cosine \new{0.78}) and \new{0.3--1.6} after it.
  In cyclic arithmetic, then, answer-grouped geometry reflects the inputs before the peak, so directions built there neither steer nor carry over;
  the peak marks the layer at which it starts to reflect the answer.

  \paragraph{Sufficiency of the answer component.}
  The argument gives a necessary condition: before the peak a centroid difference is blurred input and cannot steer.
  To test the converse, we split the difference at each layer into its blurred part $B$ and its answer part $U$ and steer with each alone (Qwen2.5-7B and Llama-3.1-8B, weekdays and months).
  From the highest peak on, $U$ switches \new{.81} of the prompts, nearly as many as the full difference (\new{.83}), whereas $B$ switches \new{.01} (\new{.09} rescaled to the full norm; Appendix~\ref{app:theory}).

\section{Finding a Causal Layer with Few Interventions}
\label{sec:search}
Sections~\ref{sec:handoff}--\ref{sec:transfer} located three boundaries. The peaks give a short list of candidate layers for each, but not which one is the boundary, so we turn the list into a search.
(1)~From forward passes alone, compute $\Delta_\ell$ and take the three highest peaks.
(2)~Build a prior over the searched layers: each peak puts 50\% of its mass on its layer and 25\% on each neighbour, the peaks are weighted 3:2:1 by height, and 10\% is spread uniformly, so any layer can be found.
(3)~A causal test at layer $\ell$ (patching, steering or transfer) passes from the boundary onward, so one test tells whether the boundary lies at or before $\ell$; dynamic programming over layer intervals gives the binary search tree with the fewest expected tests under the prior~\citep{knuth1971optimum}.
(4)~Run the tests the tree asks for and stop when a failing layer lies directly below a passing one: this is exactly the layer a full sweep finds.
We compare with a full sweep, with binary search without a prior, and with the same tree built around the first layer with $A_{\mathrm{lin}} > 0.1$ (the logit lens, Section~\ref{sec:onset-lap}).

\begin{table}[t]
  \centering
  \footnotesize
  \setlength{\tabcolsep}{3.5pt}
  \begin{tabular}{lcccc}
    \hline
    & \textbf{Full} & \textbf{Binary} & \textbf{Logit} & \textbf{Shape} \\
    & \textbf{sweep} & \textbf{search} & \textbf{lens} & \textbf{peaks} \\
    \hline
    Handoff (53) & 27.9 & 4.9 & 4.2 & \textbf{3.6} \\
    Onset, $\alpha = 1$ (59) & 27.9 & 4.9 & 4.1 & \textbf{3.8} \\
    Transfer, $T \geq .5$ (58) & 27.8 & 4.8 & \textbf{3.7} & 4.0 \\
    \hline
    All (170) & 27.9 & 4.9 & 4.0 & \textbf{3.8} \\
    \hline
  \end{tabular}
  \caption{\textbf{Peaks find a causal layer in about four tests.} Mean layers tested (pairs in brackets); all return the sweep's layer. Per model: Appendix~\ref{app:search}.}
  \label{tab:search}
\end{table}

The peaks find a boundary in \new{3.8} tests on average, against \new{27.9} for a sweep and \new{4.9} for binary search, and they beat binary search in every model (Table~\ref{tab:search}).
Compared with the logit lens, they need fewer tests for the handoff and the onset, but more for transfer, which rises a few layers after the peak (Section~\ref{sec:transfer-jumps}). Their advantage is largest in the two deepest models, Gemma-2-9B and Qwen2.5-14B.
Over all boundaries, the difference in means (\new{3.8 versus 4.0}) is not significant.
The saving also holds with peaks from disjoint prompts and on the harder tasks (Appendix~\ref{app:search}).

\section{Conclusion}
\label{sec:conclusion}
  Across \new{six models} and ten tasks, the shape of the answer-class centroids changes little between most layers
  and sharply at a few peaks,
    where the answer geometry reorganizes and the correct answer is most often written.
    The handoff of causal control, the onset of steering and the largest rise of steering-vector transfer all fall
  within one layer of a peak in
    most model--task pairs (Table~\ref{tab:main}); in cyclic arithmetic, the explanation is that before the peak,
  answer-grouped geometry is a blurred image of the inputs.
    Since the signal needs only answer labels, it locates these boundaries without any intervention: steer no
  earlier than the earliest peak, and
    build vectors after the highest one; a search around the peaks finds the causal layer in about four tests.

\section*{Limitations}
% Limitations (draft, 2026-10-09). ACL: unnumbered section after the conclusion, before the references.

\paragraph{Scope.}
We study \new{six} instruction-tuned models of \new{7--14B} parameters; only Appendix~\ref{app:events} also uses smaller models (1.5--4B; Appendix~\ref{app:data}).
Our ten tasks have closed answer sets, and the answer is a single word; two harder tasks, multi-step arithmetic with long inputs and multiple-choice kinship reasoning, are tested on three models (Appendix~\ref{app:data}).
Our claims are limited to closed answer sets.
Open-ended outputs (chain of thought, code, free-form math) have no fixed answer classes, and Eq.~\eqref{eq:shape} needs at least three classes, so binary concepts are not covered.
\new{Models beyond 14B} and base models remain to be tested.
One-step writing as a model-wide pattern appears only in \new{the two Qwen models (7B and 14B)} among our models, so we report it as an observation about this \new{family} rather than a general category.

\paragraph{What a peak tells.}
A peak locates where the answer geometry reorganizes.
Telling which kind of event occurs there (a write, a readable reorganization or a concentration) requires an intervention at that layer.
Because the event types are defined with causal signals, we treat the relation between event type and the side of the handoff as a consistent description, and base the main claims on type-free permutation tests.
Shape-change peaks give boundaries and lower bounds.
For a point estimate of where vectors start to transfer, the first layer with $A_{\mathrm{lin}} > 0.1$ is closer on average.
In some pairs, two peaks of similar height compete for the first rank, which is why we state results in terms of the three highest peaks.

\paragraph{Interventions.}
We steer with centroid differences only, and patch with matched prompts.
Other steering methods, such as sparse-autoencoder features or manifold-based steering, may have different onsets.
The handoff is measured on the last token of the start item or cue.
Decomposing the input supports this choice, but emotion stories have no single controlling token.

\paragraph{Theory.}
The blurred-input model is derived and tested for cyclic arithmetic, where the inputs combine additively before the peak.
Its weekday prediction holds in form, but a small answer-organized component is already present before the peak.
For retrieval tasks we give only the general variance argument.

\section*{Ethics Statement}
  Our method locates the layers at which a model's answer becomes controllable, which can make activation steering more efficient. Steering can
  be misused to manipulate model outputs or to weaken safety behavior. We study only closed-set factual and arithmetic tasks, release no steering
  vectors for harmful behavior, and do not evaluate safety-relevant steering. The signal itself is read-only: it requires no intervention and
  does not change the model. Our experiments use publicly available \new{7--14B} models and modest compute.

  \section*{Use of AI Assistants}
  We used an AI assistant (Claude, Anthropic) for three purposes: to turn our ideas and results into fluent English prose, to write and revise code for plots and statistical analyses, and to help monitor automated experiment runs. The research questions, methods, experimental design
  and conclusions are our own. We checked every number, figure and claim against our experimental outputs, and we take full responsibility for
  the content of this paper.

\bibliography{refs}

\appendix

  \section*{Appendix Contents}
  \noindent
  \begin{tabular}{@{}l@{\hspace{0.6em}}p{0.78\linewidth}@{}r@{}}
  \ref{sec:related}       & Related Work \dotfill                                             & \pageref{sec:related} \\
  \ref{app:data}          & Data: tasks, cues, templates and accuracies \dotfill              & \pageref{app:data} \\
  \ref{app:peaks}         & Shape change and peaks: definition, stability, thresholds \dotfill & \pageref{app:peaks} \\
  \ref{app:interventions} & Interventions and event types \dotfill                            & \pageref{app:interventions} \\
  \ref{app:events}        & Events at shape-change peaks \dotfill                             & \pageref{app:events} \\
  \ref{app:handoff}       & Handoff of Causal Control \dotfill                                & \pageref{app:handoff} \\
  \ref{app:sweep}         & Strength sweep \dotfill                                           & \pageref{app:sweep} \\
  \ref{app:lap}           & Comparison with logit-lens accessibility \dotfill                 & \pageref{app:lap} \\
  \ref{app:transfer}      & Cross-layer transfer \dotfill                                     & \pageref{app:transfer} \\
  \ref{app:search}        & Search for a causal layer \dotfill                               & \pageref{app:search} \\
  \ref{app:theory}        & The blurred-input model \dotfill                                  & \pageref{app:theory} \\
  \ref{app:lowacc}        & Results without low-accuracy pairs \dotfill                       & \pageref{app:lowacc} \\
  \ref{app:figs}          & Figures for the other models \dotfill                             & \pageref{app:figs} \\\end{tabular}

\section{Related Work}
\label{sec:related}
% Related work for "Where the Answer Takes Shape" (draft, 2026-10-08)
% Requires: natbib (\citet, \citep), amssymb (\checkmark), and refs.bib.
% Table follows the ACL template: table* (two-column span), \hline rules, caption after the tabular, default font and caption size.
% Placeholders for our own numbers are kept qualitative here; the results sections give the numbers.

\paragraph{Representational geometry across depth.}
A long line of work compares representations between layers using invariant similarity measures, including SVCCA~\citep{raghu2017svcca}, CKA~\citep{kornblith2019similarity}, representational similarity analysis~\citep{kriegeskorte2008rsa}, and shape metrics such as orthogonal Procrustes distance, which is a proper metric on configurations~\citep{williams2021generalized}.
Of these, Procrustes offers the most balanced sensitivity to functionally relevant changes~\citep{ding2021grounding}.
Applied to LLMs, these tools mostly show smooth, depth-generic profiles.
Intrinsic dimension and anisotropy rise and fall with depth~\citep{ansuini2019intrinsic,valeriani2023geometry,ethayarajh2019contextual,razzhigaev2024shape}.
A high-dimensional ``abstraction phase'' appears in early-to-middle layers~\citep{cheng2025emergence}.
Intermediate layers often give the best features~\citep{skean2025layer}.
Adjacent layers are related by a nearly linear map~\citep{razzhigaev2024secretly}.
A complementary literature proposes generic stages of inference, from probing pipelines~\citep{tenney2019bert} to layer deletion and reordering~\citep{lad2025remarkable,gromov2025unreasonable,sun2025painters,csordas2025depth}, layer-wise decoding~\citep{nostalgebraist2020logitlens,belrose2023tuned,wendler2024llamas}, and readout-subspace trajectories~\citep{lombardo2026geometric}.
Closer to our question, several studies report an abrupt mid-network transition toward answer- or decision-organized geometry~\citep{doimo2024representation,joshi2025geometry}, but they do not test whether the transition is causally meaningful.
The closest methodological precedent is \citet{bhattacharya2026residual}, who decompose adjacent-layer transitions of residual-stream token clouds into a Procrustes rotation and a non-rigid residual.
They find smooth curves that peak only at the final layer, and they explicitly make no causal claims.
We use the same family of metrics but apply it to a different object: the configuration of \emph{answer-class centroids} at the answer position.
This object is task-specific and reveals sparse, mid-depth peaks that statistics pooled over all tokens and positions average out.
We then show causally that these peaks mark where answers are written, where steering starts to work, and where steering vectors stop transferring.

\paragraph{Concept geometry and feature manifolds.}
Concepts in LLMs are often linearly represented~\citep{park2024linear,marks2024geometry}.
Categorical and hierarchical concepts form polytopes and orthogonal subspaces~\citep{park2025geometry}.
Periodic and numeric concepts live on multi-dimensional manifolds: circles for days and months~\citep{engels2025not}, Fourier and helical features for modular and integer arithmetic~\citep{nanda2023progress,zhong2023clock,kantamneni2025trigonometry}, and manifolds whose shape follows the symmetries of language statistics~\citep{karkada2026symmetry,modell2025origins}.
Most of this work characterizes geometry at a single, chosen layer.
When shape is compared across tasks or contexts, again usually at one fixed depth, the typical finding is that the relational geometry is preserved and only its position moves.
\citet{hu2026number}, using the same Procrustes disparity we use, find nearly identical number geometry across five tasks at 75\% depth while the subspace shifts.
\citet{hu2026shared} report context-specific displacements of word manifolds with preserved relational structure.
Other work shows that context can reshape or distort these manifolds~\citep{david2026context,zhang2026geometric,park2025iclr,tiblias2026hypothesis}.
Manifold-aware steering likewise operates at one late layer.
\citet{wurgaft2026manifold} fit splines through answer-class centroids at layer 28 of Llama-3.1-8B, chosen ``to ensure that concept geometries are fully computed''; related work steers along manifolds of beliefs, time, or output distributions~\citep{sarfati2026shape,modell2026probing,oozeer2026riemannian}.
\citet{gurnee2026manifolds} show that attention heads actively transform count manifolds across layers.
We hold the task fixed and vary depth.
Within a task, the shape of the answer-class configuration is far from invariant: it changes in a few large steps.
This tells practitioners from which layer centroid-based (linear or manifold) steering can be expected to work.

\paragraph{Activation steering and the choice of layer.}
Additive steering methods add a direction to the residual stream at a chosen layer~\citep{subramani2022extracting,turner2023activation,li2023inference,zou2023representation,rimsky2024steering}.
The direction is typically a difference of class means, which is causally more faithful than probe directions~\citep{marks2024geometry,arditi2024refusal,jorgensen2023improving} and optimal under a squared-error objective~\citep{im2025unified}.
In practice the layer is chosen by sweeping~\citep{turner2023activation,rimsky2024steering,tan2024analysing,chen2025persona,stolfo2025improving} or by hand-crafted filters~\citep{arditi2024refusal}.
Task and function vectors work best in intermediate layers and fall off sharply late~\citep{hendel2023incontext,todd2024function}.
Steerability varies widely across concepts and models~\citep{tan2024analysing,dasilva2025steering}.
Several recent works try to predict it: from the coherence of activation differences~\citep{braun2025understanding}, from per-input learned layer selectors~\citep{gadgil2026where}, and from class-separation criteria~\citep{dang2026selective}.
Most closely related is the linear accessibility profile of \citet{billa2026predicting}.
It is the logit-lens accuracy $A_{\mathrm{lin}}$ of the hidden state at each layer.
On binary concepts, peak $A_{\mathrm{lin}}$ predicts steering efficacy ($\rho = 0.86$--$0.91$) and the best steering layer ($\rho = 0.63$--$0.92$).
\citet{billa2026predicting} further argue that where a concept is decodable nonlinearly but $A_{\mathrm{lin}}$ is still low, difference-of-means steering fails.
We compare the two signals directly (Appendix~\ref{app:lap}), computing $A_{\mathrm{lin}}$ exactly as defined there on all our model--task pairs.
As point predictors of steering onset at natural strength and of the handoff layer, shape-change peaks and the first layer with $A_{\mathrm{lin}} > 0.1$ are comparable (mean absolute errors within 0.5 layers, no significant difference).
For the cross-layer transfer boundary, $A_{\mathrm{lin}}$ is more accurate.
The two signals differ as lower bounds.
At natural strength, steering already works before the highest shape peak in only 3 of 59 pairs, but before $A_{\mathrm{lin}}$ exceeds 0.1 in 17 (paired exact test, $p = 0.001$).
In 23 of 59 pairs, centroid-difference steering is effective at a layer where $A_{\mathrm{lin}} \le 0.1$.
We interpret these as cases where the answer-class structure is already in place but not yet aligned with the unembedding, as in the ``readable reorganization'' events of Section~\ref{sec:events}.
In our multi-class setting, therefore, low output alignment does not imply that difference-of-means steering fails.
The best-layer rule of \citet{billa2026predicting} (the layer of maximal $A_{\mathrm{lin}}$) targets peak efficacy and points to late layers, so it does not address onset.
Strength is another confound: raw coefficients are not comparable across layers, which motivates norm-relative or angular parameterizations~\citep{li2023inference,vu2025angular,aparin2026geometric}.
Steering vectors are sometimes observed to transfer to nearby layers, with similarity decaying with layer distance~\citep{rimsky2024steering}, and cross-layer pooling has been proposed to stabilize directions~\citep{jiang2026global}.
Our contribution is a geometric account of \emph{onset} and \emph{transfer}.
Measured with norm-relative strength, the earliest effective steering layer coincides with shape-change peaks, moving to an earlier peak as strength grows.
Vectors built before a peak barely transfer (mean 0.08).
At a fixed layer distance, transfer decreases with the cumulative shape change in between.
Unlike the logit-lens profile, our signal does not use the unembedding.
It therefore detects answer structure that is not yet aligned with the output vocabulary, which output-based diagnostics cannot separate from absence.

\paragraph{Information flow and the input-to-answer handoff.}
Causal mediation and interchange interventions~\citep{vig2020investigating,geiger2021causal,geiger2025causal}, causal tracing~\citep{meng2022locating}, and path patching~\citep{wang2023interpretability} localize where information is used.
Best practices recommend clean counterfactual inputs over noise corruption~\citep{zhang2024towards,heimersheim2024use}, which we follow.
A recurring finding is that attention moves information from input tokens to the final position in a specific layer window, after which MLPs at the final position write the answer.
This has been shown for factual recall~\citep{geva2023dissecting,merullo2024language,hernandez2024linearity}, for arithmetic~\citep{stolfo2023mechanistic,nikankin2025arithmetic}, and with inspection or attribution tools~\citep{ghandeharioun2024patchscopes,ferrando2024information}.
For the cyclic tasks we study, several papers place this step at specific layers:
\begin{itemize}
  \item \citet{engels2025not} observe that the start day or month is copied to the final token at layers 15--17 in Mistral-7B, ``which is why interventions drop off there''.
  \item \citet{feucht2026arithmetic} show that Llama-3.1-8B copies the offset to the last token by about layer 15 and computes a base-10 sum with a handful of MLP neurons at layer 18; the circular geometry of the output concept appears only around layers 22--25.
\end{itemize}
Multi-hop questions add further layer structure~\citep{yang2024large,biran2024hopping,yang2025shortcuts,yu2025back,lindsey2025biology,ameisen2025circuit}, though answers may become decodable before bridge entities~\citep{liu2026layerorder}.
Several works locate a point after which the input is no longer needed:
\begin{itemize}
  \item \citet{sia2024where} find this point for in-context translation.
  \item \citet{pola2025where} find a patching ``onset'' after which swapping instruction keywords stops changing the answer.
  \item \citet{ma2026wheres} describe a ``handoff'' of causal control from a rhyme word to a newline token.
\end{itemize}
Intermediate positions such as label words and template tokens can act as relays~\citep{wang2023label,bai2026identifying}, as distinct from attention sinks~\citep{xiao2024efficient}.
Most directly, \citet{haim2026emergent} steer the input tokens versus the final token with centroid differences in Llama-3.1-8B, Mistral-7B and Qwen2.5-7B on month, weekday and clock arithmetic.
They find a sharp crossover at roughly two-thirds depth, while the geometric quantities they track (participation ratio, angular distances) reorganize gradually.
We measure the same kind of crossover with both steering and patching, layer by layer, in six models and on retrieval as well as arithmetic tasks.
The crossover takes at most one layer in 46 of 53 pairs.
When the shape-change peak is a write event, it falls at the crossover layer: a sharp geometric signature where previous geometric measures saw a gradual change.
In models with multi-step writing, the answer reaches the last token through chat-template relay positions.
We use ``handoff'' in the positional sense of \citet{ma2026wheres}, not in the sense of the layer after a concept-allocation zone~\citep{henry2026geometric,henry2026concept}.

\paragraph{Closest work.}
Table~\ref{tab:related-compare} summarizes the works closest to ours.
The most closely related is concurrent work by \citet{arora2026causal}.
They decompose last-token activations on cyclic analogies with a functional ANOVA.
In Llama-3.1-8B, a pairwise relation term dominates around layers 15--17, and a three-way term organized by the answer emerges at layers 17--18, from which point steering with answer vectors becomes effective.
Some geometrically structured terms turn out to be causally inert.
Our results agree on this transition: our Llama shape peak and handoff for weekday and month fall at layers 17--18.
Our simple model also parallels their decomposition.
Before the peak, answer-grouped centroids are a blurred image of additive input features.
After it, an answer-organized interaction term dominates.
Their decomposition requires knowing the task's input factors.
Our shape signal needs only answer labels, which lets us cover retrieval and two-hop tasks.
It also lets us relate the transition to steering strength, cross-layer transfer, and the handoff between positions.

\begin{table*}[t]
  \centering
  \small   % 或 \footnotesize，根据需要调整
  \begin{tabular}{p{3cm}p{4cm}p{2cm}cccc}
    \toprule
    \textbf{Work} & \textbf{Geometric signal} & \textbf{Tasks} & \textbf{Depth} & \textbf{Onset} & \textbf{Transfer} & \textbf{Handoff} \\
    \midrule
    \citet{hu2026number} & Procrustes across tasks & numbers & -- & -- & -- & -- \\
    \citet{bhattacharya2026residual} & adjacent-layer Procrustes, token clouds & generic text & \checkmark & -- & -- & -- \\
    \citet{wurgaft2026manifold} & answer centroids, one layer & cyclic & -- & -- & -- & -- \\
    \citet{billa2026predicting} & logit-lens accessibility & binary concepts & \checkmark & \checkmark & -- & -- \\
    \citet{pola2025where} & none (patching) & instructions & -- & -- & -- & \checkmark \\
    \citet{haim2026emergent} & participation ratio, angles & cyclic & \checkmark & \checkmark & -- & \checkmark \\
    \citet{arora2026causal} & functional ANOVA terms & cyclic analogies & \checkmark & \checkmark & -- & -- \\
    \midrule
    Ours & adjacent-layer Procrustes, answer centroids & cyclic + retrieval & \checkmark & \checkmark & \checkmark & \checkmark \\
    \bottomrule
  \end{tabular}
  \caption{Closest prior and concurrent work. ``Depth'': geometry tracked across layers within a task; ``Onset'': earliest layer at which steering becomes effective; ``Transfer'': cross-layer transfer of steering vectors; ``Handoff'': causal control moving from input to answer positions.}
  \label{tab:related-compare}
\end{table*}

\section{Data}
\label{app:data}
% Appendix: data (tasks, prompts, accuracy). Referenced as app:data.

\paragraph{Prompts.}
Cyclic-arithmetic tasks use every combination of start item and offset $k \in \{1,\dots,6\}$ under three templates, e.g.\ for weekdays: ``What day is \{k\} after \{x\}?'', ``Today is \{x\}. What day will it be in \{k\}?'' and ``Starting from \{x\} and counting \{k\} forward, what day is it?''.
Retrieval tasks use six or eight cues per answer class, none of which contains the answer word, under three templates.
Examples (first template):
\begin{itemize}
  \item Landmark $\to$ city (12 cities): ``Which city is home to the Eiffel Tower?''
  \item Country $\to$ continent (6 continents): ``Which continent is France in?''
  \item Capital $\to$ continent (6 continents): ``Oslo is the capital of a country. On which continent is that country?''
  \item Object $\to$ color (8 colors): ``What color is a ripe strawberry?''
  \item In-context color (8 colors): ``Grace likes purple. Leo likes blue. Anna likes red. Emma likes white. What color does Anna like?''
  \item Story $\to$ emotion (8 emotions): ``Anna spent the whole afternoon laughing with her best friends at a sunny picnic. How does Anna feel?''
\end{itemize}
Each prompt is wrapped in the model's chat template with the system instruction ``Answer with only the name of the [day / month / \dots]. Do not explain.'' (Gemma-2 has no system role, so the instruction is prepended to the user turn).

\paragraph{Answers.}
The model's answer is the class whose surface forms (with and without a leading space, capitalized or not; digits for hours) receive the highest summed probability at the first generated token.
Tokens shared by several classes are dropped.
Hours in \new{Qwen2.5-7B, Qwen2.5-14B} and Gemma are tokenized digit by digit, so interventions on these \new{three} models use only targets two to nine\new{; Phi-4 encodes 10, 11 and 12 as single tokens}.

\paragraph{Accuracy and sample sizes.}
Table~\ref{tab:data} lists the number of prompts, the accuracy, and the number of correctly answered prompts used for patching.
Shape change is computed on all prompts of a task.
Mistral on hours is excluded from all analyses.
Four further pairs have accuracy below 0.55 (Llama and Mistral on letters, Gemma on hours, Mistral on emotions\new{; none for Qwen2.5-14B or Phi-4}); every main result holds when they are removed (Appendix~\ref{app:lowacc}).

\begin{table*}[t]
  \centering
  \small
  \setlength{\tabcolsep}{2pt}
  \begin{tabular}{lrcccccc}
    \hline
    \textbf{Task} & \textbf{Prompts} & \textbf{Qwen2.5-7B} & \textbf{Llama-3.1-8B} & \textbf{Mistral-7B} & \textbf{Gemma-2-9B} & \textbf{Qwen2.5-14B} & \textbf{Phi-4} \\
    \hline
    Weekday & 126 & 0.98 / 120 & 0.85 / 91 & 0.66 / 67 & 0.91 / 106 & 0.95 / 115 & 0.94 / 113 \\
    Month & 216 & 1.00 / 216 & 0.98 / 206 & 0.88 / 170 & 0.99 / 213 & 1.00 / 216 & 0.97 / 204 \\
    Hour & 216 & 0.67 / 91 & 0.96 / 199 & 0.06 / -- & 0.49 / 52 & 0.62 / 83 & 0.95 / 198 \\
    Letter & 468 & 0.80 / 317 & 0.45 / 153 & 0.42 / 148 & 0.70 / 285 & 0.89 / 387 & 0.84 / 330 \\
    Landmark $\to$ city & 216 & 0.97 / 210 & 0.99 / 212 & 0.99 / 214 & 0.99 / 214 & 0.99 / 214 & 0.98 / 211 \\
    Country $\to$ continent & 144 & 0.99 / 142 & 0.96 / 138 & 0.89 / 129 & 1.00 / 144 & 1.00 / 144 & 1.00 / 144 \\
    Capital $\to$ continent (2-hop) & 144 & 1.00 / 144 & 0.98 / 141 & 0.85 / 122 & 1.00 / 144 & 1.00 / 144 & 1.00 / 144 \\
    Object $\to$ color & 144 & 0.92 / 133 & 0.83 / 119 & 0.97 / 140 & 0.99 / 143 & 0.97 / 140 & 0.93 / 134 \\
    In-context color & 192 & 1.00 / 192 & 1.00 / 192 & 1.00 / 192 & 1.00 / 192 & 1.00 / 192 & 1.00 / 192 \\
    Story $\to$ emotion & 144 & 0.92 / 99 & 0.58 / 74 & 0.52 / 52 & 0.59 / 69 & 0.79 / 101 & 0.74 / 89 \\
    \hline
  \end{tabular}
  \caption{Tasks, number of prompts, and for each model the accuracy / number of correctly answered prompts with a matched patching partner.}
  \label{tab:data}
\end{table*}

  \paragraph{Smaller models.}
  Appendix~\ref{app:events} also uses four smaller instruction-tuned models:
  Qwen2.5-1.5B-Instruct and Qwen2.5-3B-Instruct~\citep{qwen2025qwen25}, Qwen3-4B~\citep{yang2025qwen3} and Llama-3.2-3B-Instruct~\citep{grattafiori2024llama3}.
  They use the same prompts, on the tasks they answer above chance (9 pairs: months and weekdays, and for Qwen3-4B also the two continent tasks).
  Gemma-2-2B-it~\citep{gemmateam2024gemma2} was also run on months but shows no peak.
  We have no handoff, steering or transfer experiments for these models, so they enter none of the main statistics.

  \paragraph{Models, licenses and compute.}
  \new{Candidate models were chosen by task accuracy alone. Qwen2.5-14B-Instruct~\citep{qwen2025qwen25} and Phi-4~\citep{abdin2024phi4} were added to the four original models. Llama-2-13B and Mistral-Nemo-12B were screened out for low task accuracy before any full run.}
  All models are publicly available and used for research under their respective licenses: Apache~2.0 (Qwen2.5-7B, \new{Qwen2.5-14B,} Qwen2.5-1.5B, Qwen3-4B,
  Mistral-7B), \new{MIT (Phi-4),} the Llama~3.1 and Llama~3.2 Community Licenses, the Gemma Terms of Use, and the Qwen Research License (Qwen2.5-3B).
  All experiments run inference only, with greedy decoding\new{. The original models ran} on four NVIDIA RTX 4090 GPUs (24\,GB) for about 20 hours (about 80 GPU-hours in
  total)\new{; Qwen2.5-14B and Phi-4, including their handoff runs, took about 40 additional A100 GPU-hours (NVIDIA A100, 80\,GB)}.
  We use PyTorch \new{2.8.0} and Hugging Face Transformers \new{5.18.0}; statistics are computed with NumPy and SciPy.
  We will release our prompt sets and code.

  \paragraph{Boundary counts and class balance.}
  All analyses use the 59 model--task pairs above chance (six models times ten tasks, minus Mistral on hours, accuracy 0.06).
  A boundary counts only where it is defined: the handoff in 53 pairs (in the six emotion-story pairs no single input token sets the answer), transfer in 58 (Gemma on emotions never reaches 0.9), the probe in 41 (largest one-layer rise at least 0.15), and patching, steering, and the two onsets in all 59, which makes 388 boundaries.
  Classes are balanced by construction: 18 prompts per arithmetic class (6 offsets times 3 templates) and 18 or 24 per retrieval class.
  The shape signal uses all prompts, correct or not, and each class enters as one centroid, so wrong answers do not unbalance it; only the interventions use correctly answered prompts, and dropping the four pairs with accuracy below .55 changes no result (Appendix~\ref{app:lowacc}).

  \paragraph{Harder tasks.}
  \label{app:harder}
  We add two tasks beyond single-word lookups on Qwen2.5-7B, Llama-3.1-8B and Phi-4 (24 conditions, 111 boundaries: the probe, patching, steering, handoff and onset at $\alpha = 1$).
  \emph{Multi-step arithmetic} has one to three operations, for example ``Mia has 5 apples. Mia buys 3 more. Mia gives 2 to a friend. How many apples does Mia have now?'', with answers 0--9; each is given plain (about 60 tokens) or padded with 24 unrelated sentences to roughly 250--300 tokens.
  \emph{Multiple-choice kinship} has two or three hops, for example ``Anna is Ben's mother. Ben is Carl's father. How is Anna related to Carl? A.~aunt B.~mother C.~grandmother D.~cousin'', with the options shuffled so that the answer class is a letter without content.
  The protocol is that of the main text: the shape change is computed at the last position, the handoff patches the whole user message, and steering uses centroids from the other two templates.
  Pooled over all conditions, the top-3 peaks hit \new{.52 (.85)} of the boundaries exactly (within $\pm 1$), against \new{.12 (.35)} for shifted peaks; the top-1 peak hits \new{.22 (.34)} against \new{.04 (.12)}.
  Table~\ref{tab:harder} gives each model and task, pooling the versions of a task.
  The top-1 peak is weak on Phi-4 arithmetic, where several peaks compete for the first rank; the top-3 peaks recover the advantage.
  Adding operations or distractor sentences does not move the boundaries away from the peaks.

  \begin{table}[t]
    \centering
    \footnotesize
    \setlength{\tabcolsep}{2.5pt}
    \resizebox{\columnwidth}{!}{%
    \begin{tabular}{llccccc}
      \hline
      Model & Task & $n$ & Top-1 & Shift & Top-3 & Shift \\
      \hline
      Qwen-7B & Arith. & 28 & \textbf{.32} (.71) & .05 (.14) & \textbf{.43} (.89) & .14 (.40) \\
      Qwen-7B & Kinship & 10 & \textbf{.10} (.20) & .05 (.14) & \textbf{.60} (.90) & .14 (.43) \\
      Llama-8B & Arith. & 26 & \textbf{.19} (.19) & .04 (.13) & \textbf{.54} (.85) & .13 (.35) \\
      Llama-8B & Kinship & 10 & \textbf{.40} (.50) & .04 (.12) & \textbf{.80} (1.00) & .12 (.35) \\
      Phi-4 & Arith. & 28 & \textbf{.07} (.07) & .03 (.10) & \textbf{.39} (.68) & .10 (.28) \\
      Phi-4 & Kinship & 9 & \textbf{.33} (.44) & .03 (.10) & \textbf{.78} (1.00) & .10 (.30) \\
      \hline
    \end{tabular}}
    \caption{Boundaries exactly on a peak (within $\pm 1$) in the harder tasks, with circularly shifted peaks as the null.}
    \label{tab:harder}
  \end{table}

\section{Shape change and peaks}
\label{app:peaks}
% Appendix: shape change and peaks. Referenced as app:peaks.

\paragraph{Computation.}
Equation~\eqref{eq:shape} is evaluated in the span of the two centered configurations, which has at most $2K$ dimensions, so the cost does not depend on $d$.
We use centroids rather than all prompts so that the measure reflects the geometry of the answer classes and not the spread within a class.

\paragraph{Peak definition.}
Peaks are searched from layer $0.25L$ on (rounded), where $L$ is the number of layers; earlier layers carry large changes from embedding and template processing.
A peak is a local maximum ($\Delta_\ell \geq \Delta_{\ell \pm 1}$) with $\Delta_\ell \geq 1.5 \times$ the median over the searched layers.
The same definition is used in every section.

\paragraph{Stability.}
Resampling the prompts within each class 100 times leaves the highest peak within one layer of its original position in a median of \new{93\%} of resamples.
The highest peak is less stable in \new{15 of the 59} pairs, mostly because two peaks of similar height compete; this is why our main statistics refer to the three highest peaks.
A cross-validated estimate of shape change, which compares unbiased class-distance matrices between disjoint halves of the prompts, confirms the highest peak as a genuine reorganization in \new{40 of the 59} pairs; most of the rest have too few prompts per class to decide.

  \paragraph{Thresholds.}
  All thresholds were set to round values before the analysis and not tuned. The conclusions of Section~\ref{sec:events} hold in all 144
  combinations of jump threshold (0.05--0.20), peak threshold (1.25--3 times the median), window ($0$, $\pm 1$, $\pm 2$ layers) and start of the
  search (20--33\% of depth). They also hold in all 135 combinations of the rule-specific thresholds: prior patching success for a concentration
  (0.4--0.8), probe jump (0.10--0.20), probe level (0.7--0.9) and the causal ceiling for a readable reorganization (0.1--0.3). Across these
  settings, the highest peak is a write in \new{61--64\%} of pairs, against \new{21--24\%} of other layers.

  \paragraph{Rises.}
  A rise of the probe, patching or steering counts as a boundary only if it exceeds 0.1 in one layer (0.15 for the probe, which leaves 41 pairs).

  \paragraph{Controls.}
  The circular-shift null of Table~\ref{tab:main} keeps each pair's peaks but moves them in depth.
  Three stricter controls keep their depths realistic, and a fourth baseline uses the logit lens.
  \emph{Other family}: each pair receives the top-$k$ peaks of each task of the other task family (cyclic arithmetic or retrieval) on the same model; hit rates are averaged over these tasks, and $p$-values draw one task per boundary (2{,}000 draws).
  Tasks of the same family, such as weekday and month, are near-identical computations, so their peaks are not an informative control and are not used.
  \emph{Other model}: the peaks of the same task in each of the other models, with the peak layers converted by relative depth (layer divided by the number of layers).
  \emph{Intervention layers}: this control uses no peaks; for each pair and boundary type, it takes the three most frequent boundary layers of that type among the tasks of the other family on the same model (with a single layer, the median, it hits \new{.05 (.24)}, against \new{.34 (.49)} for the highest peak).
  It therefore needs interventions on the model before it can be used.
  The \emph{logit lens} baseline is the single first layer with $A_{\mathrm{lin}} > 0.1$ (Section~\ref{sec:onset-lap}).
  Table~\ref{tab:controls-k} gives the hit rates of all boundaries for $k = 1, 3, 5$.

  \begin{table}[t]
    \centering
    \small
    \setlength{\tabcolsep}{4pt}
    \begin{tabular}{lccc}
      \hline
      Peaks from & Top-1 & Top-3 & Top-5 \\
      \hline
      Own pair & \textbf{.34} (.49) & \textbf{.52} (.81) & \textbf{.55} (.89) \\
      Other family & .07 (.29) & .17 (.55) & .25 (.71) \\
      Other model & .06 (.18) & .15 (.45) & .22 (.61) \\
      Circular shift & .04 (.11) & .11 (.32) & .17 (.48) \\
      \hline
    \end{tabular}
    \caption{Boundaries exactly on a peak (within $\pm 1$) for the top-$k$ peaks of the pair and of the controls, over all 388 boundaries. Every control is below the own peaks at every $k$ ($p < 0.001$).}
    \label{tab:controls-k}
  \end{table}

  \paragraph{Ablations of Eq.~\eqref{eq:shape}.}
  \label{app:ablation}
  We drop one step of Eq.~\eqref{eq:shape} at a time, and compare with magnitude-only measures, on Qwen2.5-7B and Llama-3.1-8B (all ten tasks, half of the prompts; 68 and 66 boundaries of Table~\ref{tab:main}, within $\pm 1$ of a top-3 peak of the measure; the null shifts the measure's peaks circularly and is .3--.4).
  Magnitude alone, the norm of the residual stream or the norms of the class centroids, misses the boundaries.
  Without the unit norm the peaks change by one boundary per model; without centring or without the rotation they weaken, most strongly without the rotation in Qwen: all class directions rotate together from layer to layer, and the shared rotation buries the reorganization.
  With none of the three, the raw movement of the centroids is at chance.
  The unit norm is not needed to locate the boundaries; we keep it so that $\Delta_\ell$ is a bounded, scale-invariant shape distance, with $\Delta_\ell = \sin^2\theta_\ell$ for the angular distance used in Section~\ref{sec:transfer-cumulative}.
  The measure also counts stretching some directions and shrinking others as shape change, since only one overall scale is divided out.

  \begin{table}[t]
    \centering
    \small
    \setlength{\tabcolsep}{4pt}
    \begin{tabular}{lcc}
      \hline
      Measure & Qwen & Llama \\
      \hline
      Eq.~\eqref{eq:shape} & .94 & .82 \\
      Residual-stream norm & .65 & .44$^\dagger$ \\
      Per-class centroid norms & .51$^\dagger$ & .09$^\dagger$ \\
      Eq.~\eqref{eq:shape} without unit norm & .96 & .83 \\
      Eq.~\eqref{eq:shape} without centring & .79 & .76 \\
      Eq.~\eqref{eq:shape} without rotation & .07$^\dagger$ & .56 \\
      Raw centroid displacement & .29$^\dagger$ & .17$^\dagger$ \\
      \hline
    \end{tabular}
    \caption{Boundaries within one layer of a top-3 peak of each measure. $^\dagger$: not above the null ($p > .05$).}
    \label{tab:ablation}
  \end{table}

  \paragraph{Grouping by the input.}
  Grouping the last-token states by the start item instead of the correct answer weakens the signal.
  On weekdays and months in Qwen2.5-7B and Llama-3.1-8B (28 boundaries), the answer-grouped peaks of Eq.~\eqref{eq:shape} hit the boundaries \new{.54 (.82)} at top-1 and \new{.64 (1.00)} at top-3, against \new{.29 (.57)} and \new{.54 (.82)} for input-grouped peaks and \new{.04--.05 (.14)} and \new{.13--.14 (.36--.37)} for shifted peaks.
  Before the answer is computed, answer-grouped centroids are a blurred image of the input (Section~\ref{sec:theory}), so grouping by the input is the natural alternative; it marks the boundaries less well.

  \paragraph{Peaks and boundaries from disjoint prompts.}
  \label{app:split}
  Table~\ref{tab:main} computes the peaks and the boundaries from the same prompts.
  We therefore split the prompts of each task into two halves; half A gives only the peaks, and half B gives the boundaries (the handoff, the largest rise of patching and of steering, and the steering onset at $\alpha = 1$).
  We use all six models on weekday, month, landmark$\to$city and country$\to$continent (63, 108, 108 and 72 prompts per half), which gives 24 model--task pairs and 95 boundaries.
  Peaks of half A lie within one layer of \new{86\%} of the half-B boundaries (\new{64\%} exactly); peaks of half B itself give \new{87\%} (\new{59\%}), and shifted peaks \new{31\%} ($p < 0.001$).
  The top-3 peaks of the two halves agree within one layer in \new{78\%}.
  Hit rates by boundary are \new{.96, .96, .83 and .70} (half A) for the handoff, patching, steering and onset, and by model they range from \new{.62} (Phi-4) to \new{1.00} (both Qwen models).

  \paragraph{Results by model.}
  Table~\ref{tab:permodel} splits the boundaries of Table~\ref{tab:main} by model.

  \begin{table*}[t]
    \centering
    \footnotesize
    \setlength{\tabcolsep}{3pt}
    \renewcommand{\arraystretch}{1.12}
    \begin{tabularx}{\textwidth}{lXccccccccc}
      \hline
      \rowcolor{hdr} & \textbf{Target layer} & $n$ & \begin{tabular}[c]{@{}c@{}}\textbf{Null}\\\textbf{($\pm1$)}\end{tabular} & \begin{tabular}[c]{@{}c@{}}\textbf{Mean}\\\textbf{dist.}\end{tabular} & \textbf{Gemma} & \textbf{Llama} & \textbf{Mistral} & \textbf{Qwen-7B} & \textbf{Qwen-14B} & \textbf{Phi-4} \\
      \hline
      \multirow{3}{*}{\S\ref{sec:events}} & Largest rise of the probe & 41 & \textcolor{nullc}{32\%} & 0.76 & \cellcolor{mid}86\% & \cellcolor{hi}100\% & \cellcolor{mid}83\% & \cellcolor{mid}78\% & \cellcolor{hi}100\% & \cellcolor{mid}71\% \\
       & Largest rise of patching & 59 & \textcolor{nullc}{32\%} & 0.90 & \cellcolor{mid}70\% & \cellcolor{mid}70\% & \cellcolor{hi}100\% & \cellcolor{hi}90\% & \cellcolor{mid}70\% & \cellcolor{hi}90\% \\
       & Largest rise of steering & 59 & \textcolor{nullc}{32\%} & 0.90 & \cellcolor{hi}90\% & \cellcolor{mid}80\% & \cellcolor{mid}89\% & \cellcolor{hi}90\% & \cellcolor{mid}70\% & \cellcolor{mid}80\% \\
            \hline
      \S\ref{sec:handoff} & Handoff & 53 & \textcolor{nullc}{31\%} & 0.81 & \cellcolor{lo}67\% & \cellcolor{mid}89\% & \cellcolor{mid}88\% & \cellcolor{hi}100\% & \cellcolor{mid}78\% & \cellcolor{mid}78\% \\
      \hline
      \multirow{2}{*}{\S\ref{sec:onset}} & Steering onset, $\alpha = 1$ & 59 & \textcolor{nullc}{32\%} & 1.07 & \cellcolor{mid}80\% & \cellcolor{mid}70\% & \cellcolor{hi}100\% & \cellcolor{hi}90\% & \cellcolor{mid}70\% & \cellcolor{mid}80\% \\
       & Steering onset, $\alpha = 8$ & 59 & \textcolor{nullc}{31\%} & 1.25 & \cellcolor{lo}50\% & \cellcolor{hi}90\% & \cellcolor{mid}89\% & \cellcolor{mid}80\% & \cellcolor{lo}30\% & \cellcolor{hi}90\% \\
      \hline
      \S\ref{sec:transfer} & Largest rise of steering-vector transfer & 58 & \textcolor{nullc}{32\%} & 0.91 & \cellcolor{mid}78\% & \cellcolor{mid}80\% & \cellcolor{hi}100\% & \cellcolor{hi}100\% & \cellcolor{mid}70\% & \cellcolor{mid}70\% \\
      \hline
    \end{tabularx}
    \caption{\textbf{The match holds in every model.} The same boundaries as in Table~\ref{tab:main}, split by model. Cells give the fraction of the model's pairs whose target layer lies within one layer of one of the three highest peaks (dark green: $\geq 90\%$; light green: 70--89\%; red: $< 70\%$). \emph{Null}: the same fraction with the peaks of each pair circularly shifted within the late layers (10{,}000 shifts, $p < 0.001$ in every row). \emph{Mean dist.}: mean distance to the nearest peak, in layers.}
    \label{tab:permodel}
  \end{table*}

\section{Interventions and event types}
\label{app:interventions}
% Appendix: interventions and event types. Referenced as app:interventions.
\paragraph{Targets and partners.}
All interventions use only prompts that the model answers correctly, and each asks the model to produce a specific target answer.
For cyclic arithmetic, each prompt with start $s$ and offset $k$ receives a new start $s' = s + j$, with $j$ cycling over $1,\dots,n-1$ across prompts; the target is $s' + k$.
The patching partner is a correctly answered prompt from the same template with start $s'$ and the same $k$.
For retrieval, the target is the original answer plus $j$ (modulo the number of classes), and the partner is a correctly answered prompt from the same template whose answer is the target and whose cue differs.
An intervention succeeds when the model's answer becomes the target.
Random directions of equal norm are the control.

\paragraph{Positions.}
The input token is the last token of the start item or cue.
For in-context color it is the color word bound to the queried person.
For emotions it is the last token of the story; a variant that steers every story token is reported separately.
The answer positions run from the final question mark to the end of the prompt, including the chat-template tokens (two tokens for Mistral, \new{five for Phi-4,} six for the other models).

\paragraph{Steering.}
At the input token, the direction for cyclic arithmetic is the difference between the centroids of the new and the original start items.
For retrieval, it is the difference between the target and original answer-class centroids at the cue token, excluding prompts with the same cue.
At the answer positions, it is the difference between the target and original answer-class centroids at each position.
All centroids use the other two templates and correctly answered prompts only.
The strength $\alpha$ is in units of this difference; $\alpha = 1$ moves a state from its class centroid to the target centroid.
The strength sweep (Section~\ref{sec:onset}) scales the direction by $\alpha \in \{1, 2, 4, 8\}$, or sets its norm to $c\,\|h\|$ with $c \in \{0.1, 0.2, 0.4, 0.8\}$.
Random directions of the same norm are applied at $\alpha = 8$ and $c \in \{0.4, 0.8\}$.
For cross-layer transfer (Section~\ref{sec:transfer}), the direction built at layer $X$ is normalized and rescaled to the norm of layer $Y$'s own centroid difference.

\paragraph{Boundaries.}
For each model--task pair we read three boundaries off these interventions, and classify the event at each peak:
\begin{itemize}
  \item the \emph{handoff layer}, the first layer at which patching the input token falls below half of its maximum success;
  \item the \emph{steering onset} at strength $\alpha$, the first layer at which steering the answer positions succeeds on at least half of the prompts;
  \item the \emph{transfer} of a layer $X$, the mean success when the centroid-difference vector built at $X$ is rescaled and applied at each layer $Y$ where steering with $Y$'s own vector succeeds ($\geq 0.9$);
  \item the \emph{event} at each peak, defined below from which signals jump within one layer of it.
\end{itemize}

\paragraph{Event types.}
At each late layer we check which per-layer signals jump within one layer of it.
A jump is a rise of at least 0.10 in a success rate between adjacent layers, or of at least 0.15 in probe accuracy.
The signals are: patching and steering of all answer positions and of the last position only; a linear identity probe for the answer (cross-validated, grouped by cue for retrieval); the logit-lens probability of the answer; and patching restricted to the subspace spanned by the class centroids.
The rules are applied in order:
\begin{itemize}
  \item \emph{concentration}: the centroid-subspace patching jumps, and patching of the full state already succeeded ($\geq 0.6$) two layers earlier;
  \item \emph{write}: any patching or steering signal jumps;
  \item \emph{readable reorganization}: the probe jumps or is already $\geq 0.8$, while every causal signal at the next layer is below 0.2;
  \item \emph{vocabulary alignment}: only the logit lens jumps;
  \item otherwise, \emph{no event}.
\end{itemize}

\section{Events at Shape-Change Peaks}
\label{app:events}
% Appendix: events at shape-change peaks (supplements Section 4). Referenced as app:events.
% Numbers: paper_plan/events_v2/summary_v2.md; small models from events_pack/results/events/events.csv (v1 protocol).

This appendix gives the per-pair events behind Section~\ref{sec:events}.
Signals and rules are defined in Appendix~\ref{app:interventions}.
All causal signals use the same prompts, targets and success criterion as the handoff and steering experiments.

\subsection{Per-pair events}

\begin{figure*}[t]
    \centering
    \includegraphics[width=\linewidth]{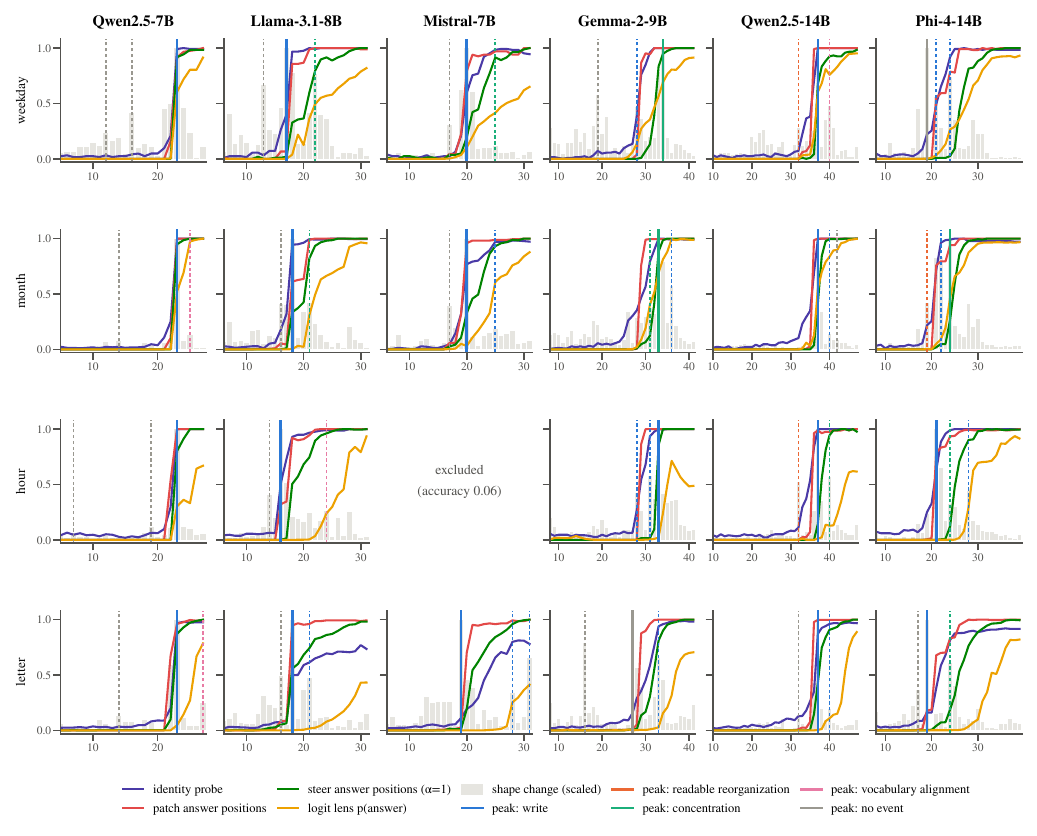}
    \caption{Signals at the answer positions for the arithmetic tasks. Gray bars: adjacent-layer shape change
  (scaled within each panel). Lines: identity probe, patching and steering success at all answer positions
  ($\alpha = 1$), and logit-lens probability of the answer. Vertical lines: the three highest peaks, colored by
  event (solid: highest peak). Mistral on hours is excluded.}
    \label{fig:events-all}
  \end{figure*}

\begin{figure*}[t]
    \centering
    \includegraphics[width=\linewidth]{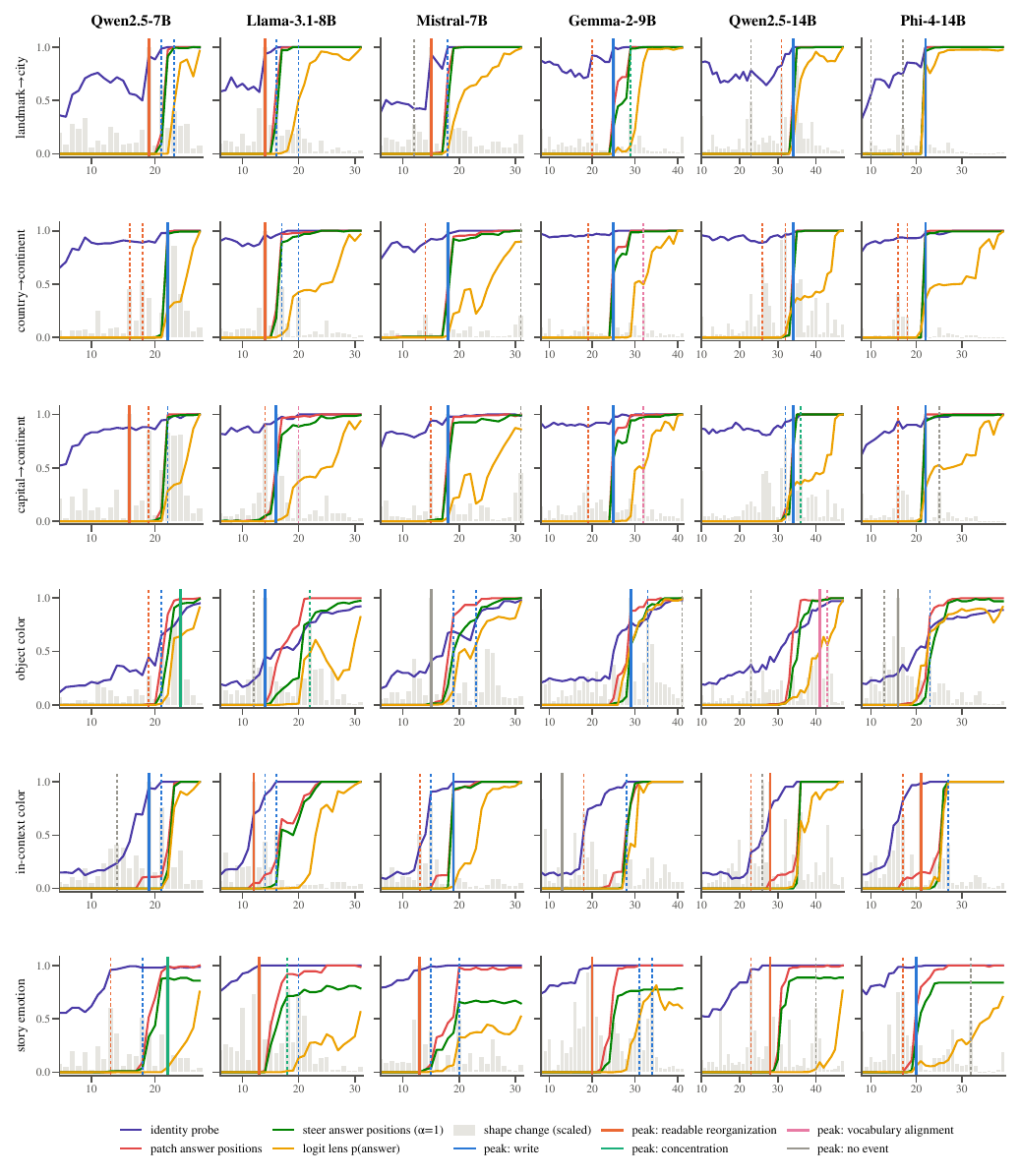}
    \caption{Signals at the answer positions for the retrieval tasks; layout as in Figure~\ref{fig:events-all}.}
    \label{fig:events-all-retr}
  \end{figure*}

Table~\ref{tab:events-all} lists the three highest peaks of every model--task pair and the event at each.
Figures~\ref{fig:events-all} and~\ref{fig:events-all-retr} show the underlying signals.
Three regularities are visible.
\begin{itemize}
  \item In arithmetic tasks, the highest peak is a write in \new{18 of 23} pairs, and \new{only three peaks are readable reorganizations (Qwen2.5-14B on weekdays and hours, layer 32; Phi-4 on months, layer 19)}.
  \item In retrieval tasks, readable-reorganization peaks typically precede a write peak by two to six layers.
  \item In every pair with a handoff layer, each concentration peak lies after the handoff (Section~\ref{sec:handoff}), that is, after the answer has been written.
\end{itemize}

\begin{table*}[t]
  \centering
  \small
  \setlength{\tabcolsep}{2pt}
  \begin{tabular}{lcccccc}
    \hline
    \textbf{Task} & \textbf{Qwen2.5-7B} & \textbf{Llama-3.1-8B} & \textbf{Mistral-7B} & \textbf{Gemma-2-9B} & \textbf{Qwen2.5-14B} & \textbf{Phi-4} \\
    \hline
    Weekday & 12--, 16--, \textbf{23}W & 13--, \textbf{17}W, 22C & 17--, \textbf{20}W, 25C & 19--, 28W, \textbf{34}C & 32R, \textbf{37}W, 40\new{V} & \textbf{19}--, 21W, 24W \\
    Month & 14--, \textbf{23}W, 25\new{V} & 16--, \textbf{18}W, 21C & 17--, \textbf{20}W, 25W & 31C, \textbf{33}C, 36W & \textbf{37}W, 40W, 42-- & 19R, 22W, \textbf{24}C \\
    Hour & 7--, 19--, \textbf{23}W & 14--, \textbf{16}W, 24\new{V} & excluded & 28W, 31W, \textbf{33}W & 32R, \textbf{37}W, 40C & \textbf{21}W, 24C, 28W \\
    Letter & 14--, \textbf{23}W, 27\new{V} & 16--, \textbf{18}W, 21W & \textbf{19}W, 28W, 31W & 16--, \textbf{27}--, 33W & 32--, \textbf{37}W, 40W & 17--, \textbf{19}W, 24C \\
    Landmark $\to$ city & \textbf{19}R, 21W, 23W & \textbf{14}R, 16W, 20W & 12--, \textbf{15}R, 18W & 20R, \textbf{25}W, 29C & 23--, 31R, \textbf{34}W & 10--, 17--, \textbf{22}W \\
    Country $\to$ continent & 16R, 18R, \textbf{22}W & \textbf{14}R, 17W, 20W & 14R, \textbf{18}W, 31-- & 19R, \textbf{25}W, 32\new{V} & 26R, 32R, \textbf{34}W & 16R, 18R, \textbf{22}W \\
    Capital $\to$ continent & \textbf{16}R, 19R, 22W & 14R, \textbf{16}W, 20\new{V} & 15R, \textbf{18}W, 31-- & 19R, \textbf{25}W, 32\new{V} & 32W, \textbf{34}W, 36C & 16R, \textbf{22}W, 25-- \\
    Object $\to$ color & 19R, 21W, \textbf{24}C & 12--, \textbf{14}W, 22C & \textbf{15}--, 19W, 23W & \textbf{29}W, 33W, 41-- & 23--, \textbf{41}\new{V}, 43\new{V} & 13--, \textbf{16}--, 23W \\
    In-context color & 14--, \textbf{19}W, 21W & \textbf{12}R, 14W, 16W & 13R, 15W, \textbf{19}W & \textbf{13}--, 18R, 28W & 23R, 26--, \textbf{28}R & 17R, \textbf{21}R, 27W \\
    Story $\to$ emotion & 13R, 18W, \textbf{22}C & \textbf{13}R, 18C, 20W & \textbf{13}R, 15W, 20W & \textbf{20}R, 31W, 34W & 23R, \textbf{28}R, 40-- & 17R, \textbf{20}W, 32-- \\
    \hline
  \end{tabular}
  \caption{The three highest shape-change peaks of each pair (layer and event; the highest peak in bold). W: write; R: readable reorganization; C: concentration; V: vocabulary alignment; --: no event.}
  \label{tab:events-all}
\end{table*}

\subsection{Which signals jump at peaks}

For each signal, we collect every jump in the late layers and ask whether it lies within one layer of one of the three highest peaks (Table~\ref{tab:jumps}).
Jumps of the identity probe and of interventions on all answer positions concentrate at peaks.
Interventions on the last position alone concentrate less, because in models with multi-step writing the last position is reached after the write (Section~\ref{sec:events-steps}).
Logit-lens jumps are close to the random baseline.

\begin{table}[t]
  \centering
  \small
  \begin{tabular}{lcc}
    \hline
    \textbf{Signal} & \textbf{Near a peak} & \textbf{Jumps} \\
    \hline
    Identity probe                   & .85 & 73 \\
    Steering, all answer positions   & .73 & 146 \\
    Patching, all answer positions   & .73 & 129 \\
    Patching, last position          & .60 & 149 \\
    Steering, last position          & .54 & 162 \\
    Logit lens                       & .44 & 186 \\
    \hline
    Random late layer                & .30 & -- \\
    \hline
  \end{tabular}
  \caption{Fraction of signal jumps within one layer of one of the three highest shape-change peaks (59 pairs).}
  \label{tab:jumps}
\end{table}

\subsection{Readable reorganizations and the logit lens}

Among the three highest peaks, \new{38} are readable reorganizations and \new{77} are writes.
At \new{35 of the 38} readable-reorganization peaks, the logit-lens probability of the answer is below 0.001\new{, and at all but one it is below 0.01}; the logit-lens accuracy $A_{\mathrm{lin}}$ is at most 0.1 \new{at all but the same one (Qwen2.5-14B on country $\to$ continent, layer 32: probability 0.03, $A_{\mathrm{lin}} = 0.30$)}.
Causal success reaches 0.3 a median of 4 layers later (mean \new{4.7}), and the logit lens reaches 0.1 a median of 6 layers later (mean \new{6.8}).
At write peaks, causal success rises at the peak itself (median 0 layers) and the logit lens follows after a median of 1 layer.
Even at write peaks, the logit-lens probability is still below 0.01 in \new{32\%} of cases.

\subsection{Threshold sensitivity}

We repeat the classification under 144 settings: jump threshold 0.05, 0.10, 0.15 or 0.20; peak threshold 1.25, 1.5, 2 or 3 times the median; window 0, $\pm 1$ or $\pm 2$ layers; and search start at 20\%, 25\% or 33\% of depth.
In all 144 settings, the highest peak is a write more often than non-peak layers (by a factor of \new{2.3 to 8.1, median 2.9}), and carries no event less often.
\new{Only one highest peak (Qwen2.5-14B, object color) is a pure vocabulary alignment, and only in 48 of the 144 settings. In every setting, at most four readable-reorganization peaks have a logit-lens probability of 0.001 or more.}

\subsection{An alternative causal protocol and smaller models}

We also test an alternative causal signal: we patch randomly paired prompts and measure the normalized logit difference instead of whether the answer switches.
Under this protocol, across 49 pairs that include four smaller models and Mistral on hours (excluded from the main analyses), the highest peak is a write in 69\% of pairs, compared with 33\% of non-peak layers.
No highest peak is a pure vocabulary alignment.

For the smaller models (Qwen2.5-1.5B and -3B, Qwen3-4B, and Llama-3.2-3B; 9 pairs), only this protocol is available.
Their highest peaks are writes in 7 of 9 pairs (all of the arithmetic pairs), compared with 27\% of non-peak layers.

\section{Handoff of Causal Control}
\label{app:handoff}
% Appendix: handoff of causal control (supplements Section 5). Referenced as app:handoff.
% Numbers: results/handoff_all/table.csv, results/handoff_patch/robust/{ci,sensitivity_summary}.csv (v2, first-peak definition),
% handoff_tentative_paper/patching/decomposition/NOTES.md, handoff_tentative_paper/steering/emotion_story/NOTES.md.

This appendix gives the per-pair results behind Section~\ref{sec:handoff}.
Interventions are defined in Appendix~\ref{app:interventions}.

\subsection{Per-pair results}

\begin{figure*}[p]
    \centering
    \includegraphics[width=\linewidth]{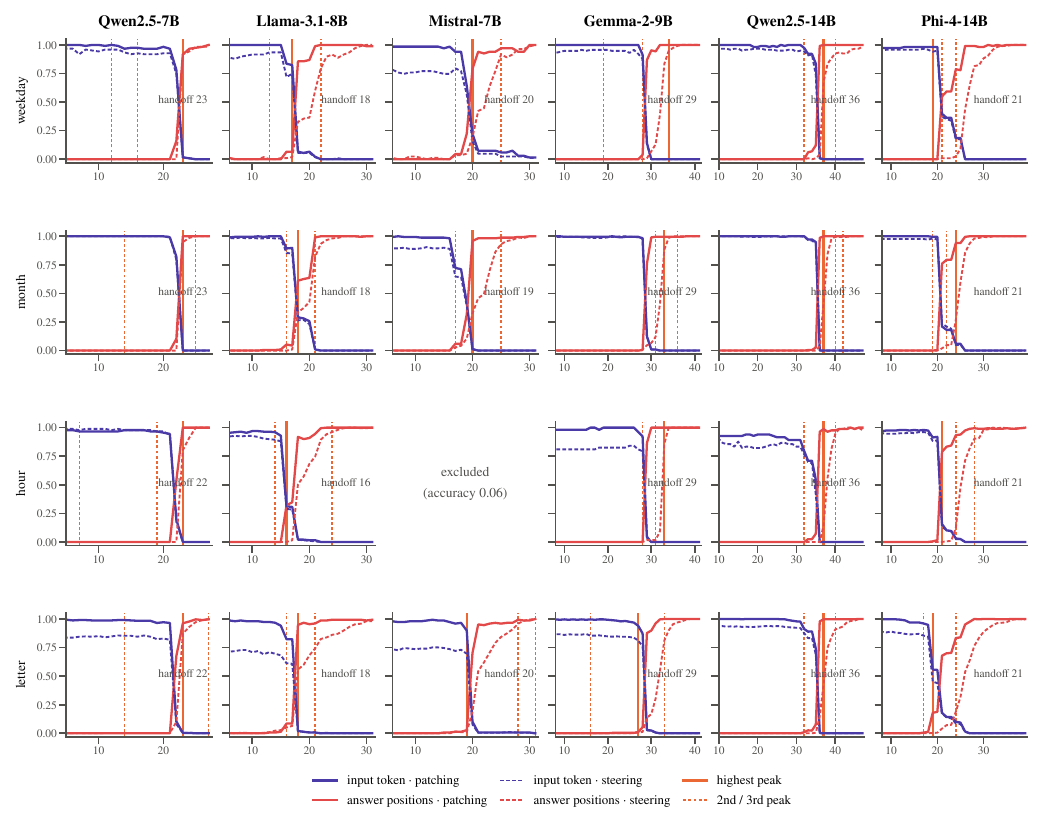}
    \caption{Handoff curves for the cyclic-arithmetic pairs: patching (solid) and steering (dashed) of the input token (violet) and of the answer
  positions (red). Orange lines mark the three highest peaks (solid: highest). Each panel gives the handoff layer.}
    \label{fig:handoff-all}
  \end{figure*}

\begin{figure*}[p]
    \centering
    \includegraphics[width=\linewidth]{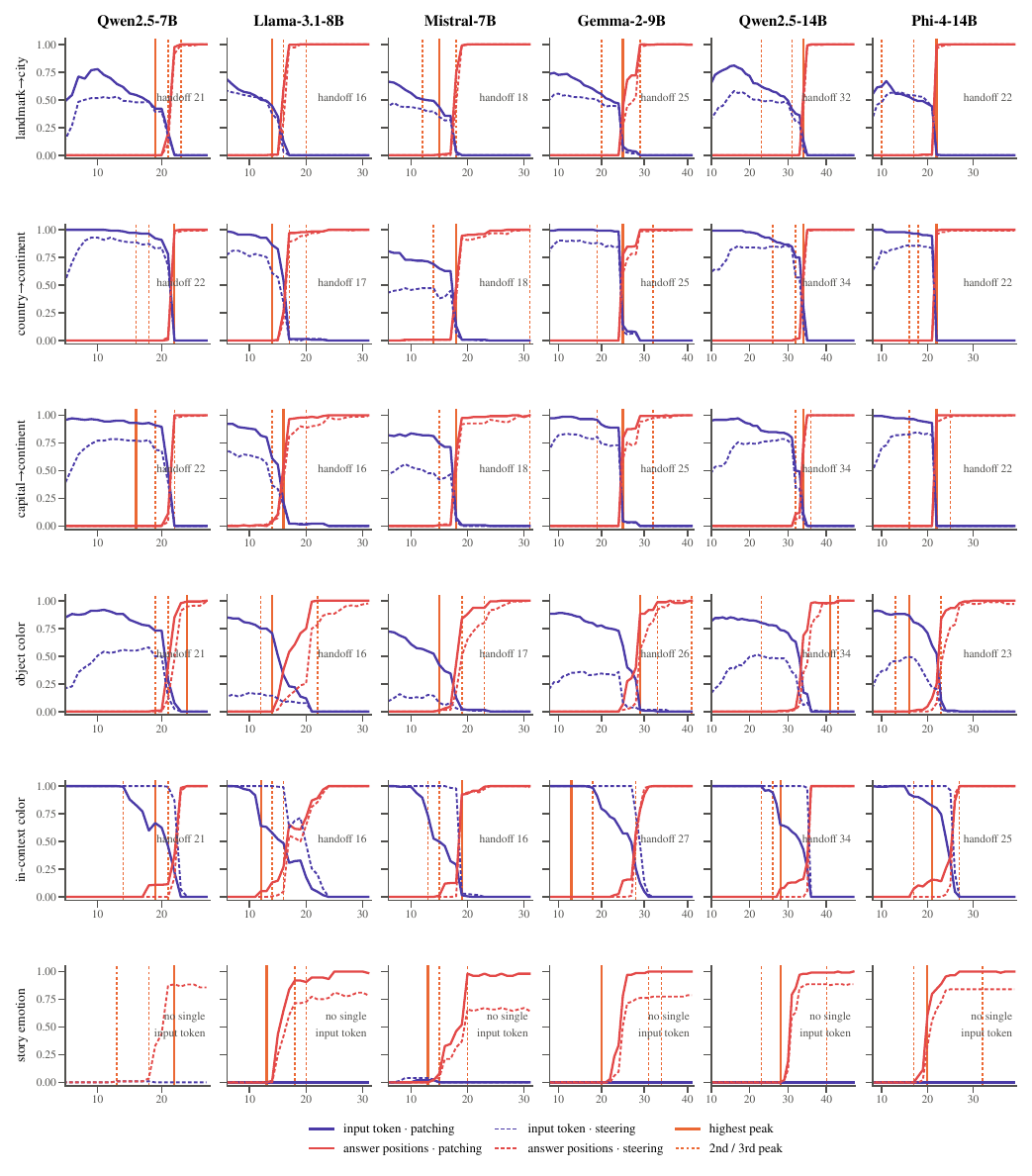}
    \caption{Handoff curves for the retrieval pairs, as in Figure~\ref{fig:handoff-all}. Emotion stories have no single input token that controls
  the answer, so no handoff layer is defined.}
    \label{fig:handoff-all-retr}
  \end{figure*}

Table~\ref{tab:handoff-all} lists, for every pair:
\begin{itemize}
  \item the three highest peaks;
  \item the handoff layer measured by patching, with a 95\% interval, and by steering;
  \item the gap between the handoff and the first layer at which intervening on the answer positions succeeds;
  \item the number of prompts.
\end{itemize}
The intervals come from a parametric bootstrap of the per-layer success rates (2{,}000 draws).
Their median width is 0 layers and their maximum width is 3 layers.
\new{For Qwen2.5-14B and Phi-4, handoff patching and the full-vocabulary logit lens were run with independent re-implementations of our scripts, based on the protocol described here; on Qwen2.5-7B, these re-implementations reproduce all nine handoff layers exactly and the curves to within 0.03.}
Figures~\ref{fig:handoff-all} and~\ref{fig:handoff-all-retr} show the curves for the cyclic-arithmetic and retrieval pairs.

\begin{table*}[t]
  \centering
  \small
  \setlength{\tabcolsep}{5pt}
  \begin{tabular}{llcccccr}
    \hline
    \textbf{Task} & \textbf{Model} & \textbf{Top-3 peaks} & \begin{tabular}[c]{@{}c@{}}\textbf{Handoff}\\\textbf{patch [95\%]}\end{tabular} & \begin{tabular}[c]{@{}c@{}}\textbf{Handoff}\\\textbf{steer}\end{tabular} & \begin{tabular}[c]{@{}c@{}}\textbf{Gap}\\\textbf{patch}\end{tabular} & \begin{tabular}[c]{@{}c@{}}\textbf{Gap}\\\textbf{steer}\end{tabular} & $n$ \\
    \hline
    \multirow{6}{*}{Weekday} & Qwen & 12, 16, \textbf{23} & 23 [23, 23] & 23 & 0 & 0 & 120 \\
     & Llama & 13, \textbf{17}, 22 & 18 [18, 18] & 18 & 0 & 3 & 91 \\
     & Mistral & 17, \textbf{20}, 25 & 20 [20, 20] & 20 & 0 & 3 & 67 \\
     & Gemma & 19, 28, \textbf{34} & 29 [29, 29] & 29 & 0 & 4 & 106 \\
     & Qwen-14B & 32, \textbf{37}, 40 & 36 [36, 36] & 36 & 0 & 1 & 115 \\
     & Phi-4 & \textbf{19}, 21, 24 & 21 [21, 21] & 21 & 0 & 6 & 113 \\
    \hline
    \multirow{6}{*}{Month} & Qwen & 14, \textbf{23}, 25 & 23 [23, 23] & 23 & 0 & 0 & 216 \\
     & Llama & 16, \textbf{18}, 21 & 18 [18, 18] & 18 & 0 & 3 & 206 \\
     & Mistral & 17, \textbf{20}, 25 & 19 [19, 19] & 19 & 1 & 4 & 170 \\
     & Gemma & 31, \textbf{33}, 36 & 29 [29, 29] & 29 & 0 & 4 & 213 \\
     & Qwen-14B & \textbf{37}, 40, 42 & 36 [36, 36] & 36 & 0 & 2 & 216 \\
     & Phi-4 & 19, 22, \textbf{24} & 21 [21, 21] & 21 & 0 & 4 & 204 \\
    \hline
    \multirow{5}{*}{Hour} & Qwen & 7, 19, \textbf{23} & 22 [22, 22] & 22 & 0 & 1 & 91 \\
     & Llama & 14, \textbf{16}, 24 & 16 [16, 16] & 16 & 2 & 2 & 199 \\
     & Gemma & 28, 31, \textbf{33} & 29 [29, 29] & 29 & 0 & 4 & 52 \\
     & Qwen-14B & 32, \textbf{37}, 40 & 36 [35, 36] & 35 & 0 & 3 & 83 \\
     & Phi-4 & \textbf{21}, 24, 28 & 21 [21, 21] & 21 & 0 & 5 & 198 \\
    \hline
    \multirow{6}{*}{Letter} & Qwen & 14, \textbf{23}, 27 & 22 [22, 22] & 22 & 0 & 1 & 317 \\
     & Llama & 16, \textbf{18}, 21 & 18 [18, 18] & 18 & 0 & 0 & 153 \\
     & Mistral & \textbf{19}, 28, 31 & 20 [20, 20] & 20 & 0 & 1 & 148 \\
     & Gemma & 16, \textbf{27}, 33 & 29 [29, 29] & 29 & 0 & 3 & 285 \\
     & Qwen-14B & 32, \textbf{37}, 40 & 36 [36, 36] & 36 & 0 & 2 & 387 \\
     & Phi-4 & 17, \textbf{19}, 24 & 21 [20, 21] & 20 & 0 & 6 & 330 \\
    \hline
    \multirow{6}{*}{Landmark $\to$ city} & Qwen & \textbf{19}, 21, 23 & 21 [19, 21] & 21 & 1 & 1 & 210 \\
     & Llama & \textbf{14}, 16, 20 & 16 [15, 16] & 16 & 0 & 1 & 212 \\
     & Mistral & 12, \textbf{15}, 18 & 18 [16, 18] & 18 & 0 & 1 & 214 \\
     & Gemma & 20, \textbf{25}, 29 & 25 [25, 25] & 25 & 1 & 3 & 214 \\
     & Qwen-14B & 23, 31, \textbf{34} & 32 [31, 33] & 34 & 2 & 1 & 214 \\
     & Phi-4 & 10, 17, \textbf{22} & 22 [22, 22] & 22 & 0 & 0 & 211 \\
    \hline
    \multirow{6}{*}{Country $\to$ continent} & Qwen & 16, 18, \textbf{22} & 22 [22, 22] & 22 & 0 & 0 & 142 \\
     & Llama & \textbf{14}, 17, 20 & 17 [16, 17] & 16 & 0 & 1 & 138 \\
     & Mistral & 14, \textbf{18}, 31 & 18 [18, 18] & 18 & 1 & 1 & 129 \\
     & Gemma & 19, \textbf{25}, 32 & 25 [25, 25] & 25 & 0 & 0 & 144 \\
     & Qwen-14B & 26, 32, \textbf{34} & 34 [34, 34] & 34 & 0 & 0 & 144 \\
     & Phi-4 & 16, 18, \textbf{22} & 22 [22, 22] & 22 & 0 & 0 & 144 \\
    \hline
    \multirow{6}{*}{Capital $\to$ continent} & Qwen & \textbf{16}, 19, 22 & 22 [21, 22] & 22 & 0 & 0 & 144 \\
     & Llama & 14, \textbf{16}, 20 & \new{16 [16, 16]} & 15 & \new{0} & 2 & 141 \\
     & Mistral & 15, \textbf{18}, 31 & 18 [18, 18] & 18 & 0 & 1 & 122 \\
     & Gemma & 19, \textbf{25}, 32 & 25 [25, 25] & 25 & 0 & 0 & 144 \\
     & Qwen-14B & \new{32, \textbf{34}, 36} & \new{34 [32, 34]} & \new{32} & 0 & \new{2} & 144 \\
     & Phi-4 & \new{16, \textbf{22}, 25} & 22 [22, 22] & 22 & 0 & 0 & 144 \\
    \hline
    \multirow{6}{*}{Object $\to$ color} & Qwen & 19, 21, \textbf{24} & 21 [21, 21] & 21 & 1 & 2 & 133 \\
     & Llama & 12, \textbf{14}, 22 & 16 [15, 16] & -- & 1 & -- & 119 \\
     & Mistral & \textbf{15}, 19, 23 & 17 [15, 18] & -- & 2 & -- & 140 \\
     & Gemma & \textbf{29}, 33, 41 & 26 [26, 27] & 25 & 3 & 4 & 143 \\
     & Qwen-14B & 23, \textbf{41}, 43 & 34 [33, 34] & 33 & 0 & 3 & 140 \\
     & Phi-4 & 13, \textbf{16}, 23 & 23 [22, 23] & 21 & 0 & 3 & 134 \\
    \hline
    \multirow{6}{*}{In-context color} & Qwen & 14, \textbf{19}, 21 & 21 [21, 22] & 23 & 2 & 0 & 192 \\
     & Llama & \textbf{12}, 14, 16 & 16 [15, 17] & 20 & 1 & -3 & 192 \\
     & Mistral & 13, 15, \textbf{19} & \new{16} [14, 17] & 19 & \new{3} & 0 & 192 \\
     & Gemma & \textbf{13}, 18, 28 & \new{27} [26, 28] & 29 & \new{1} & 0 & 192 \\
     & Qwen-14B & \new{23, 26, \textbf{28}} & \new{34 [32, 34]} & \new{36} & \new{2} & \new{0} & \new{192} \\
     & Phi-4 & \new{17, \textbf{21}, 27} & \new{25 [24, 25]} & \new{26} & \new{1} & \new{0} & \new{192} \\
    \hline
    \multirow{6}{*}{Story $\to$ emotion} & Qwen & 13, 18, \textbf{22} & -- & -- & -- & -- & 99 \\
     & Llama & \textbf{13}, 18, 20 & -- & -- & -- & -- & 74 \\
     & Mistral & \textbf{13}, 15, 20 & -- & -- & -- & -- & 52 \\
     & Gemma & \textbf{20}, 31, 34 & -- & -- & -- & -- & 69 \\
     & \new{Qwen-14B} & \new{23, \textbf{28}, 40} & -- & -- & -- & -- & \new{101} \\
     & \new{Phi-4} & \new{17, \textbf{20}, 32} & -- & -- & -- & -- & \new{89} \\
    \hline
  \end{tabular}
  \caption{Handoff of causal control for every pair. Top-3 peaks: the highest in bold. Handoff: first layer at which intervening on the input token falls below half of its maximum success. Gap: layers from the handoff to the first layer at which intervening on all answer positions succeeds on half of the prompts. --: no single input token controls the answer (emotion stories), or steering of the input never reaches 0.2. $n$: prompts with a matched patching partner. Mistral on hours is excluded.}
  \label{tab:handoff-all}
\end{table*}

\subsection{Threshold sensitivity}

We vary the threshold for input loss (0.3--0.7 of the input's maximum) and for answer success (0.3--0.7), giving 25 combinations.
Across them, steering and patching place the handoff at the same layer in \new{69--82\%} of pairs, and within one layer in \new{76--96\%}.
The patching gap is at most one layer in \new{59--100\%} of pairs, and the steering gap is two or more layers in \new{20--61\%}.
The size of the gaps thus depends on the thresholds.
Their direction is stable: at every threshold, more pairs have a larger gap under steering than under patching (\new{22--32 versus 3--11 of 51}).

\subsection{Pairs away from a peak}

In \new{nine} pairs, the handoff lies two \new{or more} layers from the nearest of the three highest peaks\new{ (two or three layers in seven of them)}:
\begin{itemize}
  \item Gemma, months: handoff at 29; peaks at 31, 33, 36.
  \item Gemma, letters: handoff at 29; peaks at 16, 27, 33.
  \item Gemma, object color: handoff at 26; peaks at 29, 33, 41.
  \item Llama, object color: handoff at 16; peaks at 12, 14, 22.
  \item Mistral, object color: handoff at 17; peaks at 15, 19, 23.
  \item \new{Phi-4, letters: handoff at 21; peaks at 17, 19, 24.}
  \item \new{Phi-4, in-context color: handoff at 25; peaks at 17, 21, 27.}
  \item \new{Qwen2.5-14B, in-context color: handoff at 34; peaks at 23, 26, 28.}
  \item \new{Qwen2.5-14B, object color: handoff at 34; peaks at 23, 41, 43.}
\end{itemize}
In Gemma on months and object color, the highest peak lies after the handoff; on months it is a concentration event. In Gemma on letters, the handoff falls between a no-event peak (27) and a write peak (33).
\new{In Phi-4 on letters, the handoff falls between a write peak (19) and a concentration peak (24); in Phi-4 on in-context color, between a readable-reorganization peak (21) and a write peak (27). In Qwen2.5-14B on in-context color, all three peaks (two of them readable reorganizations) precede the handoff, and on object color the highest peak (41) is a vocabulary alignment seven layers after it.}
In all \new{four} object-color pairs, the input stops controlling the answer gradually, over several layers, rather than at once (Figure~\ref{fig:handoff-all-retr}).

\subsection{Steering lags patching in models with multi-step writing}

In \new{Qwen2.5-7B}, steering and patching of the answer positions take effect within one layer of each other in 8 of 9 pairs.
In Llama, Mistral and Gemma, steering the answer positions succeeds two or more layers after the handoff in 12 of 24 pairs with both measurements.
Patching reduces the gap to at most one layer in 10 of these 12.
\new{Phi-4 behaves like these multi-step models: steering succeeds two or more layers after the handoff in 10 of its 18 pairs, and patching reduces the gap to at most one layer in all 10.}
The answer therefore already reaches the answer positions at the handoff.
What steering lacks there is alignment with the direction between class centroids, as the blurred-input model predicts before the answer component dominates (Section~\ref{sec:theory}).

The match between peaks and boundaries does not depend on how the answer is written.
In the 35 pairs in which the last position lags patching of all answer positions by at most one layer (one-step writing), \new{.84} of the 230 boundaries lie within one layer of a top-3 peak (null \new{.32}); in the 24 pairs in which it lags by two or more layers (multi-step writing), \new{.76} of 158 do (null \new{.31}).
The match is somewhat weaker with multi-step writing, and far above the null in both groups.

\subsection{Decomposing the input}

\begin{figure*}[t]
  \centering
  \includegraphics[width=\linewidth]{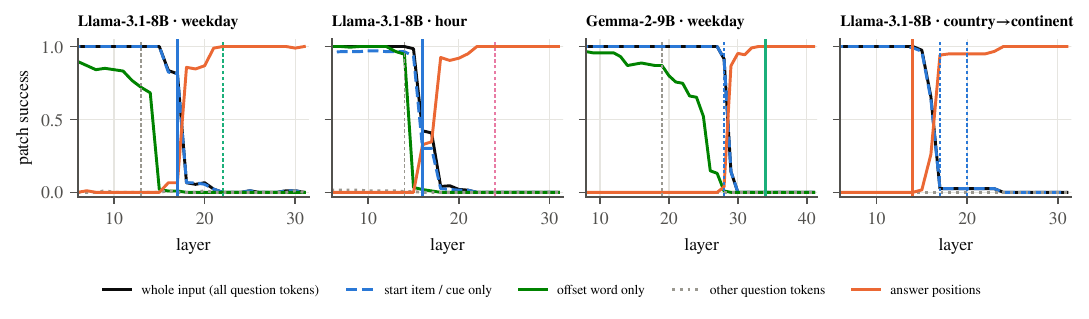}
  \caption{Patching different parts of the input. The whole question (black) and the start item or cue alone (blue, dashed) coincide; the offset word (green) hands off one to three layers earlier; other question tokens (gray, dotted) never change the answer. Orange: answer positions. Vertical lines: the three highest peaks.}
  \label{fig:decomp}
\end{figure*}

The main experiments intervene on a single input token: the last token of the start item or cue.
To check that this token carries the input-side information, we patch four sets of positions separately in four pairs (Llama on weekdays, hours and country $\to$ continent; Gemma on weekdays; the offset word exists only in the arithmetic pairs):
\begin{itemize}
  \item all question tokens before the question mark;
  \item the start item or cue only;
  \item the offset word only, using a partner with the same start and a different offset;
  \item all other question tokens.
\end{itemize}
Figure~\ref{fig:decomp} shows three results.
Patching the whole question and patching the start item alone give nearly identical curves and the same handoff layer.
The other question tokens have no effect at any layer (success $\leq 0.03$).
The offset word hands off earlier than the start item, at layer 15 in Llama on weekdays and hours and at layer 26 in Gemma on weekdays.
The handoff measured in the main text is thus the layer at which the last input-side information, the start item, leaves the input.

\paragraph{Agreement with mechanistic studies.}
For Llama-3.1-8B on cyclic arithmetic, the handoff and the shape-change peaks fall at the layers identified by independent mechanistic analyses (Table~\ref{tab:llama}).
\citet{feucht2026arithmetic} show that this model copies the offset to the last token by about layer 15, and computes the sum with a small set of MLP neurons at layer 18.
\citet{arora2026causal} find that a representation organized by the answer emerges at layers 17--18, after which steering with answer vectors becomes effective.
Our highest peaks lie at layers 16--18.
The start item hands off at layers 16--18, and the offset word hands off earlier, at layer 15 (Figure~\ref{fig:decomp}).
The shape signal recovers these layers from answer geometry alone.

\begin{table}[t]
  \centering
  \small
  \setlength{\tabcolsep}{4pt}
  \begin{tabular}{lccc}
    \hline
     & Wkday & Month & Hour \\
    \hline
    Highest peak        & 17 & 18 & 16 \\
    Handoff (start)   & 18 & 18 & 16 \\
    Handoff (offset)  & 15 & --  & 15 \\
    \hline
  \end{tabular}
  \caption{Shape-change peak and handoff layers in Llama-3.1-8B on cyclic arithmetic.
  \citet{feucht2026arithmetic}: offset copied $\approx$15, sum at 18.
  \citet{arora2026causal}: answer-organized term at 17--18.
  The offset handoff is from the input decomposition above (not run for months).}
  \label{tab:llama}
\end{table}

\subsection{Emotion stories}

In the emotion task, no single input token controls the answer: steering or patching the last token of the story fails at every layer.
We therefore steer every story token with the difference of class centroids of the mean story representation.
At natural strength this still fails (maximum success 0.01--0.11).
With the norm of the added vector set to the norm of each token's state, a clear handoff appears.
The story stops controlling the answer at layer 18 in \new{Qwen2.5-7B}, 14 in Llama, 16 in Mistral and 21 in Gemma.
In all four models this lies within one layer of one of the three highest peaks (layers 18, 13, 15 and 20, respectively).
\new{For Qwen2.5-14B and Phi-4, the last story token likewise does not control the answer (maximum success 0.06), but the all-token variant was not run.}

\section{Strength Sweep}
\label{app:sweep}
% Appendix: strength sweep (supplements Section 6). Referenced as app:sweep.
% Numbers: xfer_pack/results/steer_sweep/report_onset{,_0.7}.csv, README_sweep.md; event types from events_v2.

This appendix gives the protocol and per-pair results behind Section~\ref{sec:onset}.

\subsection{Protocol}

Steering follows Appendix~\ref{app:interventions}.
It is applied at all answer positions of correctly answered prompts, and centroids are computed on the other two templates.
For each pair we sweep every layer $Y$ from the first quarter of the network up to three layers after the highest peak, or one layer after the onset at $\alpha = 1$ if that is later.
At each $Y$ we use three directions:
\begin{itemize}
  \item the centroid difference at $Y$ itself;
  \item the centroid difference at the last layer;
  \item the centroid difference at the layer whose vectors transfer best (Section~\ref{sec:transfer}).
\end{itemize}
Each direction is rescaled to the norm of $Y$'s own centroid difference.
Strengths are $\alpha \in \{1, 2, 4, 8\}$ in units of that norm, and $c \in \{0.1, 0.2, 0.4, 0.8\}$ in units of the norm of the residual stream at each position.
Random directions of the same norm are applied at $\alpha = 8$ and $c \in \{0.4, 0.8\}$.
At $c = 0.1$ no pair reaches the success threshold, and at $c = 0.2$ only \new{14} pairs do; we omit both from the tables.

\subsection{Per-pair onsets}

\begin{figure*}[p]
    \centering
    \includegraphics[width=\linewidth]{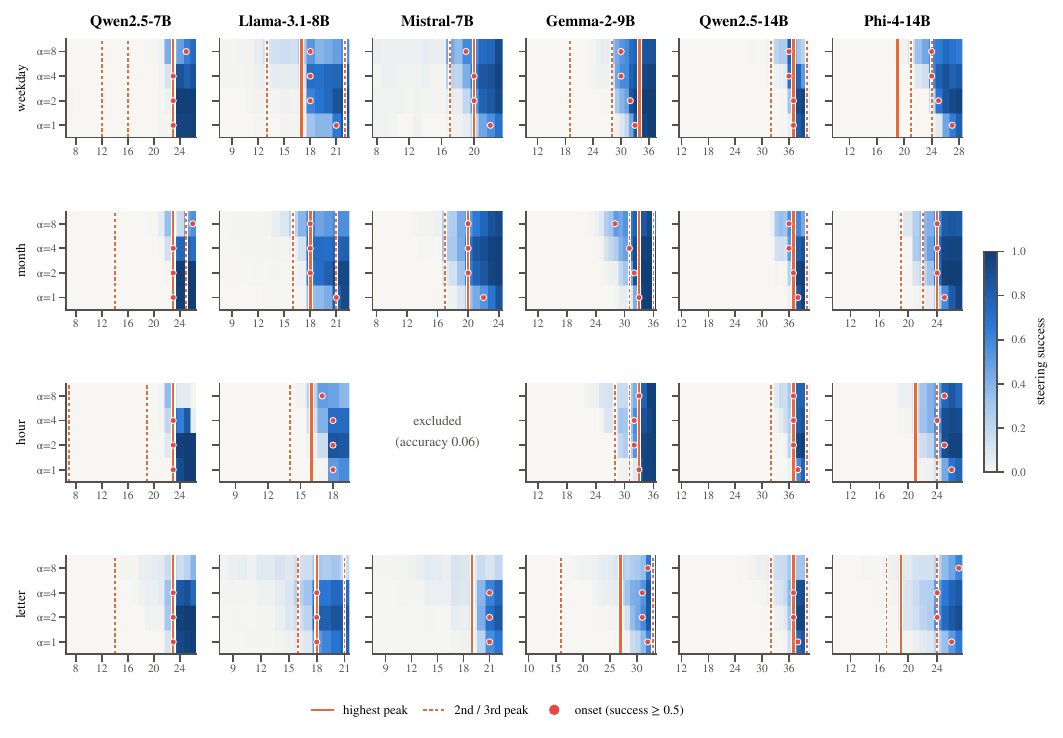}
    \caption{Steering success at the answer positions for the cyclic-arithmetic pairs, by layer (horizontal) and strength $\alpha$ (vertical),
  using each layer's own centroid-difference direction. Red dots: onset at each strength. Orange lines mark the three highest peaks (solid:
  highest).}
    \label{fig:sweep-all}
  \end{figure*}

\begin{figure*}[p]
    \centering
    \includegraphics[width=\linewidth]{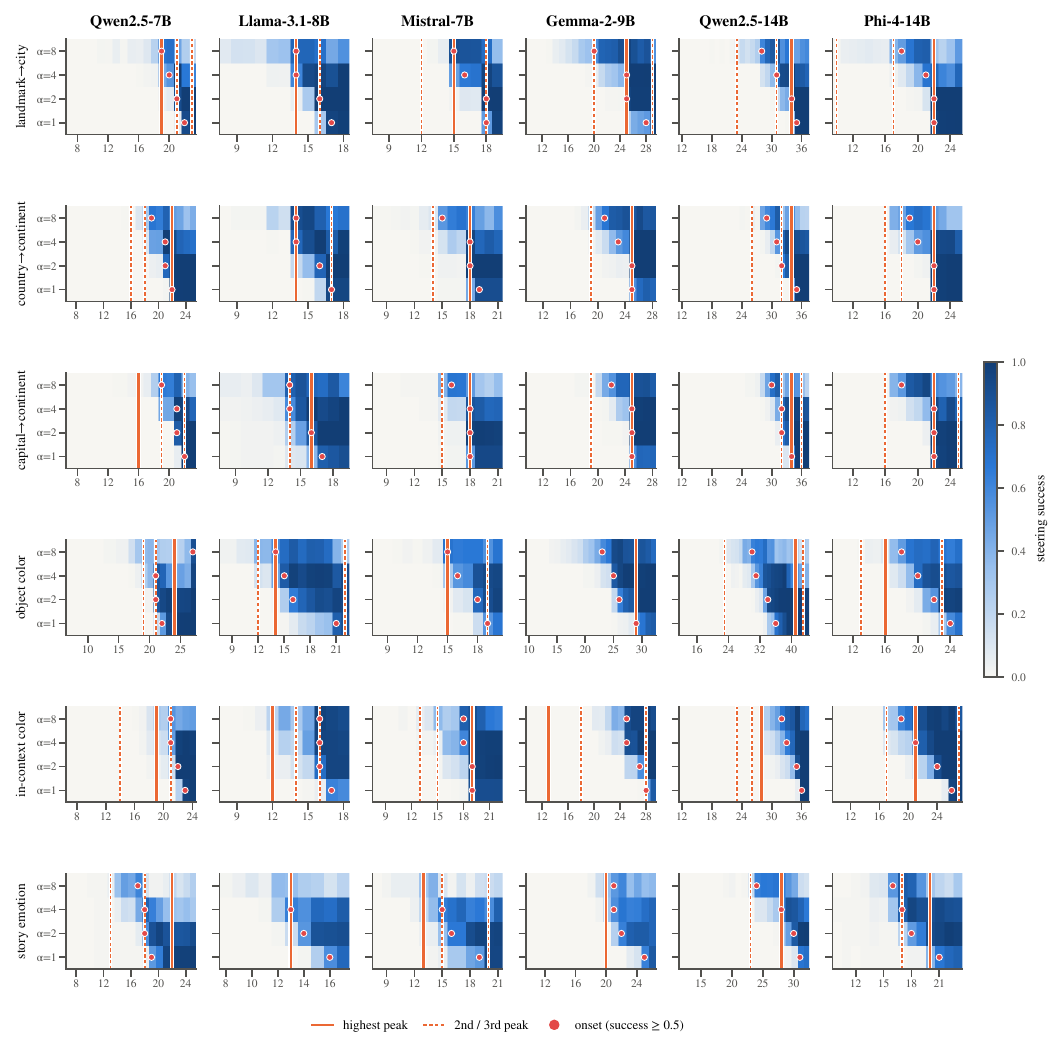}
    \caption{Steering success for the retrieval pairs, as in Figure~\ref{fig:sweep-all}.}
    \label{fig:sweep-all-retr}
  \end{figure*}

Table~\ref{tab:sweep-all} lists the onset at each strength, taking the earliest layer over the three directions.
Figures~\ref{fig:sweep-all} and ~\ref{fig:sweep-all-retr} show the full success maps for the layer's own direction.
In most pairs, the onset either stays at a peak or moves from one peak to an earlier one as the strength grows.

\begin{table*}[t]
  \centering
  \small
  \renewcommand{\arraystretch}{0.9}
  \begin{tabular}{llcrrrrrr}
    \hline
    \textbf{Model} & \textbf{Task} & \textbf{Top-3 peaks} & \textbf{$\alpha{=}1$} & \textbf{$\alpha{=}2$} & \textbf{$\alpha{=}4$} & \textbf{$\alpha{=}8$} & \textbf{$c{=}0.4$} & \textbf{$c{=}0.8$} \\
    \hline
    Qwen2.5-7B & Weekday & 12--, 16--, \textbf{23}W & 23 & 23 & 23 & 22 & 22 & 20 \\
    Llama-3.1-8B & Weekday & 13--, \textbf{17}W, 22C & 21 & 18 & 18 & 16 & 19 & 16 \\
    Mistral-7B & Weekday & 17--, \textbf{20}W, 25C & 21 & 20 & 18 & 17 & 18 & 15 \\
    Gemma-2-9B & Weekday & 19--, 28W, \textbf{34}C & 33 & 31 & 29 & 28 & 31 & 27 \\
    Qwen2.5-14B & Weekday & 32R, \textbf{37}W, 40V & 37 & 37 & 36 & 34 & 36 & 31 \\
    Phi-4 & Weekday & \textbf{19}--, 21W, 24W & 27 & 25 & 24 & 22 & 25 & 22 \\
    Qwen2.5-7B & Month & 14--, \textbf{23}W, 25V & 23 & 23 & 22 & 22 & 22 & 20 \\
    Llama-3.1-8B & Month & 16--, \textbf{18}W, 21C & 20 & 18 & 18 & 17 & 19 & 17 \\
    Mistral-7B & Month & 17--, \textbf{20}W, 25W & 21 & 19 & 17 & 17 & 18 & 16 \\
    Gemma-2-9B & Month & 31C, \textbf{33}C, 36W & 32 & 29 & 28 & 26 & 29 & 25 \\
    Qwen2.5-14B & Month & \textbf{37}W, 40W, 42-- & 38 & 37 & 36 & 33 & 35 & 32 \\
    Phi-4 & Month & 19R, 22W, \textbf{24}C & 25 & 24 & 21 & 20 & 24 & 20 \\
    Qwen2.5-7B & Hour & 7--, 19--, \textbf{23}W & 23 & 23 & 23 & 22 & 23 & 21 \\
    Llama-3.1-8B & Hour & 14--, \textbf{16}W, 24V & 18 & 18 & 18 & 16 & 18 & 17 \\
    Gemma-2-9B & Hour & 28W, 31W, \textbf{33}W & 33 & 31 & 29 & 28 & 32 & 27 \\
    Qwen2.5-14B & Hour & 32R, \textbf{37}W, 40C & 38 & 37 & 36 & 35 & 36 & 33 \\
    Phi-4 & Hour & \textbf{21}W, 24C, 28W & 26 & 25 & 23 & 21 & 25 & 23 \\
    Qwen2.5-7B & Letter & 14--, \textbf{23}W, 27V & 23 & 22 & 22 & 21 & 21 & 20 \\
    Llama-3.1-8B & Letter & 16--, \textbf{18}W, 21W & 18 & 18 & 16 & 14 & 18 & 15 \\
    Mistral-7B & Letter & \textbf{19}W, 28W, 31W & 20 & 19 & 17 & 16 & 19 & 16 \\
    Gemma-2-9B & Letter & 16--, \textbf{27}--, 33W & 30 & 29 & 27 & 26 & 28 & 26 \\
    Qwen2.5-14B & Letter & 32--, \textbf{37}W, 40W & 37 & 36 & 35 & 33 & 35 & 31 \\
    Phi-4 & Letter & 17--, \textbf{19}W, 24C & 25 & 23 & 21 & 19 & 23 & 20 \\
    Qwen2.5-7B & Landmark $\to$ city & \textbf{19}R, 21W, 23W & 22 & 21 & 20 & 19 & 21 & 19 \\
    Llama-3.1-8B & Landmark $\to$ city & \textbf{14}R, 16W, 20W & 17 & 16 & 14 & 14 & 16 & 14 \\
    Mistral-7B & Landmark $\to$ city & 12--, \textbf{15}R, 18W & 18 & 18 & 16 & 15 & 18 & 15 \\
    Gemma-2-9B & Landmark $\to$ city & 20R, \textbf{25}W, 29C & 28 & 25 & 25 & 20 & 25 & 21 \\
    Qwen2.5-14B & Landmark $\to$ city & 23--, 31R, \textbf{34}W & 35 & 34 & 31 & 28 & 32 & 28 \\
    Phi-4 & Landmark $\to$ city & 10--, 17--, \textbf{22}W & 22 & 22 & 20 & 18 & 22 & 18 \\
    Qwen2.5-7B & Country $\to$ cont. & 16R, 18R, \textbf{22}W & 22 & 21 & 20 & 19 & 21 & 18 \\
    Llama-3.1-8B & Country $\to$ cont. & \textbf{14}R, 17W, 20W & 17 & 16 & 14 & 14 & 16 & 14 \\
    Mistral-7B & Country $\to$ cont. & 14R, \textbf{18}W, 31-- & 19 & 18 & 18 & 15 & 18 & 15 \\
    Gemma-2-9B & Country $\to$ cont. & 19R, \textbf{25}W, 32V & 25 & 25 & 23 & 21 & 25 & 21 \\
    Qwen2.5-14B & Country $\to$ cont. & 26R, 32R, \textbf{34}W & 35 & 32 & 31 & 29 & 32 & 30 \\
    Phi-4 & Country $\to$ cont. & 16R, 18R, \textbf{22}W & 22 & 22 & 20 & 18 & 22 & 19 \\
    Qwen2.5-7B & Capital $\to$ cont. & \textbf{16}R, 19R, 22W & 22 & 21 & 21 & 19 & 21 & 19 \\
    Llama-3.1-8B & Capital $\to$ cont. & 14R, \textbf{16}W, 20V & 17 & 16 & 14 & 14 & 16 & 14 \\
    Mistral-7B & Capital $\to$ cont. & 15R, \textbf{18}W, 31-- & 18 & 18 & 18 & 16 & 18 & 15 \\
    Gemma-2-9B & Capital $\to$ cont. & 19R, \textbf{25}W, 32V & 25 & 25 & 25 & 22 & 25 & 21 \\
    Qwen2.5-14B & Capital $\to$ cont. & 32W, \textbf{34}W, 36C & 34 & 32 & 32 & 30 & 32 & 29 \\
    Phi-4 & Capital $\to$ cont. & 16R, \textbf{22}W, 25-- & 22 & 22 & 19 & 17 & 20 & 17 \\
    Qwen2.5-7B & Object $\to$ color & 19R, 21W, \textbf{24}C & 22 & 21 & 21 & 19 & 21 & 20 \\
    Llama-3.1-8B & Object $\to$ color & 12--, \textbf{14}W, 22C & 20 & 16 & 14 & 13 & 19 & 15 \\
    Mistral-7B & Object $\to$ color & \textbf{15}--, 19W, 23W & 19 & 18 & 16 & 15 & 18 & 16 \\
    Gemma-2-9B & Object $\to$ color & \textbf{29}W, 33W, 41-- & 29 & 26 & 25 & 23 & 28 & 24 \\
    Qwen2.5-14B & Object $\to$ color & 23--, \textbf{41}V, 43V & 35 & 33 & 31 & 29 & 33 & 29 \\
    Phi-4 & Object $\to$ color & 13--, \textbf{16}--, 23W & 24 & 21 & 19 & 18 & 24 & 19 \\
    Qwen2.5-7B & In-context color & 14--, \textbf{19}W, 21W & 23 & 22 & 21 & 19 & 22 & 20 \\
    Llama-3.1-8B & In-context color & \textbf{12}R, 14W, 16W & 17 & 16 & 15 & 14 & 17 & 15 \\
    Mistral-7B & In-context color & 13R, 15W, \textbf{19}W & 19 & 18 & 16 & 15 & 18 & 16 \\
    Gemma-2-9B & In-context color & \textbf{13}--, 18R, 28W & 28 & 27 & 25 & 24 & 27 & 25 \\
    Qwen2.5-14B & In-context color & 23R, 26--, \textbf{28}R & 36 & 34 & 32 & 29 & 33 & 30 \\
    Phi-4 & In-context color & 17R, \textbf{21}R, 27W & 26 & 24 & 21 & 18 & 24 & 20 \\
    Qwen2.5-7B & Story $\to$ emotion & 13R, 18W, \textbf{22}C & 19 & 18 & 18 & 16 & 19 & 16 \\
    Llama-3.1-8B & Story $\to$ emotion & \textbf{13}R, 18C, 20W & 16 & 14 & 13 & 13 & 17 & 14 \\
    Mistral-7B & Story $\to$ emotion & \textbf{13}R, 15W, 20W & 19 & 16 & 15 & 14 & 20 & 15 \\
    Gemma-2-9B & Story $\to$ emotion & \textbf{20}R, 31W, 34W & 25 & 22 & 21 & 21 & 25 & 21 \\
    Qwen2.5-14B & Story $\to$ emotion & 23R, \textbf{28}R, 40-- & 31 & 30 & 28 & 24 & 30 & 25 \\
    Phi-4 & Story $\to$ emotion & 17R, \textbf{20}W, 32-- & 21 & 18 & 17 & 16 & 23 & 18 \\
    \hline
  \end{tabular}
  \caption{Steering onset (first layer with success $\geq 0.5$; earliest over three directions) at each strength. Top-3 peaks: layer and event (W: write; R: readable reorganization; C: concentration; V: vocabulary alignment; --: no event), highest peak in bold. A dash in a strength column means no layer reaches 0.5.}
  \label{tab:sweep-all}
\end{table*}

\subsection{Choice of direction}

Using only the layer's own direction gives onsets that are the same or later.
They are identical to the earliest-of-three onset in \new{83\%, 78\%, 61\% and 37\%} of pairs at $\alpha = 1, 2, 4, 8$, and in \new{63\% and 34\%} at $c = 0.4$ and $0.8$.
With the own direction, the onset precedes the earliest of the three peaks by more than one layer in at most \new{3 of 59} pairs at any strength.
With the earliest-of-three onset used in the main text, this happens in at most \new{6}.
The lower bound is therefore not an artifact of the choice of direction.

\subsection{Success threshold}

With a success threshold of 0.7 instead of 0.5, \new{56--78\%} of onsets lie within one layer of one of the three highest peaks, depending on strength.
At most \new{5} pairs per strength have an onset more than one layer before the earliest peak.
At $\alpha = 1$, \new{only one onset lies more than one layer before the highest peak (Qwen2.5-14B on object colors, whose highest peak is a vocabulary alignment).}

\subsection{Controls}

Random directions of the same norm switch at most 11\% of prompts at any layer and strength.
At the onset, the median probability of answers outside the task's classes is \new{0.00--0.03}, so the model is steered to the target answer rather than off the task.
The highest success at any layer before the highest peak has a median of 0.00 at $\alpha = 1$, \new{0.76} at $\alpha = 8$, and \new{0.85} at $c = 0.8$.
Strong steering can therefore succeed before the highest peak, and when it does, it succeeds at an earlier peak (Section~\ref{sec:onset-staircase}).

\subsection{By event type of the highest peak}

Table~\ref{tab:sweep-types} groups the onsets by the event at the highest peak.
Highest peaks that are readable reorganizations are \new{crossed only at the strongest settings, in 2 of 12 pairs at $\alpha = 8$ (Phi-4 on in-context colors and Qwen2.5-14B on emotions) and 1 at $c = 0.8$ (Qwen2.5-14B on emotions)}: the onset may reach them under strong steering, but \new{at weaker strengths} never precedes them.
Highest peaks that are concentrations are crossed already at natural strength, because the answer has been written earlier.
Highest peaks that are writes are never crossed at $\alpha = 1$; from $\alpha = 2$ on, they are crossed in a growing number of pairs (\new{5, 18 and 26 of 36} at $\alpha = 2, 4, 8$), as the onset moves to an earlier peak.
\new{The single vocabulary-alignment highest peak (Qwen2.5-14B on object colors) is crossed at every strength, including $\alpha = 1$.}

\begin{table}[t]
  \centering
  \begin{tabular}{lcccc}
    \hline
    \textbf{Highest peak} & \textbf{$n$} & \textbf{$\alpha{=}1$} & \textbf{$\alpha{=}8$} & \textbf{$c{=}0.8$} \\
    \hline
    Write & 36 & +0.5 (0) & $-$3 (26) & $-$3 (29) \\
    Readable reorg. & 12 & +4 (0) & +0 (2) & +0.5 (1) \\
    Concentration & 5 & $-$1 (2) & $-$6 (5) & $-$6 (5) \\
    Vocab. alignment & 1 & $-$6 (1) & $-$12 (1) & $-$12 (1) \\
    No event & 5 & +8 (0) & +2 (0) & +3 (0) \\
    \hline
  \end{tabular}
  \caption{Onset minus highest peak (median), and in parentheses the number of pairs whose onset lies more than one layer before the highest peak.}
  \label{tab:sweep-types}
\end{table}

\section{Comparison with Logit-Lens Accessibility}
\label{app:lap}
% Appendix: comparison with logit-lens accessibility (supplements Section 6.3). Referenced as app:lap.
% Numbers: paper_plan/lap_compare/appendix_tables.py (exact A_lin from results/lens_full; handoff on 35 pairs).

\subsection{\texorpdfstring{Computing \(A_{\mathrm{lin}}\)}{Computing A_lin}}

Following \citet{billa2026predicting}, we apply the final normalization layer and the unembedding to the residual stream at the last token, at every layer, for every prompt.
$A_{\mathrm{lin}}$ is the fraction of prompts for which the most probable token over the full vocabulary is a first token of the correct answer's surface forms.
Tokens shared by several answer classes are excluded, as in our answer criterion (Appendix~\ref{app:data}).
We also report a stricter variant that compares the summed probability of each answer class with the total probability of all other tokens; it gives the same conclusions (Table~\ref{tab:lap-all}, bottom).

\subsection{Predictors and targets}

We compare four predictors, none of which uses an intervention:
\begin{itemize}
  \item the highest shape-change peak;
  \item the earliest of the three highest peaks;
  \item the first layer with $A_{\mathrm{lin}} > 0.1$, the threshold for linear accessibility in \citet{billa2026predicting};
  \item the layer of maximal $A_{\mathrm{lin}}$, their rule for choosing the steering layer.
\end{itemize}
The targets are:
\begin{itemize}
  \item the steering onset at five strengths (Section~\ref{sec:onset});
  \item the transfer boundary, the first layer whose vectors transfer with success $\geq 0.5$ (Section~\ref{sec:transfer});
  \item the handoff layer (Section~\ref{sec:handoff}).
\end{itemize}
For each predictor and target we report three numbers:
\begin{itemize}
  \item the mean absolute error;
  \item the fraction of pairs within one layer;
  \item the number of \emph{violations}: pairs whose target lies more than one layer before the predicted layer, so that the predictor fails as a lower bound.
\end{itemize}

\begin{table*}[t]
  \centering
  \begin{tabular}{lccccc}
    \hline
    \textbf{Target} & \textbf{$n$} & \textbf{Highest peak} & \textbf{Earliest peak} & \textbf{$A_{\mathrm{lin}} > 0.1$} & \textbf{$\arg\max A_{\mathrm{lin}}$} \\
    \hline
    Onset $\alpha{=}1$ & 59 & 2.5 / 0.53 / 3 & 6.5 / 0.07 / 0 & 2.1 / 0.51 / 17 & 9.2 / 0.03 / 57 \\
    Onset $\alpha{=}2$ & 59 & 2.0 / 0.47 / 10 & 5.3 / 0.08 / 2 & 2.4 / 0.53 / 25 & 10.5 / 0.00 / 59 \\
    Onset $\alpha{=}8$ & 59 & 3.0 / 0.34 / 34 & 3.1 / 0.41 / 6 & 4.8 / 0.12 / 52 & 13.4 / 0.00 / 59 \\
    Onset $c{=}0.4$ & 59 & 2.5 / 0.37 / 14 & 5.5 / 0.08 / 2 & 2.3 / 0.47 / 27 & 10.4 / 0.00 / 59 \\
    Onset $c{=}0.8$ & 59 & 3.4 / 0.25 / 36 & 3.3 / 0.36 / 6 & 4.8 / 0.03 / 57 & 13.4 / 0.00 / 59 \\
    Transfer boundary & 58 & 3.2 / 0.41 / 5 & 7.1 / 0.07 / 0 & 1.6 / 0.57 / 11 & 8.6 / 0.00 / 58 \\
    Handoff & 53 & 2.0 / 0.53 / 9 & 5.3 / 0.08 / 2 & 2.2 / 0.53 / 21 & 10.3 / 0.00 / 53 \\
    \hline
    \multicolumn{6}{l}{\emph{Stricter logit-lens variant (class probability against all other tokens):}} \\
    Onset $\alpha{=}1$ & 57 & 2.5 / 0.53 / 3 & 6.6 / 0.05 / 0 & 2.3 / 0.51 / 20 & 9.4 / 0.04 / 55 \\
    Onset $\alpha{=}2$ & 57 & 2.0 / 0.49 / 9 & 5.4 / 0.09 / 1 & 3.0 / 0.40 / 32 & 10.6 / 0.00 / 57 \\
    Onset $\alpha{=}8$ & 57 & 2.9 / 0.33 / 33 & 3.0 / 0.40 / 5 & 5.6 / 0.09 / 52 & 13.5 / 0.00 / 57 \\
    Onset $c{=}0.4$ & 57 & 2.5 / 0.37 / 14 & 5.6 / 0.07 / 2 & 2.9 / 0.35 / 34 & 10.5 / 0.00 / 57 \\
    Onset $c{=}0.8$ & 57 & 3.4 / 0.25 / 35 & 3.3 / 0.35 / 5 & 5.6 / 0.04 / 55 & 13.5 / 0.00 / 57 \\
    Transfer boundary & 57 & 3.2 / 0.40 / 5 & 7.2 / 0.05 / 0 & 1.8 / 0.61 / 15 & 8.8 / 0.00 / 57 \\
    Handoff & 52 & 2.0 / 0.54 / 8 & 5.3 / 0.08 / 1 & 2.8 / 0.40 / 30 & 10.4 / 0.00 / 52 \\
    \hline
  \end{tabular}
  \caption{Shape-change peaks versus logit-lens accessibility as predictors of seven boundaries. Each cell: mean absolute error (layers) / fraction within one layer / number of violations of a lower bound. Top: $A_{\mathrm{lin}}$ as defined by \citet{billa2026predicting}; bottom: a stricter variant. The stricter variant is defined on fewer pairs ($n$), so the shape-peak columns differ slightly between the blocks.}
  \label{tab:lap-all}
\end{table*}

\subsection{Paired tests}

Table~\ref{tab:lap-tests} compares the highest shape-change peak with the first layer of $A_{\mathrm{lin}} > 0.1$, pair by pair.
For accuracy we use a Wilcoxon signed-rank test on the absolute errors.
For lower-bound violations we use an exact McNemar test on the pairs that violate one predictor but not the other.
The two signals do not differ significantly in accuracy at natural and moderate strength and for the handoff.
The logit lens is more accurate for the transfer boundary, and the shape peak is more accurate at the strongest settings.
As lower bounds, the shape peak is violated less often for every steering strength; the difference is significant at \new{all five strengths, and also for the handoff}.

\begin{table}[t]
  \centering
  \begin{tabular}{lcccccc}
    \hline
     & \multicolumn{3}{c}{\textbf{Absolute error}} & \multicolumn{3}{c}{\textbf{Violations}} \\
    \textbf{Target} & \textbf{Peak} & \textbf{$A_{\mathrm{lin}}$} & \textbf{$p$} & \textbf{Peak only} & \textbf{$A_{\mathrm{lin}}$ only} & \textbf{$p$} \\
    \hline
    Onset $\alpha{=}1$ & 2.49 & 2.14 & 0.542 & 1 & 15 & 0.001 \\
    Onset $\alpha{=}2$ & 2.02 & 2.37 & 0.427 & 6 & 21 & 0.006 \\
    Onset $\alpha{=}8$ & 2.97 & 4.85 & 0.001 & 3 & 21 & $<$0.001 \\
    Onset $c{=}0.4$ & 2.51 & 2.25 & 0.342 & 8 & 21 & 0.024 \\
    Onset $c{=}0.8$ & 3.37 & 4.81 & 0.006 & 1 & 22 & $<$0.001 \\
    Transfer boundary & 3.17 & 1.62 & 0.004 & 4 & 10 & 0.180 \\
    Handoff & 2.00 & 2.17 & 0.648 & 4 & 16 & 0.012 \\
    \hline
  \end{tabular}
  \caption{Paired comparison of the highest shape-change peak and the first layer with $A_{\mathrm{lin}} > 0.1$. Absolute error: mean, with Wilcoxon $p$. Violations: pairs violating only one of the two lower bounds, with exact McNemar $p$.}
  \label{tab:lap-tests}
\end{table}

\subsection{Steering before linear accessibility}

At the onset layer, $A_{\mathrm{lin}}$ is still at most 0.1 in \new{23 of 59, 35 of 59, 58 of 59, 38 of 59, 59 of 59, 32 of 53} pairs, for onsets at $\alpha = 1, 2, 8$, $c = 0.4, 0.8$, and for the handoff, respectively.
In the regime framework of \citet{billa2026predicting}, a concept that is present but not linearly accessible should not be steerable by a difference of means.
In our multi-class tasks it often is.
The answer-class structure at these layers is already organized for the model's computation, but not yet aligned with the output vocabulary.
This is the situation the readable-reorganization peaks of Section~\ref{sec:events-readable} identify.
Our setting differs from theirs in three respects: we use multi-class rather than binary concepts, measure success by the generated answer rather than a change in target probability, and scale steering by the layer's centroid difference.

\subsection{Per-pair values}

Table~\ref{tab:lap-perpair} lists the predictors and targets for every pair.

\begin{table*}[t]
  \centering
  \small
  \setlength{\tabcolsep}{5pt}
  \begin{tabular}{llcccccccc}
    \hline
    & & \multicolumn{4}{c}{\textbf{Predictors}} & \multicolumn{4}{c}{\textbf{Targets}} \\
    \cline{3-6} \cline{7-10}
    \textbf{Task} & \textbf{Model} & $\lambda_1$ & $\lambda_{\min}$ & \begin{tabular}[c]{@{}c@{}}$A_{\mathrm{lin}}$\\${>}\,0.1$\end{tabular} & \begin{tabular}[c]{@{}c@{}}$\arg\max$\\$A_{\mathrm{lin}}$\end{tabular} & \begin{tabular}[c]{@{}c@{}}Onset\\$\alpha{=}1$\end{tabular} & \begin{tabular}[c]{@{}c@{}}Onset\\$\alpha{=}8$\end{tabular} & Transfer & Handoff \\
    \hline
    \multirow{6}{*}{Weekday} & Qwen & 23 & 12 & 23 & 27 (0.98) & 23 & 22 & 23 & 23 \\
     & Llama & 17 & 13 & 18 & 31 (0.85) & 21 & 16 & 22 & 18 \\
     & Mistral & 20 & 17 & 19 & 30 (0.67) & 21 & 17 & 25 & 20 \\
     & Gemma & 34 & 19 & 28 & 41 (0.91) & 33 & 28 & 32 & 29 \\
     & Qwen2.5-14B & 37 & 32 & 36 & 44 (0.96) & 37 & 34 & 37 & 36 \\
     & Phi-4 & 19 & 19 & 23 & 35 (0.95) & 27 & 22 & 27 & 21 \\
    \hline
    \multirow{6}{*}{Month} & Qwen & 23 & 14 & 23 & 26 (1.00) & 23 & 22 & 23 & 23 \\
     & Llama & 18 & 16 & 19 & 30 (0.98) & 20 & 17 & 21 & 18 \\
     & Mistral & 20 & 17 & 18 & 31 (0.88) & 21 & 17 & 23 & 19 \\
     & Gemma & 33 & 31 & 30 & 36 (1.00) & 32 & 26 & 32 & 29 \\
     & Qwen2.5-14B & 37 & 37 & 34 & 47 (1.00) & 38 & 33 & 37 & 36 \\
     & Phi-4 & 24 & 19 & 23 & 31 (0.98) & 25 & 20 & 25 & 21 \\
    \hline
    \multirow{5}{*}{Hour} & Qwen & 23 & 7 & 23 & 26 (0.68) & 23 & 22 & 23 & 22 \\
     & Llama & 16 & 14 & 22 & 31 (0.96) & 18 & 16 & 21 & 16 \\
     & Gemma & 33 & 28 & 34 & 36 (0.73) & 33 & 28 & 33 & 29 \\
     & Qwen2.5-14B & 37 & 32 & 39 & 45 (0.69) & 38 & 35 & 37 & 36 \\
     & Phi-4 & 21 & 21 & 28 & 38 (0.95) & 26 & 21 & 25 & 21 \\
    \hline
    \multirow{6}{*}{Letter} & Qwen & 23 & 14 & 24 & 27 (0.80) & 23 & 21 & 24 & 22 \\
     & Llama & 18 & 16 & 24 & 30 (0.48) & 18 & 14 & 26 & 18 \\
     & Mistral & 19 & 19 & 27 & 31 (0.42) & 20 & 16 & 27 & 20 \\
     & Gemma & 27 & 16 & 34 & 41 (0.71) & 30 & 26 & 35 & 29 \\
     & Qwen2.5-14B & 37 & 32 & 39 & 47 (0.89) & 37 & 33 & 40 & 36 \\
     & Phi-4 & 19 & 17 & 31 & 39 (0.84) & 25 & 19 & 31 & 21 \\
    \hline
    \multirow{6}{*}{Landmark $\to$ city} & Qwen & 19 & 19 & 23 & 27 (0.97) & 22 & 19 & 22 & 21 \\
     & Llama & 14 & 14 & 17 & 30 (1.00) & 17 & 14 & 17 & 16 \\
     & Mistral & 15 & 12 & 18 & 29 (0.99) & 18 & 15 & 18 & 18 \\
     & Gemma & 25 & 20 & 30 & 41 (0.99) & 28 & 20 & 25 & 25 \\
     & Qwen2.5-14B & 34 & 23 & 34 & 40 (1.00) & 35 & 28 & 34 & 32 \\
     & Phi-4 & 22 & 10 & 22 & 28 (0.98) & 22 & 18 & 22 & 22 \\
    \hline
    \multirow{6}{*}{Country $\to$ continent} & Qwen & 22 & 16 & 22 & 27 (0.99) & 22 & 19 & 22 & 22 \\
     & Llama & 14 & 14 & 17 & 29 (0.98) & 17 & 14 & 17 & 17 \\
     & Mistral & 18 & 14 & 18 & 30 (0.96) & 19 & 15 & 18 & 18 \\
     & Gemma & 25 & 19 & 30 & 40 (1.00) & 25 & 21 & 25 & 25 \\
     & Qwen2.5-14B & 34 & 26 & 32 & 45 (1.00) & 35 & 29 & 32 & 34 \\
     & Phi-4 & 22 & 16 & 22 & 38 (1.00) & 22 & 18 & 22 & 22 \\
    \hline
    \multirow{6}{*}{Capital $\to$ continent} & Qwen & 16 & 16 & 22 & 27 (1.00) & 22 & 19 & 22 & 22 \\
     & Llama & 16 & 14 & 16 & 29 (0.98) & 17 & 14 & 17 & 16 \\
     & Mistral & 18 & 15 & 18 & 30 (0.97) & 18 & 16 & 18 & 18 \\
     & Gemma & 25 & 19 & 30 & 41 (1.00) & 25 & 22 & 25 & 25 \\
     & Qwen2.5-14B & 34 & 32 & 32 & 45 (1.00) & 34 & 30 & 32 & 34 \\
     & Phi-4 & 22 & 16 & 22 & 39 (1.00) & 22 & 17 & 22 & 22 \\
    \hline
    \multirow{6}{*}{Object $\to$ color} & Qwen & 24 & 19 & 22 & 27 (0.93) & 22 & 19 & 22 & 21 \\
     & Llama & 14 & 12 & 21 & 31 (0.85) & 20 & 13 & 20 & 16 \\
     & Mistral & 15 & 15 & 18 & 31 (0.97) & 19 & 15 & 21 & 17 \\
     & Gemma & 29 & 29 & 27 & 37 (1.00) & 29 & 23 & 29 & 26 \\
     & Qwen2.5-14B & 41 & 23 & 38 & 47 (0.97) & 35 & 29 & 34 & 34 \\
     & Phi-4 & 16 & 13 & 21 & 39 (0.94) & 24 & 18 & 23 & 23 \\
    \hline
    \multirow{6}{*}{In-context color} & Qwen & 19 & 14 & 22 & 24 (1.00) & 23 & 19 & 22 & 21 \\
     & Llama & 12 & 12 & 19 & 23 (1.00) & 17 & 14 & 17 & 16 \\
     & Mistral & 19 & 13 & 20 & 24 (1.00) & 19 & 15 & 19 & 16 \\
     & Gemma & 13 & 13 & 28 & 31 (1.00) & 28 & 24 & 28 & 27 \\
     & Qwen2.5-14B & 28 & 23 & 35 & 39 (1.00) & 36 & 29 & 35 & 34 \\
     & Phi-4 & 21 & 17 & 26 & 27 (1.00) & 26 & 18 & 24 & 25 \\
    \hline
    \multirow{6}{*}{Story $\to$ emotion} & Qwen & 22 & 13 & 23 & 27 (0.79) & 19 & 16 & 21 & -- \\
     & Llama & 13 & 13 & 20 & 31 (0.60) & 16 & 13 & 20 & -- \\
     & Mistral & 13 & 13 & 18 & 31 (0.53) & 19 & 14 & 20 & -- \\
     & Gemma & 20 & 20 & 29 & 35 (0.83) & 25 & 21 & -- & -- \\
     & Qwen2.5-14B & 28 & 23 & 41 & 47 (0.80) & 31 & 24 & 33 & -- \\
     & Phi-4 & 20 & 17 & 27 & 39 (0.74) & 21 & 16 & 23 & -- \\
    \hline
  \end{tabular}
  \caption{Per-pair predictors and targets (layers). $\lambda_1$: highest peak; $\lambda_{\min}$: earliest of the three highest peaks; $\arg\max A_{\mathrm{lin}}$ is followed by the maximal value. Transfer: first build layer whose vectors transfer with success $\geq 0.5$. --: undefined (no transfer data for Gemma on emotions; no single input token for emotion stories). Mistral on hours is excluded.}
  \label{tab:lap-perpair}
\end{table*}

\section{Cross-Layer Transfer}
\label{app:transfer}
% Appendix: cross-layer transfer (supplements Section 7). Referenced as app:transfer.
% Numbers: xfer_pack/results/steer_xfer/{report_rules.csv, extra.md, extra_perm.csv}, events_v2/transfer_types_v2.csv, theory/xfer_cum.csv.

This appendix gives the protocol and per-pair results behind Section~\ref{sec:transfer}.

\subsection{Protocol}

\begin{figure*}[p]
    \centering
    \includegraphics[width=\linewidth]{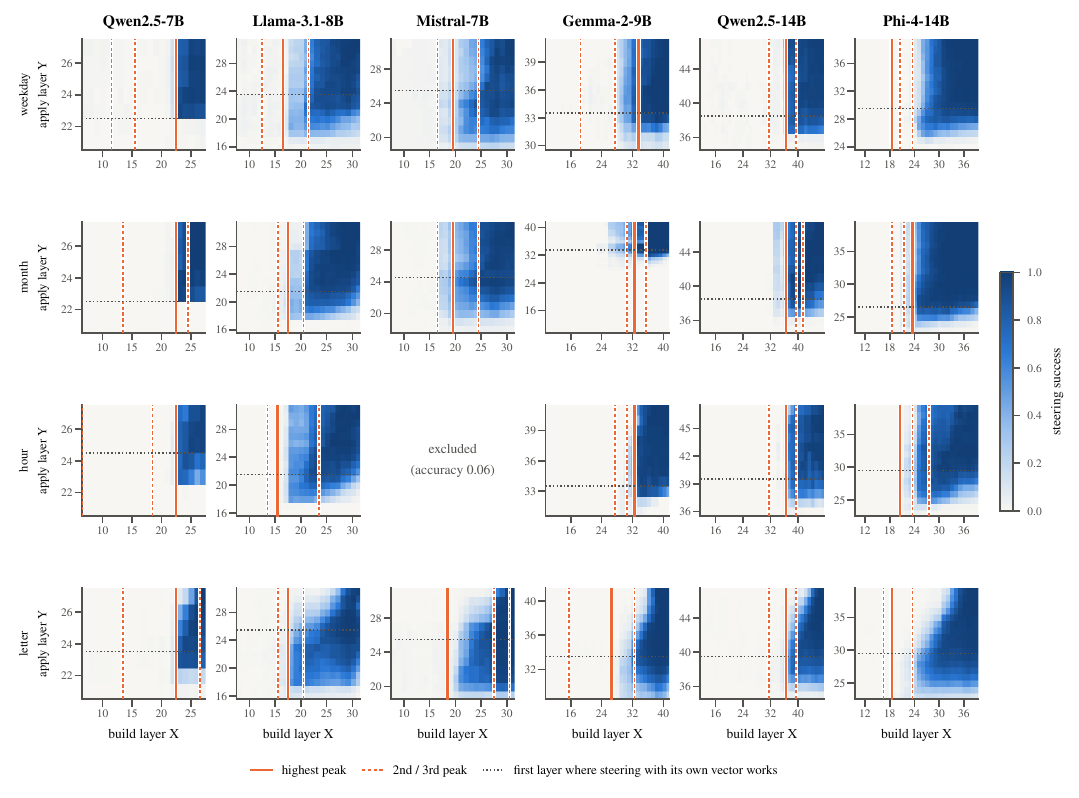}
    \caption{Cross-layer transfer for the cyclic-arithmetic pairs: success when the vector built at layer $X$ (horizontal) is applied at layer
  $Y$ (vertical). Orange lines mark the three highest peaks (solid: highest); below the dotted line, steering fails even with $Y$'s own vector.}
    \label{fig:transfer-all}
  \end{figure*}

\begin{figure*}[p]
    \centering
    \includegraphics[width=\linewidth]{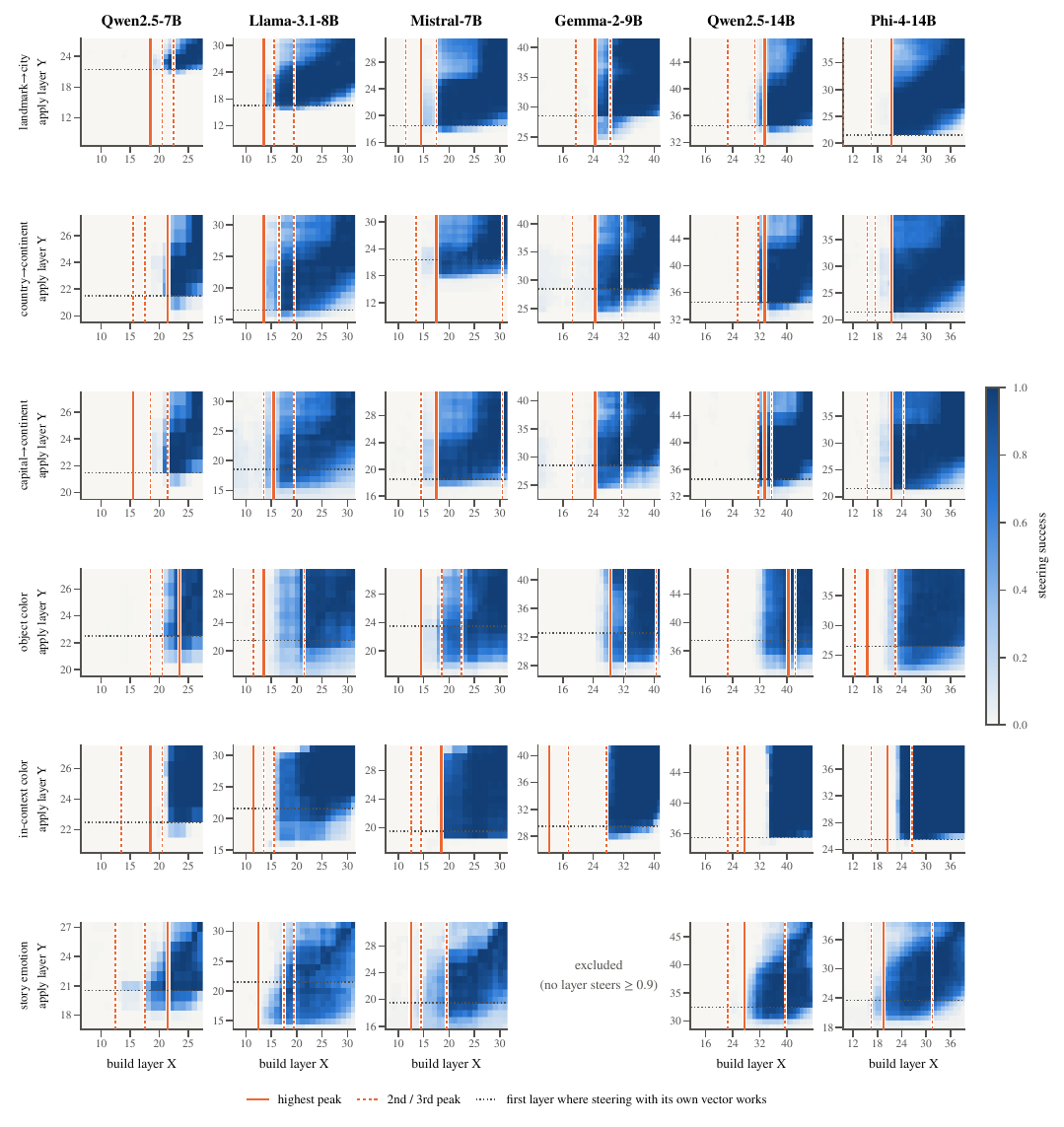}
    \caption{Cross-layer transfer for the retrieval pairs, as in Figure~\ref{fig:transfer-all}.}
    \label{fig:transfer-all-retr}
  \end{figure*}

For every pair of layers $(X, Y)$ we build the centroid-difference direction at $X$ and normalize it.
We then rescale it to the norm of $Y$'s own centroid difference ($\alpha = 1$), and add it at all answer positions at layer $Y$.
Centroids use the other two templates, and only correctly answered prompts are steered (Appendix~\ref{app:interventions}).
The layers $Y$ that enter the transfer of $X$ are those where steering with $Y$'s own direction succeeds on at least 90\% of prompts.
Two pairs are excluded: Mistral on hours, which is too inaccurate, and Gemma on emotions, where no layer reaches 90\%.
Figures~\ref{fig:transfer-all} and ~\ref{fig:transfer-all-retr} show the full $X \times Y$ maps.

\subsection{Per-pair results}

Table~\ref{tab:transfer-all} lists, for every pair:
\begin{itemize}
  \item the highest peak and its event;
  \item the mean transfer of vectors built in the five layers before the highest peak, and at or after it;
  \item the transfer of the vector built at the peak itself;
  \item the number of layers after the peak at which transfer first reaches 0.8;
  \item the layer of the largest increase in transfer, with the event at that layer if it is one of the three highest peaks;
  \item the transfer of the vector built at the last layer.
\end{itemize}
By model, transfer before the peak ranges from 0.02 to \new{0.20}, and after it from 0.67 to \new{0.82}.
Transfer reaches 0.8 within 2.4 layers of the highest peak in \new{Qwen2.5-7B, 3.8 in Qwen2.5-14B,} 4.9 in Gemma, \new{5.9 in Phi-4,} 7.2 in Llama and 8.1 in Mistral.
By the event at the highest peak, it takes \new{0.8} layers after concentration peaks, \new{4.5} after write peaks, \new{8.3} after readable-reorganization peaks and \new{10.8} after peaks with no event\new{; after the single vocabulary-alignment peak it takes 0}.
Before a concentration peak, transfer is already \new{0.33}, because the answer was written earlier \new{(0.87 before the single vocabulary-alignment peak)}; before highest peaks of other types it is at most \new{0.06}.

\begin{table*}[t]
  \centering
  \small
  \setlength{\tabcolsep}{5pt}
  \begin{tabular}{llccccccc}
    \hline
    \textbf{Task} & \textbf{Model} & \begin{tabular}[c]{@{}c@{}}\textbf{Highest}\\\textbf{peak}\end{tabular} & \textbf{Before} & \textbf{After} & \begin{tabular}[c]{@{}c@{}}\textbf{At}\\\textbf{peak}\end{tabular} & \begin{tabular}[c]{@{}c@{}}\textbf{To}\\\textbf{0.8}\end{tabular} & \begin{tabular}[c]{@{}c@{}}\textbf{Largest}\\\textbf{jump}\end{tabular} & \begin{tabular}[c]{@{}c@{}}\textbf{Last}\\\textbf{layer}\end{tabular} \\
    \hline
    \multirow{6}{*}{Weekday} & Qwen & 23 W & 0.04 & 0.92 & 0.87 & +0 & 23\,W & 0.96 \\
     & Llama & 17 W & 0.01 & 0.67 & 0.03 & +6 & 22\,C & 0.93 \\
     & Mistral & 20 W & 0.07 & 0.63 & 0.12 & +7 & 25\,C & 0.96 \\
     & Gemma & 34 C & 0.55 & 0.96 & 0.86 & +0 & 32$^\dagger$ & 1.00 \\
     & Qwen2.5-14B & 37 W & 0.10 & 0.92 & 0.79 & +1 & 36$^\dagger$ & 0.96 \\
     & Phi-4 & 19 -- & 0.00 & 0.59 & 0.00 & +10 & 26$^\dagger$ & 1.00 \\
    \hline
    \multirow{6}{*}{Month} & Qwen & 23 W & 0.01 & 0.94 & 0.86 & +0 & 23\,W & 0.96 \\
     & Llama & 18 W & 0.01 & 0.75 & 0.18 & +4 & 21\,C & 0.92 \\
     & Mistral & 20 W & 0.13 & 0.77 & 0.38 & +5 & 25\,W & 0.97 \\
     & Gemma & 33 C & 0.45 & 0.94 & 0.81 & +0 & 32$^\dagger$ & 1.00 \\
     & Qwen2.5-14B & 37 W & 0.16 & 0.92 & 0.75 & +1 & 37\,W & 0.93 \\
     & Phi-4 & 24 C & 0.08 & 0.91 & 0.43 & +2 & 24\,C & 0.98 \\
    \hline
    \multirow{5}{*}{Hour} & Qwen & 23 W & 0.01 & 0.87 & 0.76 & +2 & 23\,W & 0.96 \\
     & Llama & 16 W & 0.00 & 0.69 & 0.01 & +7 & 18$^\dagger$ & 0.86 \\
     & Gemma & 33 W & 0.09 & 0.94 & 0.78 & +1 & 33\,W & 0.98 \\
     & Qwen2.5-14B & 37 W & 0.02 & 0.85 & 0.58 & +3 & 37\,W & 0.97 \\
     & Phi-4 & 21 W & 0.00 & 0.71 & 0.00 & +8 & 25$^\dagger$ & 0.98 \\
    \hline
    \multirow{6}{*}{Letter} & Qwen & 23 W & 0.01 & 0.76 & 0.48 & +2 & 23\,W & 0.94 \\
     & Llama & 18 W & 0.01 & 0.50 & 0.07 & +10 & 28$^\dagger$ & 0.90 \\
     & Mistral & 19 W & 0.00 & 0.47 & 0.01 & +9 & 28\,W & 0.99 \\
     & Gemma & 27 -- & 0.00 & 0.49 & 0.00 & +10 & 36$^\dagger$ & 0.99 \\
     & Qwen2.5-14B & 37 W & 0.02 & 0.68 & 0.20 & +6 & 40\,W & 0.97 \\
     & Phi-4 & 19 W & 0.00 & 0.44 & 0.00 & +14 & 31$^\dagger$ & 0.98 \\
    \hline
    \multirow{6}{*}{Landmark $\to$ city} & Qwen & 19 R & 0.00 & 0.60 & 0.07 & +5 & 21\,W & 0.91 \\
     & Llama & 14 R & 0.00 & 0.72 & 0.15 & +8 & 16\,W & 0.75 \\
     & Mistral & 15 R & 0.00 & 0.71 & 0.12 & +9 & 18\,W & 0.93 \\
     & Gemma & 25 W & 0.01 & 0.90 & 0.58 & +4 & 25\,W & 0.94 \\
     & Qwen2.5-14B & 34 W & 0.17 & 0.86 & 0.67 & +6 & 34\,W & 0.95 \\
     & Phi-4 & 22 W & 0.01 & 0.83 & 0.71 & +5 & 22\,W & 0.76 \\
    \hline
    \multirow{6}{*}{Country $\to$ continent} & Qwen & 22 W & 0.05 & 0.83 & 0.71 & +3 & 22\,W & 0.89 \\
     & Llama & 14 R & 0.00 & 0.71 & 0.24 & +6 & 17\,W & 0.73 \\
     & Mistral & 18 W & 0.03 & 0.79 & 0.57 & +7 & 18\,W & 0.98 \\
     & Gemma & 25 W & 0.02 & 0.86 & 0.54 & +5 & 25\,W & 0.94 \\
     & Qwen2.5-14B & 34 W & 0.29 & 0.85 & 0.73 & +1 & 32\,R & 0.91 \\
     & Phi-4 & 22 W & 0.04 & 0.86 & 0.86 & +0 & 22\,W & 0.79 \\
    \hline
    \multirow{6}{*}{Capital $\to$ continent} & Qwen & 16 R & 0.00 & 0.46 & 0.00 & +7 & 22\,W & 0.89 \\
     & Llama & 16 W & 0.13 & 0.77 & 0.33 & +8 & 17$^\dagger$ & 0.86 \\
     & Mistral & 18 W & 0.09 & 0.81 & 0.67 & +7 & 18\,W & 0.91 \\
     & Gemma & 25 W & 0.02 & 0.85 & 0.58 & +5 & 25\,W & 0.90 \\
     & Qwen2.5-14B & 34 W & 0.34 & 0.87 & 0.79 & +1 & 32\,W & 0.91 \\
     & Phi-4 & 22 W & 0.07 & 0.87 & 0.89 & +0 & 22\,W & 0.81 \\
    \hline
    \multirow{6}{*}{Object $\to$ color} & Qwen & 24 C & 0.34 & 0.94 & 0.92 & +0 & 23$^\dagger$ & 0.97 \\
     & Llama & 14 W & 0.00 & 0.68 & 0.03 & +7 & 21$^\dagger$ & 0.91 \\
     & Mistral & 15 -- & 0.00 & 0.62 & 0.03 & +10 & 18$^\dagger$ & 1.00 \\
     & Gemma & 29 W & 0.16 & 0.88 & 0.63 & +4 & 29\,W & 0.96 \\
     & Qwen2.5-14B & 41 V & 0.87 & 0.97 & 0.97 & +0 & 33$^\dagger$ & 0.98 \\
     & Phi-4 & 16 -- & 0.00 & 0.67 & 0.00 & +9 & 23\,W & 0.92 \\
    \hline
    \multirow{6}{*}{In-context color} & Qwen & 19 W & 0.00 & 0.66 & 0.00 & +3 & 22$^\dagger$ & 0.96 \\
     & Llama & 12 R & 0.00 & 0.68 & 0.00 & +9 & 17$^\dagger$ & 0.89 \\
     & Mistral & 19 W & 0.00 & 0.92 & 0.77 & +2 & 19\,W & 0.98 \\
     & Gemma & 13 -- & 0.00 & 0.46 & 0.00 & +15 & 28\,W & 0.85 \\
     & Qwen2.5-14B & 28 R & 0.00 & 0.65 & 0.00 & +7 & 35$^\dagger$ & 0.99 \\
     & Phi-4 & 21 R & 0.00 & 0.84 & 0.00 & +3 & 24$^\dagger$ & 0.95 \\
    \hline
    \multirow{5}{*}{Story $\to$ emotion} & Qwen & 22 C & 0.25 & 0.82 & 0.72 & +2 & 22\,C & 0.83 \\
     & Llama & 13 R & 0.00 & 0.51 & 0.00 & -- & 18\,C & 0.64 \\
     & Mistral & 13 R & 0.01 & 0.54 & 0.03 & +17 & 20\,W & 0.85 \\
     & Qwen2.5-14B & 28 R & 0.00 & 0.62 & 0.07 & +12 & 31$^\dagger$ & 0.72 \\
     & Phi-4 & 20 W & 0.05 & 0.75 & 0.37 & +8 & 20\,W & 0.75 \\
    \hline
  \end{tabular}
  \caption{Cross-layer transfer per pair. Highest peak: layer and event (W: write; R: readable reorganization; C: concentration; \new{V: vocabulary alignment;} --: no event). Before / After: mean transfer of vectors built in the five layers before the highest peak / at or after it. At peak and Last layer: transfer of vectors built there. To 0.8: layers after the peak at which transfer first reaches 0.8 (--: never). Largest jump: layer of the largest one-layer increase in transfer, with the event there; $^\dagger$: not one of the three highest peaks. Mistral on hours and Gemma on emotions are excluded.}
  \label{tab:transfer-all}
\end{table*}

\subsection{Reliable structure before the peak}

To check that the boundary is not just the appearance of the answer, we measure how reliably the answer-class structure is present at each layer.
We split the prompts into two halves, compute unbiased matrices of distances between class means in each half, and correlate them.
Table~\ref{tab:reliability} bins all (pair, layer) combinations by this reliability.
At every level of reliability, vectors built after the peak transfer far better than vectors built before it.
Before the peak, \new{230} layers from \new{36} pairs have reliability of at least 0.5, yet their vectors transfer at a mean of \new{0.10}, and only \new{7\%} of them exceed 0.5.

\begin{table}[t]
  \centering
  \begin{tabular}{lcccc}
    \hline
     & \multicolumn{2}{c}{\textbf{Before peak}} & \multicolumn{2}{c}{\textbf{At / after peak}} \\
    \textbf{Reliability} & \textbf{Transfer} & \textbf{Layers} & \textbf{Transfer} & \textbf{Layers} \\
    \hline
    $< 0.3$     & 0.01 & 370 & 0.07 & 19 \\
    0.3--0.5    & 0.01 & 188 & 0.07 & 14 \\
    0.5--0.7    & 0.04 & 88 & 0.13 & 19 \\
    0.7--0.9    & 0.04 & 61 & 0.32 & 75 \\
    $\geq 0.9$  & 0.20 & 81 & 0.82 & 699 \\
    \hline
  \end{tabular}
  \caption{Mean transfer of vectors built at layers binned by the split-half reliability of the answer-class structure at that layer.}
  \label{tab:reliability}
\end{table}

\subsection{Candidate boundaries}

  The transfer boundary is the first layer whose vectors transfer with success of at least 0.5.
  Table~\ref{tab:transfer-boundary} compares candidate markers of it.
  For each candidate it reports the transfer of vectors built just before and after it, and its distance to the boundary.
  The highest shape-change peak lies on average \new{2.6} layers before the boundary, and vectors built before it transfer at
  \new{0.08}.
  \new{The first layers with $A_{\mathrm{lin}} > 0.1$ and with logit-lens probability $\geq 0.1$ (Section~\ref{sec:events}) lie closest to the boundary (mean error 1.6 layers each), but vectors built
  before them still transfer at 0.19 and 0.22.}
  The probe and the reliability of the class structure fire much earlier, \new{6.4 to 7.6} layers before the boundary.
  Thus the answer becomes decodable well before vectors built from it carry over.

  \begin{table}[t]
    \centering
    \begin{tabular}{lcccc}
      \hline
      \textbf{Candidate} & \textbf{Before} & \textbf{After} & \textbf{Error} & \textbf{Bias} \\
      \hline
      Highest shape peak                   & 0.08 & 0.75 & 3.2 & $-$2.6 \\
      $A_{\mathrm{lin}} > 0.1$           & 0.19 & 0.85 & 1.6 & +0.0 \\
      Logit-lens probability $\geq 0.1$  & 0.22 & 0.86 & 1.6 & +0.5 \\
      Probe $\geq 0.5$                   & 0.02 & 0.61 & 7.6 & $-$7.6 \\
      Reliability $\geq 0.5$             & 0.03 & 0.64 & 6.4 & $-$6.4 \\
      \hline
    \end{tabular}
    \caption{Candidate markers of the transfer boundary (58 pairs). Before / After: mean transfer of vectors built in the
  five layers before the candidate / at or after it. Error: mean absolute distance to the boundary (layers); Bias: mean
  signed distance (negative: earlier). $A_{\mathrm{lin}}$ follows \citet{billa2026predicting}; the logit-lens probability of
  the answer is the signal of Section~\ref{sec:events}. Probe and reliability are restricted to the late layers.}
    \label{tab:transfer-boundary}
  \end{table}

\subsection{Choosing the layer to build a vector}

Mean transfer of the vector built at a layer chosen by different rules:
\begin{itemize}
  \item five layers before the highest peak: \new{0.08};
  \item the highest peak itself: \new{0.39};
  \item two layers after it: \new{0.50};
  \item the first layer with logit-lens probability $\geq 0.1$: \new{0.66};
  \item 80\% of depth: \new{0.76};
  \item the first layer where native steering succeeds on 90\% of prompts: \new{0.78};
  \item the last layer: \new{0.91};
  \item the best layer in hindsight: 0.96.
\end{itemize}
Choosing 80\% of depth works poorly in \new{Qwen2.5-7B} (0.45), because in \new{Qwen2.5-7B} this layer often falls before the peak.

\subsection{Permutation test and cumulative shape change}

The largest increase in transfer falls exactly on one of the three highest peaks in \new{39 of 58} pairs, within one layer of one in \new{48}, and within one layer of the highest peak in \new{26}.
To test these counts, we circularly shift the three peaks of each pair within its late layers, keeping their spacing (10{,}000 shifts).
The shifted peaks give \new{6.6, 18.8 and 6.7} pairs on average, and no shift reaches the observed counts ($p < 10^{-4}$).

For the cumulative-shape analysis of Section~\ref{sec:transfer-cumulative}, we use the \new{58} pairs of Table~\ref{tab:transfer-all} and group all $(X, Y)$ with $X \neq Y$ by distance $|X - Y|$ and by direction ($X < Y$ or $X > Y$).
Within each group we correlate transfer with the cumulative shape change $\sum_{\ell} \Delta_\ell$ between $X$ and $Y$, and average the Spearman correlations over groups.
Over all pairs of layers, transfer correlates with layer distance at a median $\rho = \new{-0.72}$ and with cumulative shape change at $\new{-0.81}$.
The second is stronger in \new{41 of 58} pairs.
Within groups of fixed distance and direction, the median correlation with cumulative shape change is $\new{-0.50}$, and it is negative in \new{54 of 58} pairs.

\section{Search for a Causal Layer}
\label{app:search}

This appendix gives the details of the search of Section~\ref{sec:search}.

\paragraph{Targets and tests.}
For each pair, a test passes at layer $\ell$ from the boundary onward, and the boundary is the first late layer (from $0.25L$ on) that passes.
\emph{Handoff}: patching the input token falls below half of its maximum after that maximum (the maximum must be at least 0.2).
\emph{Onset}: steering the answer positions at $\alpha = 1$ switches at least half of the prompts (best of the three directions of Appendix~\ref{app:sweep}).
\emph{Transfer}: a vector built at layer $X$ has $T(X) \geq 0.5$ (Section~\ref{sec:transfer}); one test evaluates $T$ at one build layer.
There are 170 pairs with a defined boundary (53, 59 and 58).
For four of the six models the patching curves behind the handoff test are read from the figures of Appendix~\ref{app:handoff}, so their handoff costs are approximate.

\paragraph{Search.}
A search stops when a failing layer lies directly below a passing one, or when the first late layer passes; every strategy therefore returns the layer of the full sweep whenever a test keeps passing once it passes, which holds in all 170 pairs.
\emph{Full sweep} tests every late layer.
\emph{Binary search} halves the late layers without a prior.
\emph{Shape peaks} build the prior of Section~\ref{sec:search} from the top-3 peaks (weights $3{:}2{:}1$ by rank, $.5/.25/.25$ on the peak and its neighbours, 10\% uniform) and ask the tests of the tree that minimizes the expected number of tests, computed by dynamic programming over layer intervals in $O(L^3)$.
\emph{Logit lens} uses the same tree and weights around the first layer with $A_{\mathrm{lin}} > 0.1$.
Knowing the boundary in advance costs two tests, one passing and one failing layer, which is the lower limit.
Estimating the weights for each rank and each offset of $-3$ to $+3$ on the other five models (same boundary type) instead of fixing them gives the same mean (3.8 tests).

\begin{table}[t]
  \centering
  \footnotesize
  \setlength{\tabcolsep}{3pt}
  \begin{tabular}{llcccc}
    \hline
    Model & Boundary & Full & Binary & Lens & Peaks \\
    \hline
    \multirow{3}{*}{Gemma-9B} & Handoff & 32 & 5.0 & \textbf{4.6} & 4.8 \\
     & Onset, $\alpha{=}1$ & 32 & 5.0 & 5.4 & \textbf{3.7} \\
     & Transfer & 32 & 5.0 & 4.8 & \textbf{3.4} \\
    \hline
    \multirow{3}{*}{Llama-8B} & Handoff & 24 & 4.9 & 4.4 & \textbf{2.9} \\
     & Onset, $\alpha{=}1$ & 24 & 4.4 & \textbf{4.1} & 4.3 \\
     & Transfer & 24 & 4.3 & \textbf{3.5} & 4.7 \\
    \hline
    \multirow{3}{*}{Mistral-7B} & Handoff & 24 & 4.6 & 3.1 & \textbf{2.9} \\
     & Onset, $\alpha{=}1$ & 24 & 4.9 & \textbf{3.2} & \textbf{3.2} \\
     & Transfer & 24 & 4.8 & \textbf{3.4} & 3.6 \\
    \hline
    \multirow{3}{*}{Phi-4} & Handoff & 30 & 5.0 & 4.6 & \textbf{3.8} \\
     & Onset, $\alpha{=}1$ & 30 & 5.0 & 4.2 & \textbf{4.0} \\
     & Transfer & 30 & 5.0 & \textbf{4.2} & 4.9 \\
    \hline
    \multirow{3}{*}{Qwen-14B} & Handoff & 36 & 5.0 & 5.3 & \textbf{4.3} \\
     & Onset, $\alpha{=}1$ & 36 & 5.4 & 5.0 & \textbf{4.3} \\
     & Transfer & 36 & 5.3 & \textbf{4.0} & 4.1 \\
    \hline
    \multirow{3}{*}{Qwen-7B} & Handoff & 21 & 4.8 & \textbf{2.9} & 3.0 \\
     & Onset, $\alpha{=}1$ & 21 & 4.4 & \textbf{2.5} & 3.3 \\
     & Transfer & 21 & 4.7 & \textbf{2.4} & 3.0 \\
    \hline
  \end{tabular}
  \caption{Layers tested to find each boundary, by model (mean over the model's pairs; bold: fewest of binary search, logit lens and peaks).}
  \label{tab:search-models}
\end{table}

\paragraph{Peaks from disjoint prompts.}
With the peaks computed on half A of the prompts and the boundaries measured on half B (Appendix~\ref{app:split}; 24 pairs for the handoff, 23 for the onset), the tree needs \new{3.0} tests for the handoff and \new{3.9} for the onset, against \new{4.9} for binary search and \new{27.8--28.0} for a sweep; peaks from half B itself need \new{3.0} and \new{3.5}.
The tree returns the sweep's layer in 98\% of the pairs in both cases.

\paragraph{Harder tasks.}
On the multi-step arithmetic and kinship tasks (Appendix~\ref{app:harder}; 24 conditions each for the handoff and the onset), the tree needs \new{3.4} tests for the handoff and \new{4.6} for the onset, against \new{4.8} and \new{4.7} for binary search and \new{25} for a sweep; binary search returns the sweep's layer in 98\% of these conditions and the tree in all of them.
Means over both boundaries are \new{3.9, 2.5, 5.1, 3.0, 3.6 and 4.8} for the peaks (Llama arithmetic, Llama kinship, Phi-4 arithmetic, Phi-4 kinship, Qwen-7B arithmetic, Qwen-7B kinship), against \new{4.8, 4.0, 5.0, 5.0, 4.8 and 4.2} for binary search.
Peaks help less on Phi-4 arithmetic, where several peaks compete for the first rank, and on Qwen kinship.

\section{The Blurred-Input Model}
\label{app:theory}
This appendix gives the derivation behind Section~\ref{sec:theory}, the regime after the answer is computed, the extension to tasks without arithmetic structure, the estimation procedure, and per-pair results.

\subsection{Derivation}

Let $s$ be uniform on $\mathbb{Z}_N$, $k$ uniform on $\mathcal{K} \subset \mathbb{Z}_N$, and $D = s + k$.
Under the additive model $h = \mu + a(s) + b(k) + \varepsilon$, $\mathbb{E}[b(k) \mid D] = \mathbb{E}[b(k)] = 0$, because $k$ is independent of $D$ when $s$ is uniform.
Hence $c(D) = \mathbb{E}[a(D - k)] = (a \ast p_{\mathcal{K}})(D)$.
Writing $\hat f(\omega) = \sum_{x} f(x) e^{-2\pi i \omega x / N}$, the convolution theorem gives
  \begin{equation}
  \begin{split}
    \hat c(\omega) &= \hat a(\omega)\, \hat p_{\mathcal{K}}(\omega), \\
    \hat p_{\mathcal{K}}(\omega) &= \frac{1}{|\mathcal{K}|} \sum_{k \in \mathcal{K}} e^{-2\pi i \omega k / N}.
  \end{split}
  \end{equation}
For our tasks $\mathcal{K} = \{1, \dots, 6\}$.
\begin{itemize}
  \item \emph{Weekdays} ($N = 7$): $\mathcal{K}$ contains every nonzero residue, so $\sum_{k=0}^{6} e^{-2\pi i \omega k/7} = 0$ gives $\hat p_{\mathcal{K}}(\omega) = -1/6$ for all $\omega \neq 0$. The blur is uniform: $c = -a/6$, a reflected and shrunken copy of the start-item configuration.
  \item \emph{Months and hours} ($N = 12$): $|\hat p_{\mathcal{K}}(\omega)| = 0.64, 0, 0.24, 0, 0.17, 0$ for $\omega = 1, \dots, 6$. All even frequencies vanish, so the blurred configuration keeps only the odd Fourier components of $a$ and has a different shape from it.
  \item \emph{Letters} ($N = 26$): $\hat p_{\mathcal{K}}$ is a low-pass filter ($0.92, 0.69, 0.39, \dots$), and the blurred configuration stays close to a smoothed copy of $a$ at every layer.
\end{itemize}
Procrustes disparity ignores scale and reflection.
For weekdays, the blurred configuration therefore has the same shape as the start-item configuration, and the shape changes only when the answer-organized component $u(D)$ takes over.
For months and hours, the shape also changes because the blur removes some frequencies.

\paragraph{After the answer is computed.}
Once the model computes the answer, a component organized by $D$ itself enters the state,
  \begin{equation}
  \begin{split}
    h(s, k) &= \mu + a(s) + b(k) + u(D) + \varepsilon, \\
    c(D) &= (a \ast p_{\mathcal{K}})(D) + u(D).
  \end{split}
  \label{eq:two-regime}
  \end{equation}
While the blurred term dominates, a centroid difference $c(D') - c(D)$ is a difference of blurred start-item features, so adding it moves the representation of the inputs rather than of the answer.
When $u$ dominates, centroid differences point along the answer, and steering and transfer can work.
This decomposition parallels the functional ANOVA of \citet{arora2026causal}: the additive terms correspond to their main and pairwise terms, and $u(D)$ to their answer-organized three-way term.
Unlike that analysis, the shape signal needs no knowledge of the inputs.

\paragraph{General tasks.}
Outside cyclic arithmetic the two regimes cannot be separated in this way.
For an answer $Y = g(X)$, every state is a function of the input, and when one part of the input, such as the cue, determines the answer by itself, a state that depends only on that part already separates the answer classes.
We therefore make no claim about the mechanism on these tasks.
We test only a consequence of the signal-to-noise argument that holds in either regime: steering should need less strength where the answer classes are more separable, as measured by the ratio of between-class to within-class variance (the Fisher ratio; \emph{Separability and steering strength} below).

\subsection{Estimation and identification}
\label{app:theory-est}

\paragraph{An additive fit is not enough.}
Suppose we fit only $h = \mu + a(s) + b(k) + t(\text{template}) + r$ and take $\mathbb{E}[a(s) \mid D]$ as the blurred part.
This misattributes answer information.
For $h = u(D)$, the fitted start effect is $a(s) = \mathbb{E}_k[u(s + k)]$, and its answer-grouped average has Fourier multiplier $|\hat p_{\mathcal{K}}(\omega)|^2$.
The bias is negligible for weekdays ($|\hat p_{\mathcal{K}}|^2 = 1/36$) but not for letters: with $u$ on a circle, the additive fit labels 71\% of the centroid energy as blurred.
A high additive $R^2$ is therefore not evidence for the blurred-input regime.

\paragraph{Joint fit.}
At each layer we fit $h = \mu + a(s) + b(k) + t(\text{template}) + u(D) + r$ by least squares on the balanced design $s \times k \times \text{template}$.
The terms are identifiable.
If $a(s) + b(k) + u(s + k) = 0$ for all $s$ and all $k \in \mathcal{K}$, then for every frequency $\omega \neq 0$, $\hat a(\omega) + \hat u(\omega)\, e^{2\pi i \omega k / N} = 0$ for every $k \in \mathcal{K}$; two offsets that differ by one therefore force $\hat a(\omega) = \hat u(\omega) = 0$.
In the balanced design, $k$ and the template are independent of $D$, and the residual is orthogonal to the answer indicators.
Each answer centroid is therefore exactly $c(D) = B(D) + U(D)$, with $B = a \ast p_{\mathcal{K}}$ and $U = u$.
We subtract from $\|B\|^2$ and $\|U\|^2$ their expected noise contribution, estimated from the residual variance.
The \emph{shares} are $\|B\|^2$ and $\|U\|^2$ as fractions of $\|B\|^2 + \|U\|^2$.
Because $B + U$ is exactly $c$, the estimation errors of $B$ and $U$ are anticorrelated, so noise inflates both energies and makes the raw cross term $2\langle B, U \rangle$ negative (median \new{$-9\%$} of $\|c\|^2$ before the highest peak and \new{$-5\%$} after it).
After the same noise correction, its median is \new{$+6\%$} and \new{$-4\%$} of $\|B\|^2 + \|U\|^2$, but it is not interpretable where one part is near zero, so we do not use it.
Without any correction, $B$ carries a median of \new{72\%} before the highest peak and $U$ \new{86\%} after it, and the crossover lies within one layer of a peak in \new{20 of 23} pairs (Table~\ref{tab:theory}).
The \emph{crossover} is the first layer beyond a quarter of the depth after which $\|U\|^2$ stays above $\|B\|^2$.
We also report the variance of the activations that $u(D)$ explains beyond the additive terms: its median is \new{0.4\%} before the highest peak and \new{21\%} after it.

\paragraph{Recovery on synthetic states.}
We ran the estimator on synthetic states over the same designs ($N = 7, 12, 26$).
For answer-only states, with circular or random $u$, it assigns 0\% to the blurred part, and for input-only states 100\%.
For random mixtures with isotropic noise up to the size of the signal, the median absolute error of the blurred share is at most 0.02 (\texttt{joint\_check.py}).

\paragraph{Noise correction for the weekday prediction.}
Each class has only 18 prompts, so sampling noise inflates centroid norms.
Each template is a complete $s \times k$ design.
Let $\bar a(s) = \mathbb{E}[h \mid s] - \mu$ be the start-item centroids; under the input-only model $\bar a = a$, and under an answer-only model $\bar a = -u/6$, so $c = -6\bar a$.
Both give a cosine of 1 between $c$ and $-\bar a$, so only the size ratio separates them.
We estimate $c$ from one template and $\bar a$ from another, and average over the six ordered pairs of templates.
Cross-template inner products such as $\langle c_i, c_j \rangle$ and $\langle c_i, -\bar a_j \rangle$ are unbiased by the noise.
Before the highest peak, this correction moves the median cosine between $c$ and $-\bar a$ from \new{0.68} to \new{0.78}, and the median size ratio $\|c\|/\|\bar a\|$ from \new{0.27} to \new{0.23} (predicted: 1 and 0.17).
The remaining gap from the prediction indicates a small answer component already present before the peak.
After the peak, the size ratio rises to \new{0.3--1.6}, as the answer component dominates.

\paragraph{Separability and steering strength.}
This tests the prediction for general tasks: steering should need less strength where the answer classes are more separable.
For each layer $Y$ in the strength sweep (Section~5), we take the smallest strength at which steering with $Y$'s own direction succeeds on half of the prompts.
Layers where no strength succeeds are assigned twice the largest strength.
Across layers, this required strength correlates negatively with the Fisher ratio in all 59 pairs (median Spearman $\rho = -0.83$ for $\alpha$, $-0.81$ for $c$).
Both quantities also change with depth.
Controlling for the layer index, the partial rank correlation remains negative in 54 of 59 pairs for $\alpha$ and 57 of 59 for $c$ (median $-0.13$ and $-0.13$).

\subsection{Per-pair results}
\begin{figure*}[t]
  \centering
  \includegraphics[width=\linewidth]{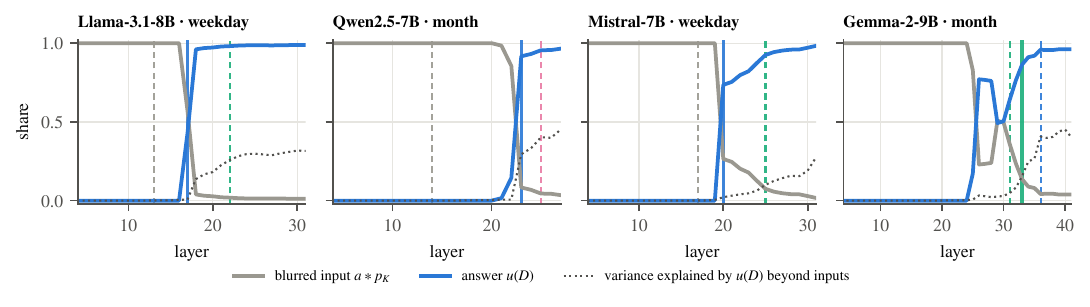}
  \caption{Noise-corrected share of $\|B\|^2 + \|U\|^2$ carried by the blurred input $a \ast p_{\mathcal{K}}$ (gray) and by the answer component $u(D)$ (blue) in the joint fit, and the variance of the activations explained by $u(D)$ beyond the inputs (dotted), across layers. Vertical lines mark the three highest shape-change peaks (solid: highest peak).}
  \label{fig:theory-conv}
\end{figure*}

Table~\ref{tab:theory} lists the per-pair estimates and Figure~\ref{fig:theory-conv} shows four examples.
The answer component overtakes the blurred part in all \new{23} pairs, and the crossover lies within one layer of one of the three highest peaks in \new{21}.
The two exceptions lie two layers from the highest peak: after it for Mistral on months, and before it for Qwen2.5-14B on weekdays.
Letters, which an additive fit alone assigns to the blurred part at every layer, now cross in all six models, each within one layer of a peak.
Before the highest peak, the blurred part carries at least 94\% in \new{14} pairs.
It carries less on Gemma (\new{16\%, 37\% and 73\%} on weekdays, months and hours), consistent with Gemma writing the answer before its highest peak (Appendix~\ref{app:figs}); on weekdays its crossover falls on the earlier peak at layer \new{28}.
Smaller pre-peak answer components also appear in Qwen2.5-14B (\new{73--87\%} blurred) and on Phi-4 months (\new{74\%}).
The joint fit needs the stored activations of a complete $s \times k \times \text{template}$ design, which are available for the six main models; the four smaller models are therefore not included.

\begin{table*}[t]
  \centering
  \small
  \setlength{\tabcolsep}{3pt}
  \begin{tabular}{llccccccc}
    \hline
    \textbf{Model} & \textbf{Task} & \textbf{Peak} & \textbf{Top-3} & \textbf{Cross.} & \textbf{Blur (pre)} & \textbf{Blur, raw (pre)} & \textbf{Answer (post)} & \textbf{$\Delta R^2_u$ (post)} \\
    \hline
    Gemma-2-9B & hour & 33 & 28, 31, 33 & 32 & 0.73 & 0.67 & 0.91 & 0.37 \\
    Gemma-2-9B & letter & 27 & 16, 27, 33 & 33 & 0.99 & 0.79 & 0.38 & 0.02 \\
    Gemma-2-9B & month & 33 & 31, 33, 36 & 30 & 0.37 & 0.35 & 0.94 & 0.35 \\
    Gemma-2-9B & weekday & 34 & 19, 28, 34 & 28 & 0.16 & 0.14 & 0.99 & 0.28 \\
    Llama-3.1-8B & hour & 16 & 14, 16, 24 & 17 & 1.00 & 0.72 & 0.80 & 0.21 \\
    Llama-3.1-8B & letter & 18 & 16, 18, 21 & 22 & 1.00 & 0.72 & 0.42 & 0.05 \\
    Llama-3.1-8B & month & 18 & 16, 18, 21 & 18 & 1.00 & 0.76 & 0.88 & 0.23 \\
    Llama-3.1-8B & weekday & 17 & 13, 17, 22 & 18 & 1.00 & 0.43 & 0.97 & 0.19 \\
    Mistral-7B & letter & 19 & 19, 28, 31 & 30 & 1.00 & 0.89 & 0.15 & 0.01 \\
    Mistral-7B & month & 20 & 17, 20, 25 & 22 & 0.85 & 0.75 & 0.63 & 0.07 \\
    Mistral-7B & weekday & 20 & 17, 20, 25 & 20 & 1.00 & 0.55 & 0.83 & 0.06 \\
    Qwen2.5-7B & hour & 23 & 7, 19, 23 & 23 & 0.98 & 0.76 & 0.93 & 0.39 \\
    Qwen2.5-7B & letter & 23 & 14, 23, 27 & 23 & 0.95 & 0.79 & 0.73 & 0.21 \\
    Qwen2.5-7B & month & 23 & 14, 23, 25 & 23 & 0.97 & 0.65 & 0.95 & 0.40 \\
    Qwen2.5-7B & weekday & 23 & 12, 16, 23 & 23 & 1.00 & 0.28 & 0.99 & 0.38 \\
    Phi-4 & hour & 21 & 21, 24, 28 & 22 & 0.99 & 0.81 & 0.72 & 0.14 \\
    Phi-4 & letter & 19 & 17, 19, 24 & 25 & 0.99 & 0.87 & 0.27 & 0.02 \\
    Phi-4 & month & 24 & 19, 22, 24 & 23 & 0.74 & 0.65 & 0.87 & 0.23 \\
    Phi-4 & weekday & 19 & 19, 21, 24 & 22 & 1.00 & 0.55 & 0.48 & 0.01 \\
    Qwen2.5-14B & hour & 37 & 32, 37, 40 & 37 & 0.87 & 0.73 & 0.81 & 0.24 \\
    Qwen2.5-14B & letter & 37 & 32, 37, 40 & 37 & 0.83 & 0.72 & 0.69 & 0.13 \\
    Qwen2.5-14B & month & 37 & 37, 40, 42 & 37 & 0.79 & 0.62 & 0.91 & 0.28 \\
    Qwen2.5-14B & weekday & 37 & 32, 37, 40 & 35 & 0.73 & 0.28 & 0.98 & 0.28 \\
    \hline
  \end{tabular}
  \caption{Joint fit of inputs and answer on cyclic-arithmetic pairs. Peak: highest shape-change peak; Cross.: crossover layer. Blur and Answer are the noise-corrected shares of the blurred part $a \ast p_{\mathcal{K}}$ and of $u(D)$ in $\|B\|^2 + \|U\|^2$, and Blur, raw is the uncorrected share; all are averaged over the five layers before (pre) or after (post) the highest peak. $\Delta R^2_u$: variance of the activations explained by $u(D)$ beyond the additive terms. Mistral-7B on hours is excluded throughout.}
  \label{tab:theory}
\end{table*}

\subsection{Steering with the parts of the centroid difference}
\label{app:theory-ub}

At every layer we split the centroid difference $v = \bar h_{\text{target}} - \bar h_{\text{source}}$ into its blurred part $B$ and its answer part $U$, using the joint fit above, and steer the answer positions with each alone ($\alpha = 1$; Qwen2.5-7B and Llama-3.1-8B, weekdays and months; late layers).
We also rescale each part to the norm of the full difference, and use a random direction of that norm.
Table~\ref{tab:ub} gives the share of prompts switched to the target answer, averaged over layers before and from the highest peak.
Before the peak nothing steers.
From the peak on, $U$ alone steers almost as well as the full difference, and $B$ does not, even when its norm is raised to that of the full difference.
In all 32 layers where the full difference switches at least half of the prompts, $U$ does too and $B$ never does.

\begin{table}[t]
  \centering
  \small
  \setlength{\tabcolsep}{4pt}
  \begin{tabular}{lcc}
    \hline
    Direction & Before the peak & At / after it \\
    \hline
    Full centroid difference & .00 & .83 \\
    Answer part $U$ & .00 & \textbf{.81} \\
    Blurred part $B$ & .00 & .01 \\
    $U$ rescaled to the full norm & .00 & .82 \\
    $B$ rescaled to the full norm & .00 & .09 \\
    Random, same norm & .00 & .00 \\
    \hline
  \end{tabular}
  \caption{Share of prompts switched by steering with the parts of the centroid difference, relative to the highest peak.}
  \label{tab:ub}
\end{table}

\section{Results Without Low-Accuracy Pairs}
\label{app:lowacc}
% Appendix: results without the low-accuracy pairs. Referenced as app:lowacc.
% Numbers: paper_plan/lowacc_v2.py -> lowacc_v2.csv.

Four model--task pairs have accuracy below 0.55: Llama and Mistral on letters, Gemma on hours, and Mistral on emotions (Table~\ref{tab:data}).
Table~\ref{tab:lowacc} repeats the main statistics of Sections~\ref{sec:events}--\ref{sec:transfer} without them.
Every result keeps its direction and remains significant where a test applies.
The largest change \new{in significance} is in the comparison with logit-lens accessibility: lower-bound violations at $\alpha = 1$ \new{become 3 against 15 ($p = 0.002$, from $0.001$)}.
The permutation test for the handoff uses 5{,}000 circular shifts here.

\begin{table*}[t]
  \centering
  \small
  \begin{tabular}{lp{7cm}cc}
    \hline
    \textbf{Section} & \textbf{Result} & \textbf{All pairs} & \textbf{Without the four pairs} \\
    \hline
    Sec.~\ref{sec:events} & Highest peak is a write vs. non-peak layers & 0.61 vs 0.22 (n=59) & 0.60 vs 0.22 (n=55) \\
     & Highest peaks that are vocabulary alignment only & 1 & 1 \\
     & Readable-reorganization peaks with logit lens $<$ 0.001 & 35/38 & 34/37 \\
    Sec.~\ref{sec:handoff} & Handoff within at most one layer (patching gap $\leq$ 1) & 46/53 & 43/50 \\
     & Handoff within $\pm$1 of a top-3 peak & 44/53 (null 16.7, p$<$0.001) & 41/50 (null 15.7, p$<$0.001) \\
     & Write highest peaks at the handoff ($\pm$1) & 28/35 & 26/32 \\
    Sec.~\ref{sec:onset} & Onset at $\alpha$=1 no earlier than highest peak $-$ 1 & 56/59 & 52/55 \\
     & Onset within $\pm$1 of a top-3 peak ($\alpha$=1 / $\alpha$=8 / c=0.8) & 0.81 / 0.71 / 0.66 & 0.80 / 0.73 / 0.65 \\
     & Onsets $>$ 1 layer before the earliest peak ($\alpha$=1 / $\alpha$=8 / c=0.8) & 0 / 6 / 6 of 59 & 0 / 4 / 5 of 55 \\
     & Lower-bound violations at $\alpha$=1: highest peak vs $A_{\mathrm{lin}}$ $>$ 0.1 & 3 vs 17 (p=0.001) & 3 vs 15 (p=0.002) \\
    Sec.~\ref{sec:transfer} & Transfer before / at-or-after the highest peak & 0.08 / 0.75 (n=58) & 0.09 / 0.76 (n=54) \\
     & Largest transfer jump exactly on a top-3 peak & 39/58 & 36/54 \\
     & Transfer decreases with cumulative shape change at fixed distance & 54/58 (median $\rho = -0.50$) & 50/54 (median $\rho = -0.48$) \\
    \hline
  \end{tabular}
  \caption{Main results with all pairs and without the four pairs whose accuracy is below 0.55. Pair counts differ across rows because each analysis has its own exclusions (Sections~\ref{sec:handoff} and~\ref{sec:transfer}).}
  \label{tab:lowacc}
\end{table*}

\section{Figures for the Other Models}
\label{app:figs}
  The main text illustrates each result with Qwen2.5-7B, a model with one-step writing.
  This appendix gives the counterparts of Figures~\ref{fig:overview}--\ref{fig:transfer} for Llama-3.1-8B,
  Mistral-7B\new{,} Gemma-2-9B\new{, Qwen2.5-14B and Phi-4}.
  Overview, event and handoff figures use a compact layout and show the tasks where each model's events
  are clearest; onset and transfer figures show all ten tasks, as in Figures~\ref{fig:onset}
  and~\ref{fig:transfer}.
  All pairs appear in Appendices~\ref{app:events}, \ref{app:handoff}, \ref{app:sweep}
  and~\ref{app:transfer}.
  Panel~(c) of each handoff figure aggregates over all pairs and is the same for every model.
  Steering onsets in these figures and their captions use each layer's own direction, as in Figure~\ref{fig:onset}; Table~\ref{tab:sweep-all} takes the earliest over three directions, so a few per-model counts differ.
  In models with multi-step writing, steering and transfer rise more gradually after the peak than in \new{Qwen2.5-7B}, as
  described in Sections~\ref{sec:events-steps} and~\ref{sec:transfer-jumps}.

  \subsection{Llama-3.1-8B}
  \label{app:figs-llama}

\begin{figure*}[t]
    \centering
    \includegraphics[width=\linewidth]{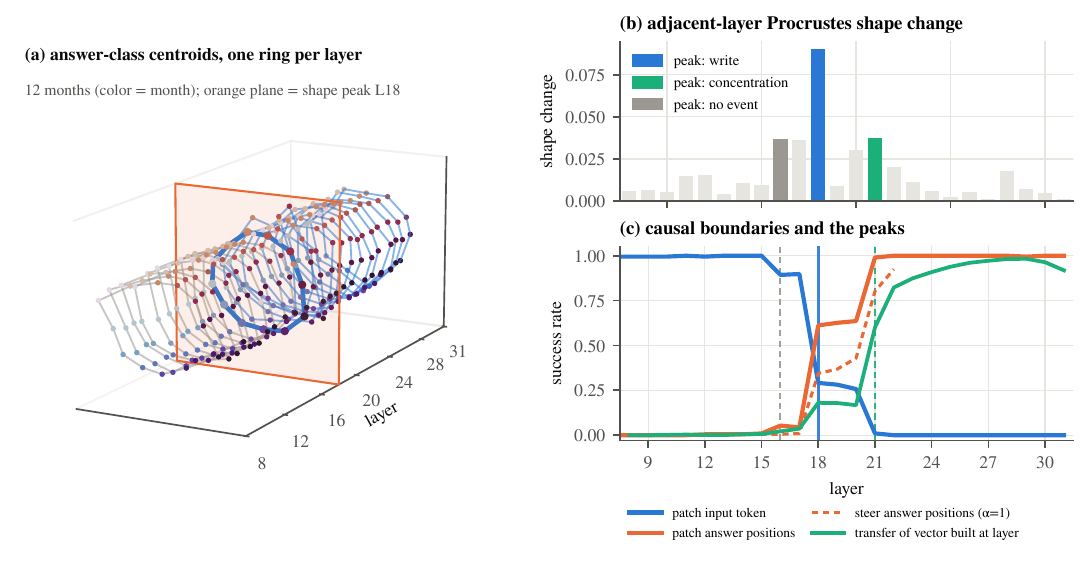}
    \caption{Overview for Llama-3.1-8B (counterpart of Figure~\ref{fig:overview}). Month: the highest peak
  (write, layer 18) coincides with the handoff (layer 18). Steering and transfer rise over the following
  layers, because Llama relays the answer through chat-template positions before it reaches the last
  token.}
    \label{fig:overview-llama}
  \end{figure*}

\begin{figure*}[t]
    \centering
    \includegraphics[width=\linewidth]{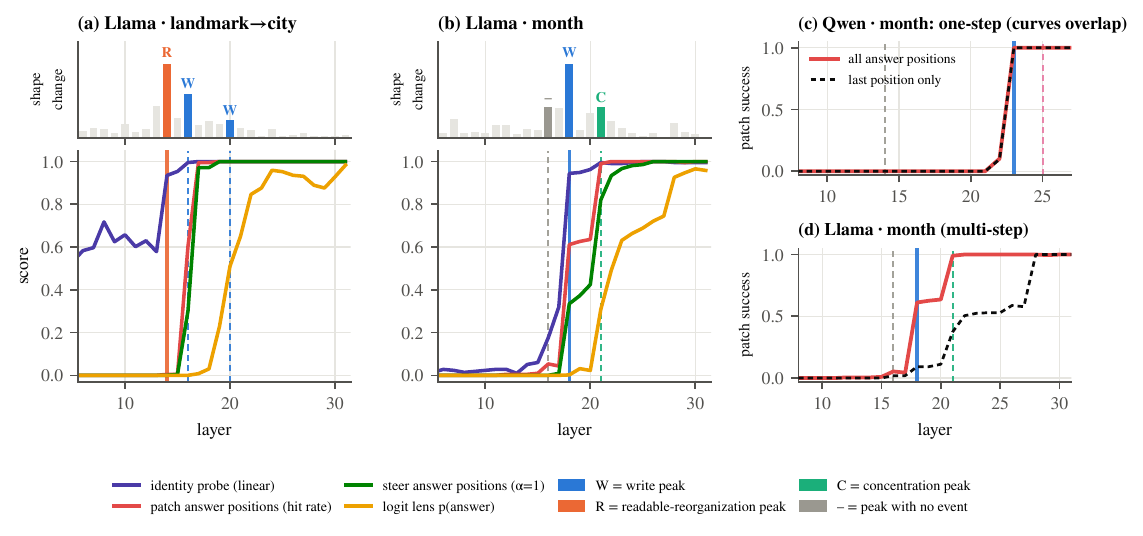}
    \caption{Events at peaks for Llama-3.1-8B (counterpart of Figure~\ref{fig:events}). (a) Landmark $\to$
  city: readable reorganization at layer 14, write at layer 16. (b) Month: write at layer 18. (c, d)
  One-step (\new{Qwen2.5-7B}) versus multi-step (Llama) writing.}
    \label{fig:events-llama}
  \end{figure*}

\begin{figure*}[t]
    \centering
    \includegraphics[width=\linewidth]{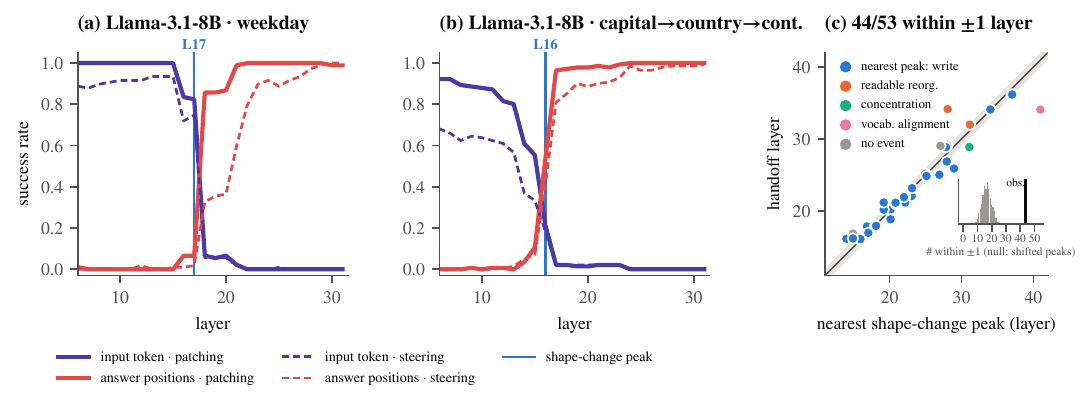}
    \caption{Handoff for Llama-3.1-8B (counterpart of Figure~\ref{fig:handoff}). (a) Weekday: the handoff
  (layer 18) falls one layer after the highest peak (write, layer 17). (b) Capital $\to$ continent: the
  handoff falls on the write peak at layer 16, after a readable reorganization at layer 14.}
    \label{fig:handoff-llama}
  \end{figure*}

\begin{figure*}[t]
    \centering
    \includegraphics[width=\linewidth]{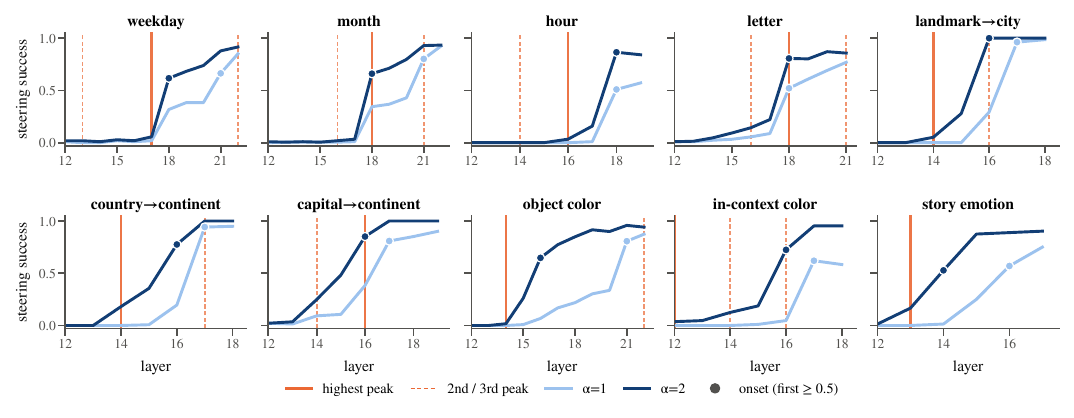}
    \caption{Steering onset for Llama-3.1-8B, all tasks (as Figure~\ref{fig:onset}). The onset at $\alpha
  = 2$ lies within one layer of a peak in 8 of 10 tasks.}
    \label{fig:onset-llama}
  \end{figure*}

\begin{figure*}[t]
    \centering
    \includegraphics[width=\linewidth]{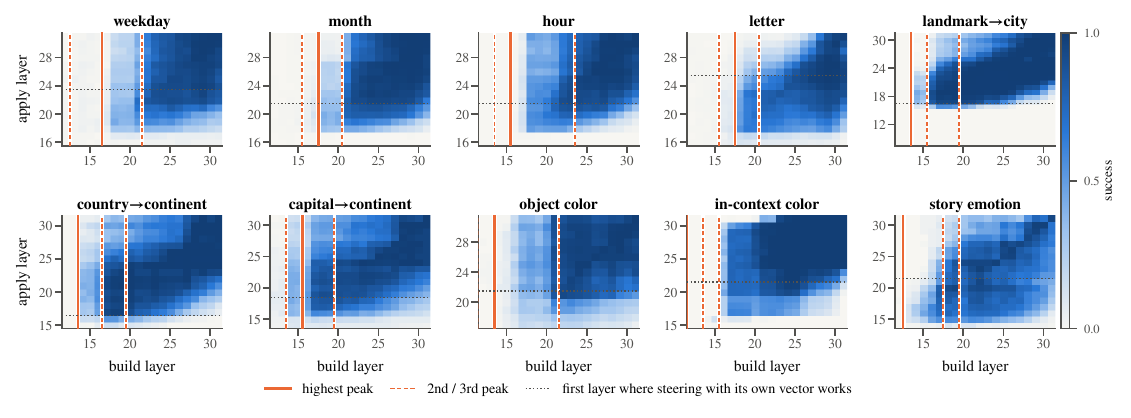}
    \caption{Transfer for Llama-3.1-8B, all tasks (as Figure~\ref{fig:transfer}). The largest one-layer
  rise in transfer lies within one layer of a peak in 8 of 10 tasks.}
    \label{fig:transfer-llama}
  \end{figure*}

  Llama uses multi-step writing.
  On months, the highest peak (write, layer 18) coincides with the handoff, and steering and transfer rise
  over the following layers (Figure~\ref{fig:overview-llama}).
  On most retrieval tasks, a readable reorganization precedes the write peak by two to three layers
  (Figure~\ref{fig:events-llama}a), and the handoff falls on or one layer after the write peak
  (Figure~\ref{fig:handoff-llama}).
  Across all ten tasks, the steering onset at $\alpha = 2$ and the largest rise in transfer each lie
  within one layer of a peak in 8 tasks (Figures~\ref{fig:onset-llama} and~\ref{fig:transfer-llama}).

  \subsection{Mistral-7B}
  \label{app:figs-mistral}

\begin{figure*}[t]
    \centering
    \includegraphics[width=\linewidth]{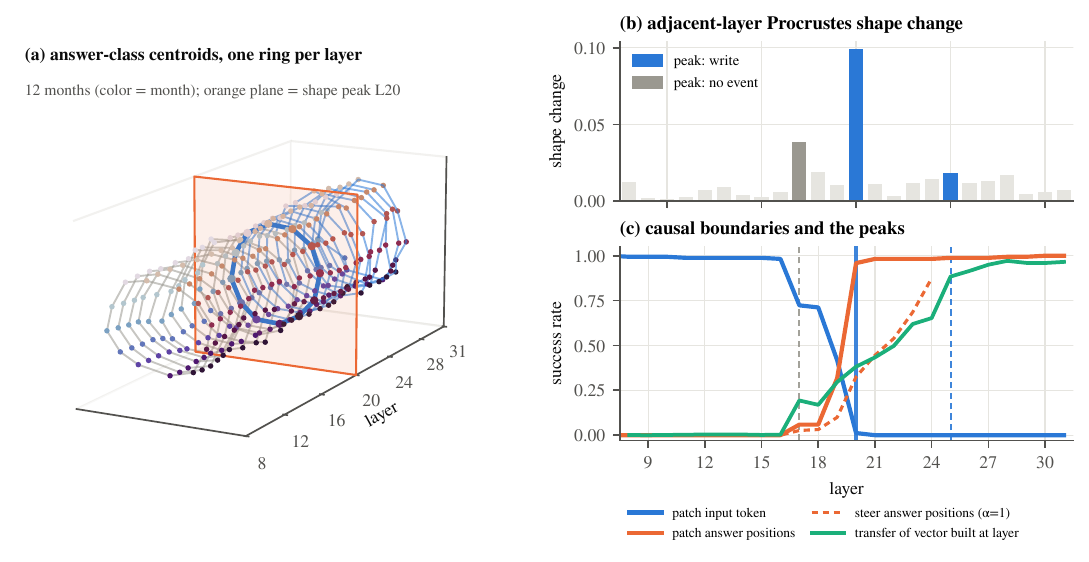}
    \caption{Overview for Mistral-7B (counterpart of Figure~\ref{fig:overview}). Month: the highest peak
  (write, layer 20) lies one layer after the handoff (layer 19).}
    \label{fig:overview-mistral}
  \end{figure*}

\begin{figure*}[t]
    \centering
    \includegraphics[width=\linewidth]{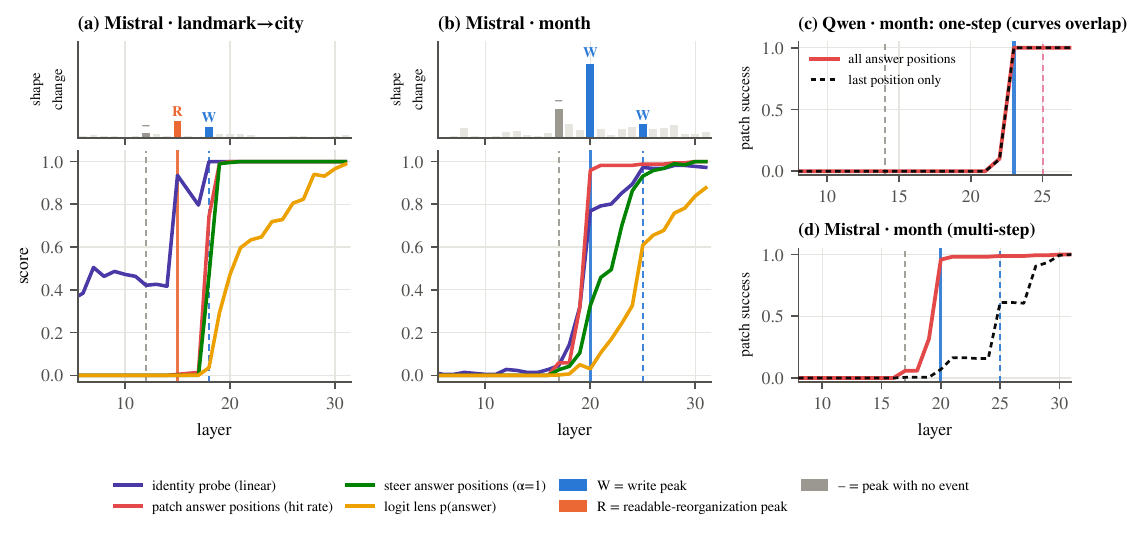}
    \caption{Events at peaks for Mistral-7B (counterpart of Figure~\ref{fig:events}). (a) Landmark $\to$
  city: readable reorganization at layer 15, write at layer 18. (b) Month: write at layer 20. (d) In
  Mistral, patching the last position alone takes effect several layers after patching all answer
  positions.}
    \label{fig:events-mistral}
  \end{figure*}

\begin{figure*}[t]
    \centering
    \includegraphics[width=\linewidth]{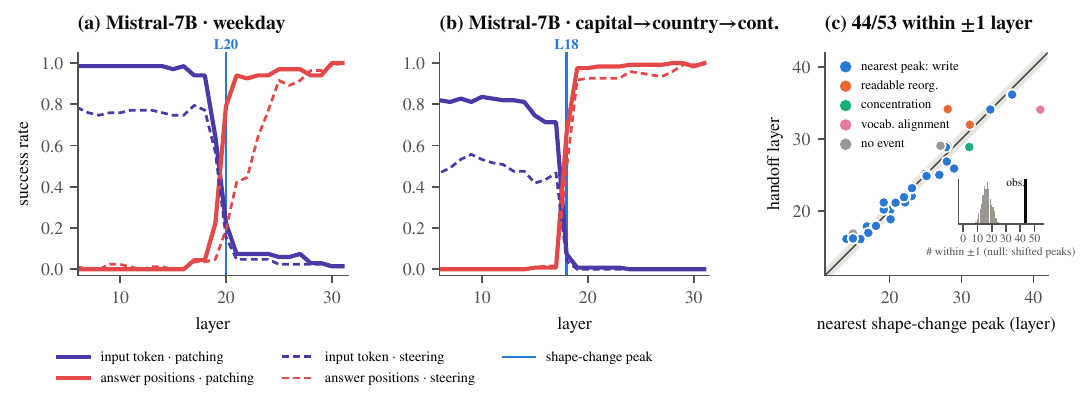}
    \caption{Handoff for Mistral-7B (counterpart of Figure~\ref{fig:handoff}). (a) Weekday: handoff and
  highest peak at layer 20. (b) Capital $\to$ continent: handoff and highest peak at layer 18.}
    \label{fig:handoff-mistral}
  \end{figure*}

\begin{figure*}[t]
    \centering
    \includegraphics[width=\linewidth]{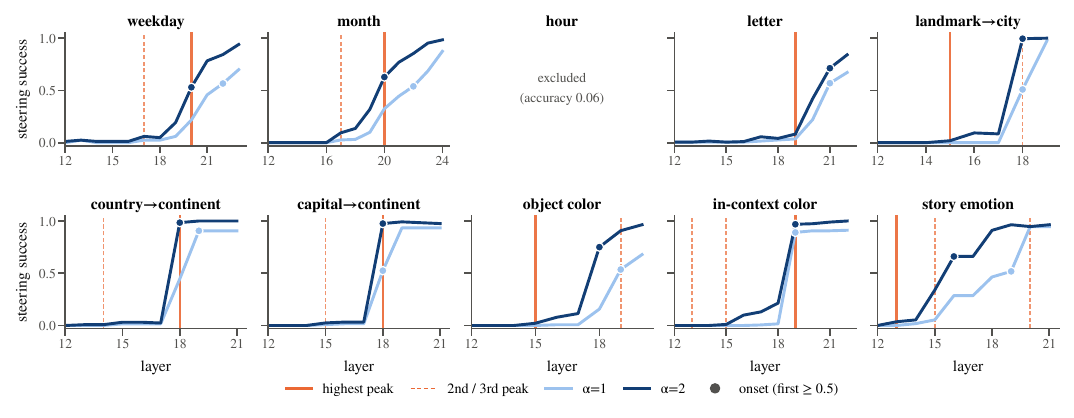}
    \caption{Steering onset for Mistral-7B, all tasks (as Figure~\ref{fig:onset}). The onset at $\alpha =
  2$ lies within one layer of a peak in 8 of 9 tasks; hours are excluded.}
    \label{fig:onset-mistral}
  \end{figure*}

\begin{figure*}[t]
    \centering
    \includegraphics[width=\linewidth]{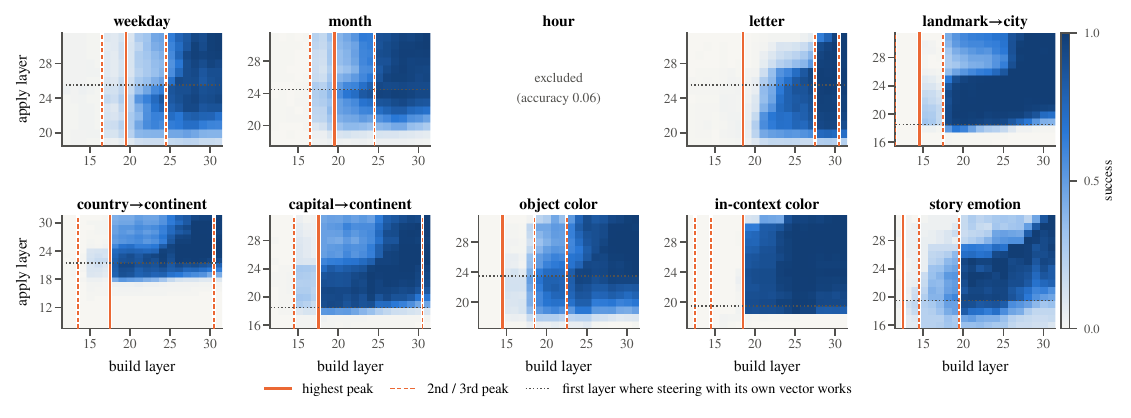}
    \caption{Transfer for Mistral-7B, all tasks (as Figure~\ref{fig:transfer}). The largest one-layer rise
  in transfer lies within one layer of a peak in all 9 tasks; hours are excluded.}
    \label{fig:transfer-mistral}
  \end{figure*}

  Mistral also uses multi-step writing, and in some tasks the last position lags all answer positions by up to eight layers
  (Figure~\ref{fig:events-mistral}d).
  On months, the highest peak (write, layer 20) lies one layer after the handoff
  (Figure~\ref{fig:overview-mistral}); on weekdays and capital $\to$ continent, handoff and highest peak
  coincide (Figure~\ref{fig:handoff-mistral}).
  The steering onset at $\alpha = 2$ lies within one layer of a peak in 8 of 9 tasks, and the largest rise
  in transfer in all 9 (Figures~\ref{fig:onset-mistral} and~\ref{fig:transfer-mistral}); hours are
  excluded.

  \subsection{Gemma-2-9B}
  \label{app:figs-gemma}

\begin{figure*}[t]
    \centering
    \includegraphics[width=\linewidth]{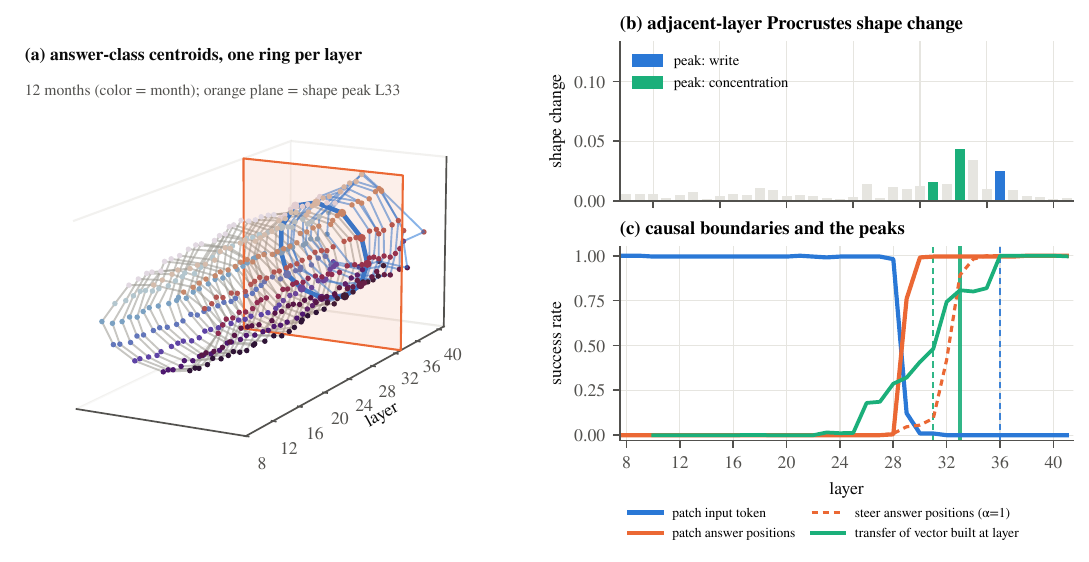}
    \caption{Overview for Gemma-2-9B (counterpart of Figure~\ref{fig:overview}). Month: the handoff (layer
  29) precedes the three highest peaks (31, 33, 36); the highest peak (layer 33) is a concentration of the
  answer that has already been written. This is one of the five pairs whose handoff lies two or three layers from a
  peak (Appendix~\ref{app:handoff}).}
    \label{fig:overview-gemma}
  \end{figure*}

\begin{figure*}[t]
    \centering
    \includegraphics[width=\linewidth]{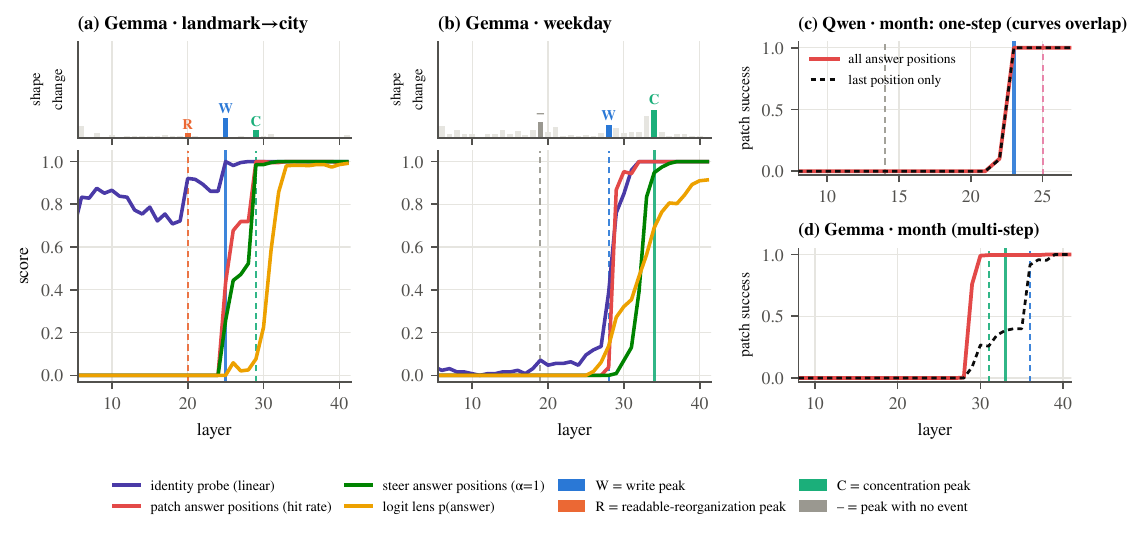}
    \caption{Events at peaks for Gemma-2-9B (counterpart of Figure~\ref{fig:events}). (a) Landmark $\to$
  city: readable reorganization at layer 20, write at layer 25. (b) Weekday: write at layer 28,
  concentration at the highest peak (layer 34). (d) In Gemma, the last position lags all answer positions by
  the largest margin among our models.}
    \label{fig:events-gemma}
  \end{figure*}

\begin{figure*}[t]
    \centering
    \includegraphics[width=\linewidth]{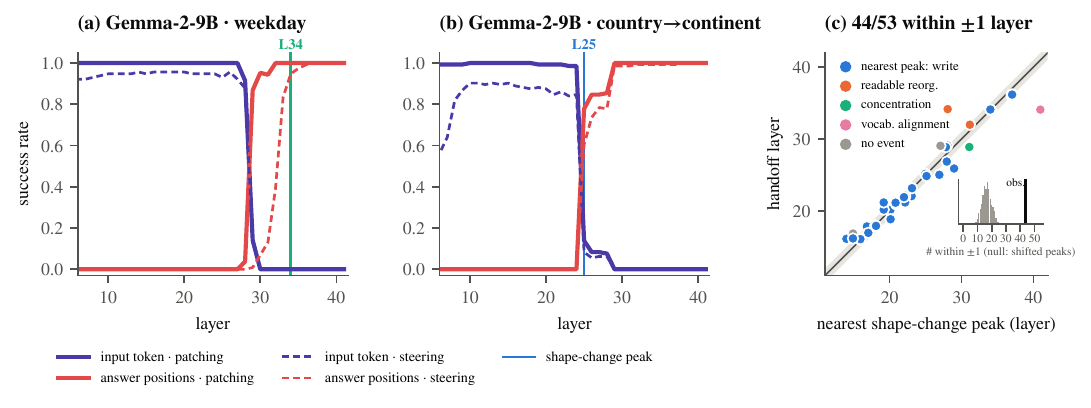}
    \caption{Handoff for Gemma-2-9B (counterpart of Figure~\ref{fig:handoff}). (a) Weekday: the handoff
  (layer 29) falls within one layer of the write peak at layer 28, before the concentration peak at layer
  34. (b) Country $\to$ continent: handoff and highest peak at layer 25.}
    \label{fig:handoff-gemma}
  \end{figure*}

\begin{figure*}[t]
    \centering
    \includegraphics[width=\linewidth]{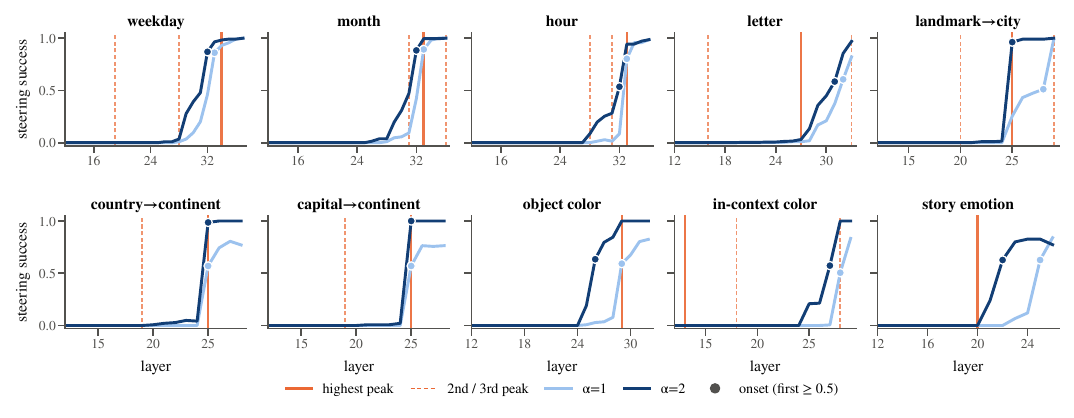}
    \caption{Steering onset for Gemma-2-9B, all tasks (as Figure~\ref{fig:onset}). The onset at $\alpha =
  2$ lies within one layer of a peak in 6 of 10 tasks; the other four lie two to three layers from one.}
    \label{fig:onset-gemma}
  \end{figure*}

\begin{figure*}[t]
    \centering
    \includegraphics[width=\linewidth]{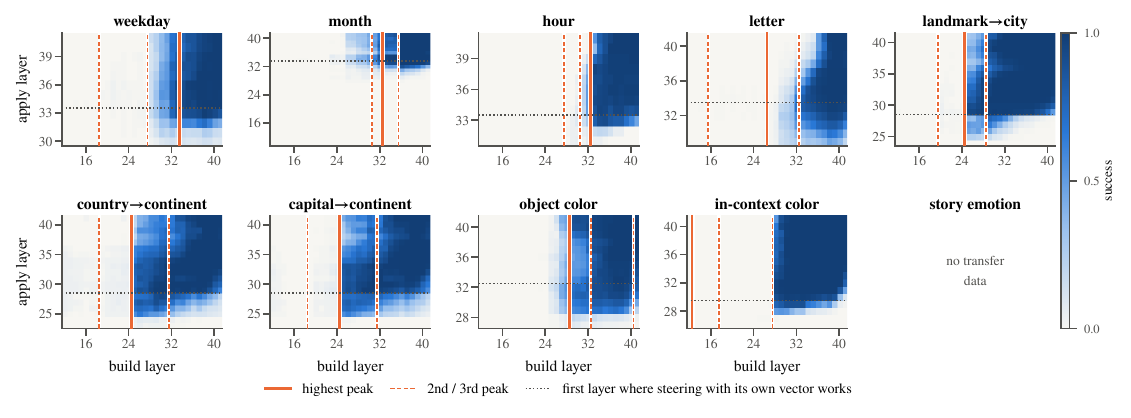}
    \caption{Transfer for Gemma-2-9B, all tasks (as Figure~\ref{fig:transfer}). The largest one-layer rise
  in transfer lies within one layer of a peak in 7 of 9 tasks; there is no transfer data for emotions.}
    \label{fig:transfer-gemma}
  \end{figure*}

  Gemma is the model where peaks and boundaries agree least.
  On months, the handoff (layer 29) precedes the three highest peaks, and the highest peak is a
  concentration of an answer that has already been written (Figure~\ref{fig:overview-gemma}).
  On weekdays, a write peak (layer 28) precedes the concentration at the highest peak (layer 34); the
  handoff follows the write peak (Figures~\ref{fig:events-gemma}b and~\ref{fig:handoff-gemma}a).
  On retrieval tasks, the pattern matches the other models: a readable reorganization followed by a write
  peak at the handoff (Figures~\ref{fig:events-gemma}a and~\ref{fig:handoff-gemma}b).
  The steering onset at $\alpha = 2$ lies within one layer of a peak in 6 of 10 tasks, and the largest
  rise in transfer in 7 of 9 (Figures~\ref{fig:onset-gemma} and~\ref{fig:transfer-gemma}).

  \new{\subsection{Qwen2.5-14B}
  \label{app:figs-qwen14b}}

\begin{figure*}[t]
    \centering
    \includegraphics[width=\linewidth]{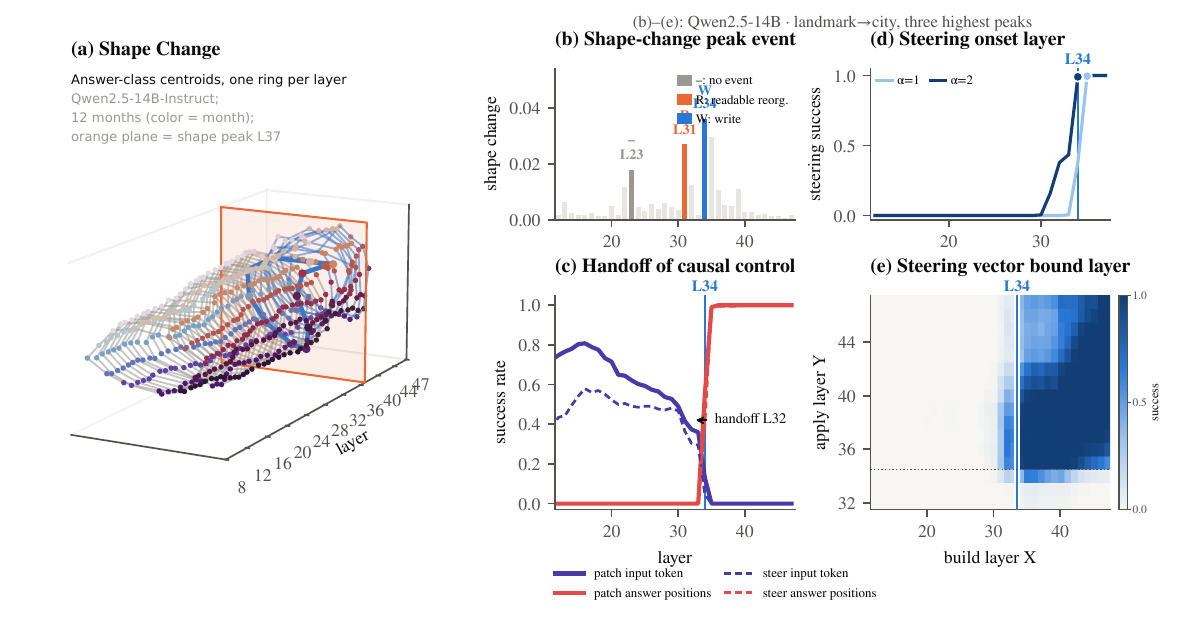}
    \caption{\new{Overview for Qwen2.5-14B (counterpart of Figure~\ref{fig:overview}). (a) Month: highest peak at layer 37. (b--e) Landmark $\to$ city: a readable
  reorganization at layer 31 precedes the handoff (layer 32); steering at $\alpha = 2$ succeeds and transfer sets in at the highest peak (write, layer 34).}}
    \label{fig:overview-qwen14b}
  \end{figure*}

\begin{figure*}[t]
    \centering
    \includegraphics[width=\linewidth]{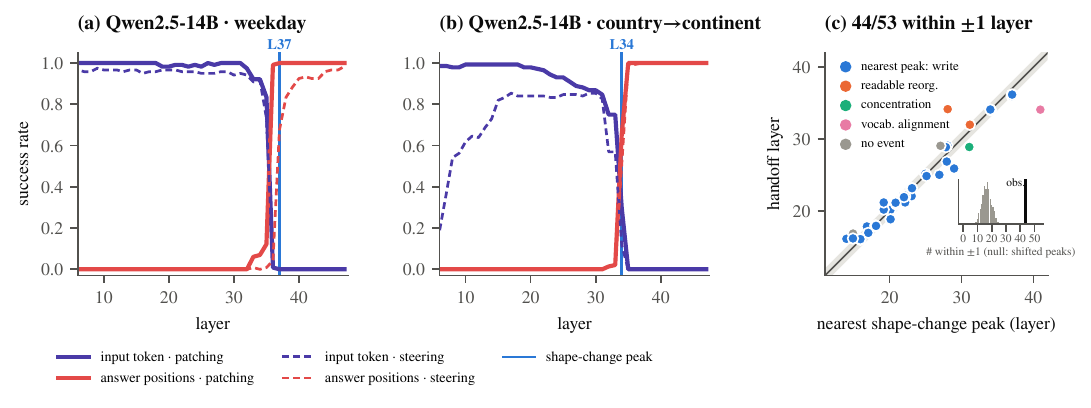}
    \caption{\new{Handoff for Qwen2.5-14B (counterpart of Figure~\ref{fig:handoff}). (a) Weekday: the handoff
  (layer 36) falls one layer before the highest peak (write, layer 37). (b) Country $\to$ continent: handoff and highest peak (write) at layer 34, after readable reorganizations at layers 26 and 32.}}
    \label{fig:handoff-qwen14b}
  \end{figure*}

\begin{figure*}[t]
    \centering
    \includegraphics[width=\linewidth]{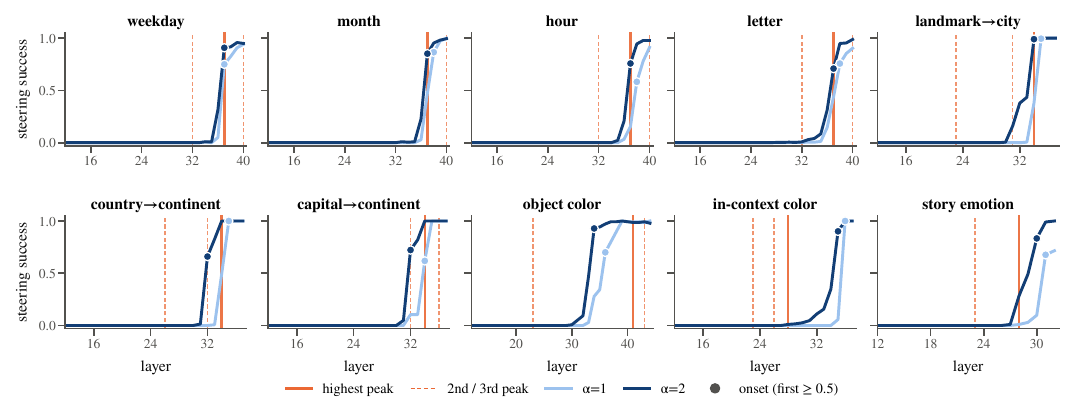}
    \caption{\new{Steering onset for Qwen2.5-14B, all tasks (as Figure~\ref{fig:onset}). The onset at $\alpha
  = 2$ lies within one layer of a peak in 7 of 10 tasks; in the two color tasks it lies seven layers from one.}}
    \label{fig:onset-qwen14b}
  \end{figure*}

\begin{figure*}[t]
    \centering
    \includegraphics[width=\linewidth]{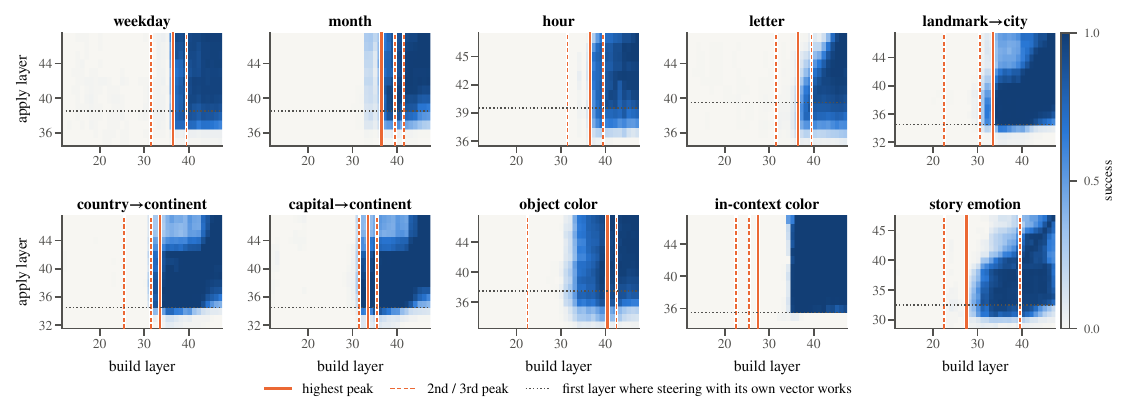}
    \caption{\new{Transfer for Qwen2.5-14B, all tasks (as Figure~\ref{fig:transfer}). The largest one-layer
  rise in transfer lies within one layer of a peak in 7 of 10 tasks.}}
    \label{fig:transfer-qwen14b}
  \end{figure*}

  \new{Qwen2.5-14B uses one-step writing in most tasks, like Qwen2.5-7B: patching the last position takes effect at the same layer as patching all answer positions in 8 of 10 tasks.
  On landmark $\to$ city, a readable reorganization (layer 31) precedes the handoff (layer 32) and the highest peak (write, layer 34), where steering at $\alpha = 2$ and transfer set in
  (Figure~\ref{fig:overview-qwen14b}).
  On weekdays, the handoff (layer 36) falls one layer before the highest peak (write, layer 37); on country $\to$ continent, handoff and highest peak coincide at layer 34
  (Figure~\ref{fig:handoff-qwen14b}).
  The steering onset at $\alpha = 2$ and the largest rise in transfer each lie within one layer of a peak in 7 of 10 tasks; the exceptions are the two color tasks, where both lie seven or eight layers from a peak, and emotions
  (Figures~\ref{fig:onset-qwen14b} and~\ref{fig:transfer-qwen14b}).}

  \begin{figure*}[t]
    \centering
    \includegraphics[width=\linewidth]{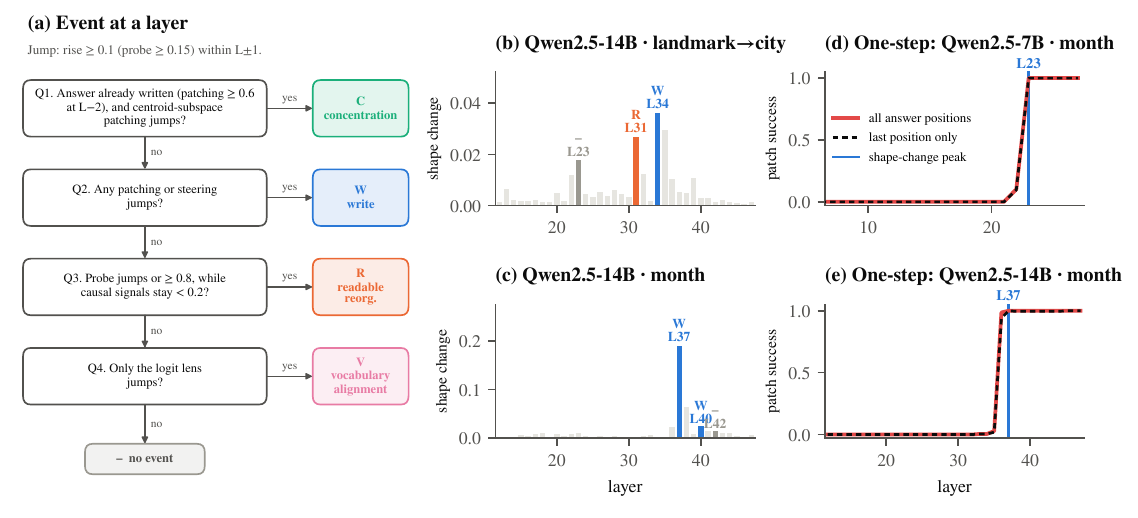}
    \caption{\new{Events at peaks for Qwen2.5-14B (counterpart of Figure~\ref{fig:events}; (a) is the decision tree and (d) the Qwen2.5-7B reference). (b) Landmark $\to$
  city: readable reorganization at layer 31, write at layer 34. (c) Month: write at layer 37. (e) As in Qwen2.5-7B, patching the last position takes effect at the same layer as patching all answer positions (layer 36).}}
    \label{fig:events-qwen14b}
  \end{figure*}

  \new{\subsection{Phi-4}
  \label{app:figs-phi4}}

\begin{figure*}[t]
    \centering
    \includegraphics[width=\linewidth]{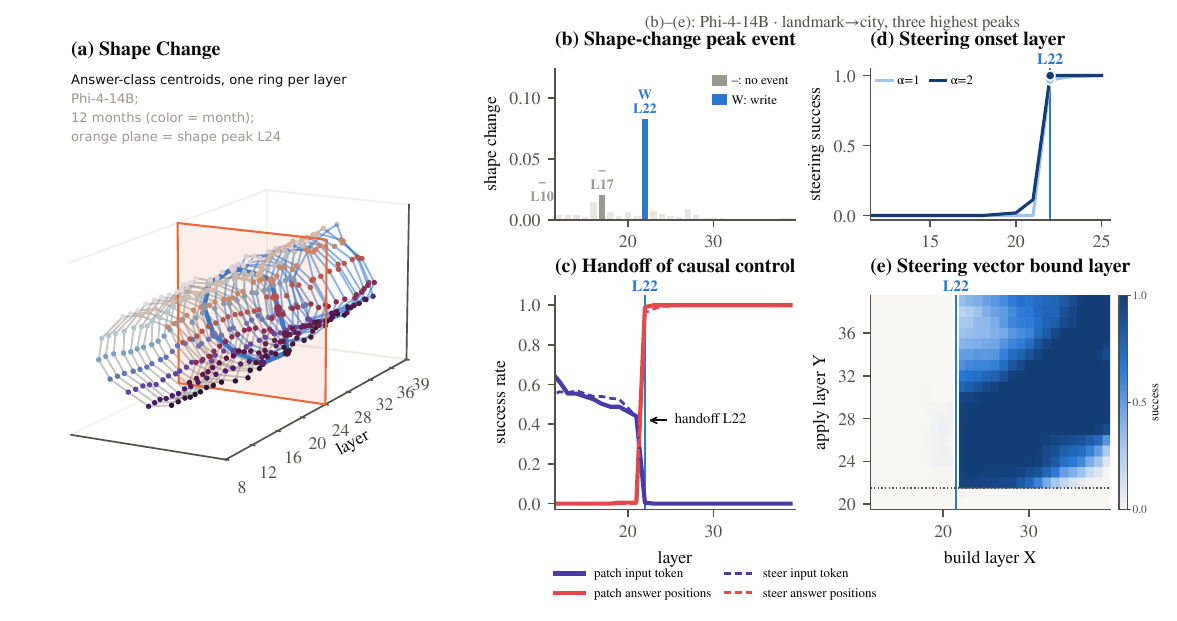}
    \caption{\new{Overview for Phi-4 (counterpart of Figure~\ref{fig:overview}). (a) Month: highest peak at layer 24. (b--e) Landmark $\to$ city: the highest peak
  (write, layer 22) coincides with the handoff, the steering onset and the rise in transfer (all layer 22).}}
    \label{fig:overview-phi4}
  \end{figure*}

\begin{figure*}[t]
    \centering
    \includegraphics[width=\linewidth]{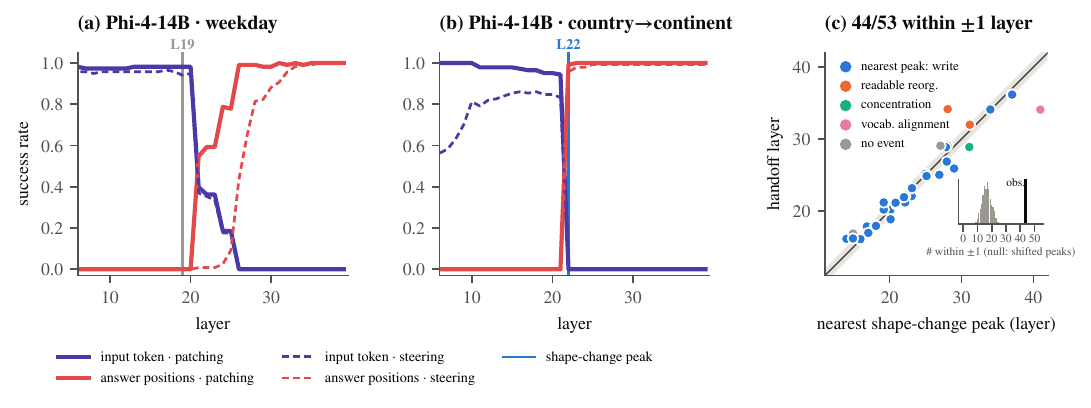}
    \caption{\new{Handoff for Phi-4 (counterpart of Figure~\ref{fig:handoff}). (a) Weekday: the handoff
  (layer 21) falls on a write peak, two layers after the highest peak (layer 19, no event). (b) Country $\to$ continent: handoff and highest peak (write) at layer 22, after readable reorganizations at layers 16 and 18.}}
    \label{fig:handoff-phi4}
  \end{figure*}

\begin{figure*}[t]
    \centering
    \includegraphics[width=\linewidth]{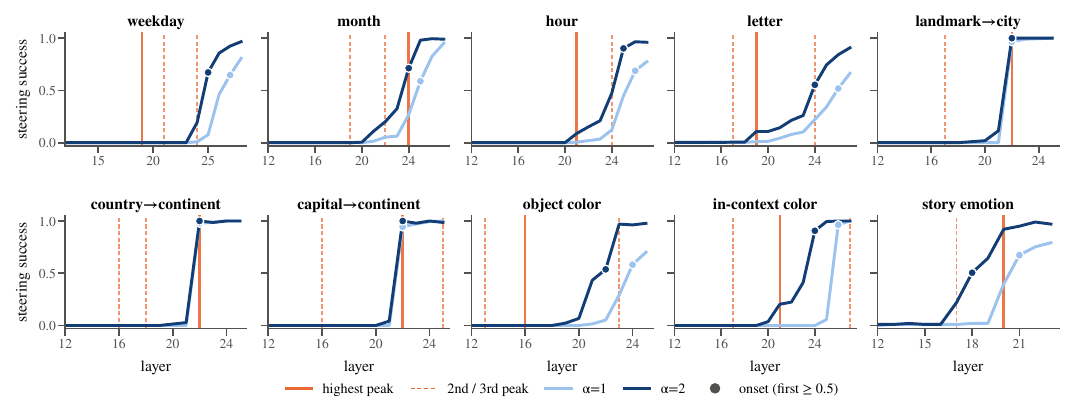}
    \caption{\new{Steering onset for Phi-4, all tasks (as Figure~\ref{fig:onset}). The onset at $\alpha =
  2$ lies within one layer of a peak in 9 of 10 tasks; in-context color is three layers from one.}}
    \label{fig:onset-phi4}
  \end{figure*}

\begin{figure*}[t]
    \centering
    \includegraphics[width=\linewidth]{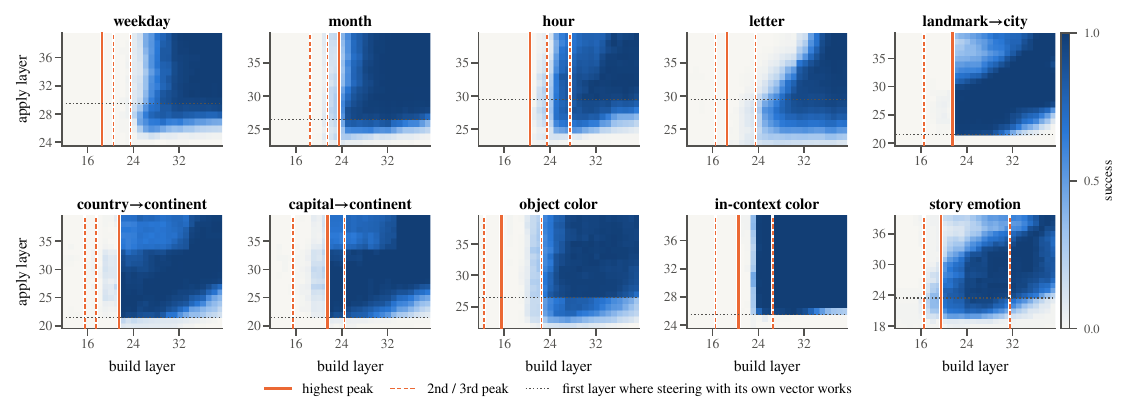}
    \caption{\new{Transfer for Phi-4, all tasks (as Figure~\ref{fig:transfer}). The largest one-layer rise
  in transfer lies within one layer of a peak in 7 of 10 tasks.}}
    \label{fig:transfer-phi4}
  \end{figure*}

  \new{Phi-4 uses multi-step writing in half of the tasks: patching the last position takes effect at the same layer as patching all answer positions in only 5 of 10 tasks.
  On landmark $\to$ city, the highest peak (write, layer 22) coincides with the handoff, the steering onset and the rise in transfer (Figure~\ref{fig:overview-phi4}).
  On weekdays, the highest peak (layer 19) has no event, and the handoff falls on the write peak at layer 21 (Figure~\ref{fig:handoff-phi4}a).
  The steering onset at $\alpha = 2$ lies within one layer of a peak in 9 of 10 tasks, and the largest rise in transfer in 7 of 10
  (Figures~\ref{fig:onset-phi4} and~\ref{fig:transfer-phi4}).}

  \begin{figure*}[t]
    \centering
    \includegraphics[width=\linewidth]{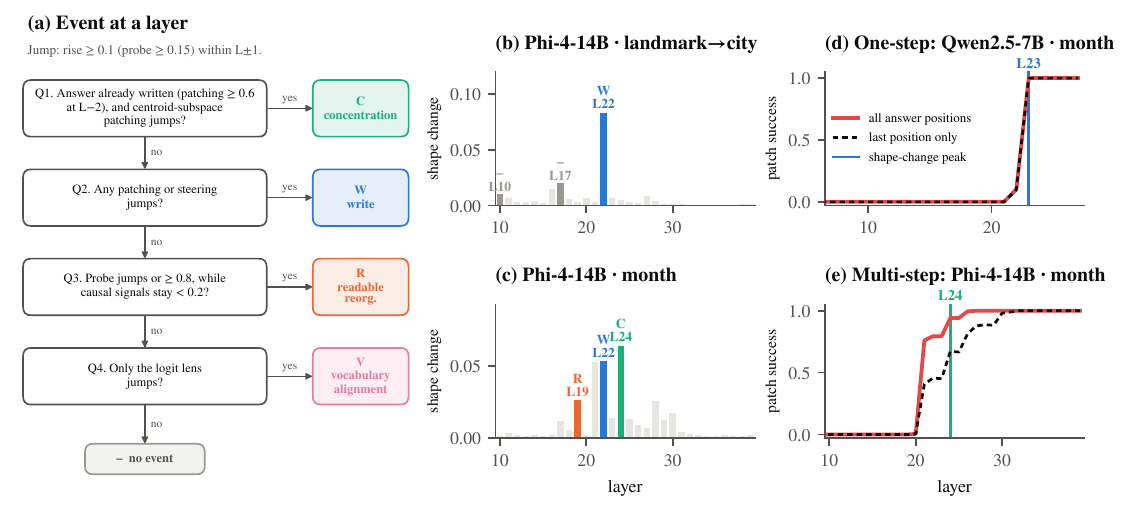}
    \caption{\new{Events at peaks for Phi-4 (counterpart of Figure~\ref{fig:events}; (a) is the decision tree and (d) the Qwen2.5-7B reference). (b) Landmark $\to$
  city: write at layer 22; the earlier peaks (10, 17) have no event. (c) Month: readable reorganization at layer 19, write at layer 22, concentration at the highest peak (layer 24). (e) In Phi-4,
  patching the last position alone takes effect three layers after patching all answer positions on months (layers 24 and 21).}}
    \label{fig:events-phi4}
  \end{figure*}

\end{document}